\documentclass[11pt,letterpaper]{article}
\usepackage[margin=1in]{geometry}
\usepackage[T1]{fontenc}
\usepackage{lmodern}
\usepackage{amsmath,amssymb,amsthm}
\usepackage[authoryear,round]{natbib}
\usepackage{graphicx,algorithm,booktabs,placeins,xcolor}
\usepackage[font=small,labelfont=bf]{caption}
\usepackage{microtype}
\usepackage{etoc}
\usepackage[colorlinks=true,allcolors=blue,bookmarksnumbered=true]{hyperref}
\hypersetup{pdftitle={Robust Empirical Bayes for Subgroup Conformal Prediction},
  pdfauthor={Juan Shen, Zhihang Pan and Yin Xia}}
\theoremstyle{plain}

\newtheorem{theorem}{Theorem}[section]

\newtheorem{proposition}[theorem]{Proposition}
\newtheorem{corollary}[theorem]{Corollary}
\theoremstyle{definition}

\newcommand{\dunderline}[1]{\underline{\underline{#1}}}

\title{\bfseries Robust Empirical Bayes for\\Subgroup Conformal Prediction}
\newcommand{\authorblock}{Juan Shen\textsuperscript{1,a} \qquad Zhihang Pan\textsuperscript{1,b} \qquad Yin Xia\textsuperscript{1,c}\\[5pt]
  \small \textsuperscript{1}Department of Statistics and Data Science, Fudan University\\[2pt]
  \footnotesize\textsuperscript{a}\texttt{shenjuan@fudan.edu.cn}, \textsuperscript{b}\texttt{zhpan24@m.fudan.edu.cn},
  \textsuperscript{c}\texttt{xiayin@fudan.edu.cn}}
\author{\authorblock}
\date{}
\begin{document}
\maketitle
\etocdepthtag.toc{main}
\begin{abstract}
When the sample size of the calibration data is limited within a subgroup, its corresponding conformal prediction intervals can be wide. Borrowing information from other subgroups can be useful. However, if the source subgroups are not consistent with the target subgroup, these improvements may disappear or even reverse. In this paper, we propose a novel robust empirical Bayes conformal procedure (Subgroup-REB), with ordinary empirical Bayes (Subgroup-EB) as the baseline. We estimate prior parameters based on source subgroups, and reduce the borrowing weight if the source conflicts with the target. Finite-sample coverage is guaranteed within the target subgroup if the calibration and test observations are exchangeable given the training and source data. Furthermore, we establish sufficient conditions for finite-sample reductions in expected prediction-set length when source means are sufficiently accurate. Under regularity conditions, Subgroup-REB also attains the oracle prediction-set length asymptotically, even when sources differ from the target. Simulations show that our method yields gains with compatible sources and provides protection against severe source-target conflicts. We evaluate both methods using 2024 inpatient discharge records from 25 hospitals in New York State. Subgroup-REB performs comparably to Subgroup-EB statewide and yields shorter sets when borrowing information from nearby hospitals.
\end{abstract}


\section{Introduction}\label{main-sec:intro}

In recent years, conformal prediction has provided a framework with finite-sample coverage guarantees for constructing prediction intervals \citep{vovk2005,angelopoulos2023}.  However, although these methods can achieve marginal coverage, their conditional coverage may be poor for certain subgroups. Prediction separately within each subgroup can address this issue, but the resulting prediction intervals tend to be wide when calibration samples are small. Information from source subgroups can help refine prediction scores \citep{min2025pfcp}, but discrepancies between sources and targets can make borrowing detrimental. 

Requiring exact distribution-free conditional coverage for arbitrary covariates generally yields uninformative prediction sets \citep{lei2014,barber2021}.  Therefore, people first consider the requirement for within-group coverage. Existing approaches use prespecified categories \citep{bostrom2020}, collections of groups \citep{gibbs2025}, local weights \citep{hore2025,min2026elcp}, or learned groups and features \citep{martinez2024,kiyani2024}. Other extensions use adaptive scores to handle heterogeneity in uncertainty \citep{romano2020} and weighted methods to address covariate shift under specific assumptions \citep{tibshirani2019}.

Within a subgroup, the choice of score affects the length of the prediction set. In Bayesian methods,  the predictive distributions can be used to construct conformal scores \citep{fong2021,hoff2023,bhagwat2025}. For data from different subgroups, random effects and hierarchical models can be used to allow the scores for one subgroup to depend on other subgroups \citep{dunn2023,mallick2026}.  \citet{dixit2025ebpitl} propose prediction interval transfer learning for linear regression based on empirical Bayes. However, borrowing may have a negative effect when target and source subgroups are distinct. \citet{ashour2026} propose a rule that adapts to the quality of the working information and reverts to the baseline when the prior information is not reliable. 

In small-area conformal prediction \citep{bersson2024} and other related subgroup settings, the prior parameters are usually estimated from source subgroups. When the source means are close to each other, the estimated between-group variance would be small. Then the weight of the sources would be relatively large even when the target subgroup differs from the sources.

Hospital charge data illustrate this problem, as charges may differ greatly between different hospitals, and the target hospital may have only a few calibration records. We use the 2024 New York State SPARCS inpatient records \citep{sparcs2024} to study four clinical cohorts.
We restrict our analysis to adult discharges only. We require at least 200 discharges for pneumonia, 200 for heart failure and 200 for hip and knee replacement combined at each hospital. This criterion leaves 25 hospitals common to all four cohorts. The 37,838 discharges comprise 8,067 for pneumonia, 18,232 for heart failure, 5,641 for hip replacement and 5,898 for knee replacement.

The response is the logarithm of the charges. For a new discharge record within a given hospital and clinical cohort, we construct a prediction set using age group, sex, race, ethnicity and admission type. We fit the prediction function using these covariates in training data that are independent of the calibration and test samples. Calibration residuals are used to construct prediction sets, and the test samples are used to evaluate coverage and width.

Within each cohort, subgroups are defined by hospitals. For each target hospital, we use data from other hospitals as the sources. In Section~\ref{main-sec:empirical}, we examine the effect of both statewide sources and sources of hospitals within 25\,km, since even nearby hospitals can charge very different amounts.

We first propose an ordinary empirical Bayes approach, Subgroup-EB, to be able to borrow information from other sources. Then our main proposal, Subgroup-REB, aims to retain useful source information and mitigate losses induced by differences between source and target residual means. We summarize our main contributions as follows.
\begin{enumerate}
\setlength{\itemsep}{4pt}\setlength{\parsep}{0pt}
\item \textit{A robust empirical Bayes method.} We derive the posterior predictive density based on the hierarchical working model. We estimate the prior parameters from source data and use the resulting density to construct conformal scores. We further introduce Subgroup-REB, a novel robust version which lowers the source weight when the source and the target disagree. 
\item \textit{Theoretical guarantees.} We show that the prediction sets from the proposed methods achieve the desired coverage under conditional exchangeability.  This property holds under a mis-specified model. 
In addition, we show that under some conditions, EB and REB can improve the expected lengths relative to the target-only methods. Under  certain conditions, the REB interval can  achieve oracle efficiency asymptotically in the presence of bias in the source means.
\item \textit{Hospital data analysis.} We apply both methods to hospital-charge prediction in 25 New York State hospitals. When we use statewide sources, the prediction sets of Subgroup-REB are slightly shorter on average than those of the target-only Distance-to-Average (DTA) method across all four cohorts with similar coverage rate. When we narrow the sources to hospitals within 25\,km, it improves on Subgroup-EB overall, especially when the source and target are far apart.
\end{enumerate}

The rest of the paper is organized as follows.  %
Section \ref{main-sec:method} presents the working model, proposed methods, and theoretical properties. Section \ref{main-sec:simulation} reports simulation results. Section \ref{main-sec:empirical} presents the hospital-data analysis. Section \ref{main-sec:discussion} concludes with a discussion.

\section{Methodology}\label{main-sec:method}

\subsection{Working Model}\label{main-sec:ebmain}
Suppose we have $G$ pre-specified subgroups $1,\ldots, G$. Among these subgroups, the target subgroup is $g$, and the remaining subgroups provide source information.  Suppose the sample size of subgroup $g$ is relatively small.

We first fit a prediction function $f$ using pooled training data from the source subgroups. The training data are independent of the calibration and test samples. The fitted function $f$ is then held fixed when computing calibration residuals and constructing prediction sets.

Given the fitted function $f$, define the residual $R_{gi}=Y_{gi}-f(X_{gi})$ for calibration observation $i$ in subgroup $g$, and write $\mathcal R_g=(R_{g1},\ldots,R_{g n_g})$, where $n_g$ is the calibration sample size for subgroup $g$.

To describe variation in these residuals within and between subgroups, we adopt the following working hierarchical model:
\begin{equation}\label{main-eq:main-hierarchy}
\begin{aligned}
R_{g1},\ldots, R_{gn_g} \mid \left(\theta_g,\sigma_g^2\right)  \text{ i.i.d. } & { \sim } N(\theta_g,\sigma_g^2),\\
\theta_1,\ldots, \theta_G \mid \left(\mu,\tau^2\right)  \text{ i.i.d. } & { \sim } N(\mu,\tau^2),
\end{aligned}
\end{equation}
where $\theta_g$ is the group-specific location, $\sigma_g^2>0$ is the within-group variance, $\tau^2\ge0$ is the between-group variance, and $\mu$ is the overall location. 

Let $v_g=\sigma_g^2/n_g$, and $\bar R_g=\sum_{i=1}^{n_g}R_{gi}/n_g$. Under \eqref{main-eq:main-hierarchy}, the posterior distribution of $\theta_g$ is
\begin{equation}\label{main-eq:calibration-posterior}
\begin{aligned}
\theta_g\mid \mathcal R_g,\mu,\tau^2,\sigma_g^2 \sim N(M_g,a_g v_g),
\end{aligned}
\end{equation}
where 
\begin{equation}\label{main-eq:parameter}
\begin{aligned}
a_g&=\tau^2/(\tau^2+v_g), \\
M_g&=a_g\bar R_g+(1-a_g)\mu. 
\end{aligned}
\end{equation}

Let $\phi(\cdot;m,v)$ be the density function of a normal random variable with mean $m$ and variance $v$.  Given $\mu,\tau^2$ and $\sigma_g^2$,  the posterior predictive density of $Y$ is
\begin{equation}\label{main-eq:predictive-density}
\begin{aligned}
p_g(y\mid x,\mathcal R_g,\mu,\tau^2,\sigma_g^2)&=\int_{\mathbb R}\phi(y-f(x);\theta,\sigma_g^2)
                    \phi(\theta;M_g,a_gv_g)\,d\theta\\
&=\frac{1}{\sqrt{2\pi\{\sigma_g^2+a_gv_g\}}}
 \exp\!\left[-\frac{\{y-f(x)-M_g\}^2}{2\{\sigma_g^2+a_gv_g\}}\right].
\end{aligned}
\end{equation}

When $\tau^2=0$, the posterior puts all its mass at $\mu$, so the predictive density reduces to $\phi(y-f(x);\mu,\sigma_g^2)$.

The predictive density in \eqref{main-eq:predictive-density} is decreasing in $|y-f(x)-M_g|$, so we can use this absolute deviation as the score. 

\subsection{Empirical-Bayes and Conformal Scores}\label{main-sec:subgroup-eb}
The model parameters in \eqref{main-eq:main-hierarchy} are unknown in practice. In this paper we use empirical Bayes to estimate them \citep{morris1983}. Fix a target subgroup $g$, and let $\mathcal H_{-g}$ contain the $G-1$ source subgroups $h\neq g$. 

For each source subgroup $h$ with sample size $n_h$, let $\bar R_h$ be the sample mean, 
$S_h^2$ be the sample variance, and let $\widehat v_h=S_h^2/n_h$.
Write $\bar R_{-g}=\sum_h  \bar R_h / (G-1)$. We estimate $\mu$ and $\tau^2$ by 
\begin{equation}
\label{main-eq:main-source-estimates}
\begin{aligned}
 \widehat\mu_{-g}&=\frac{\sum_{h\in\mathcal H_{-g}}w_h  \bar R_h}{\sum_{h\in\mathcal H_{-g}}w_h}, \text { with } w_h=\frac{n_h}{\max(S_h^2,\delta)}, \\
\widehat\tau^2_{-g}&=\max\left\{\frac{1}{G-2}\sum_{h\in\mathcal H_{-g}}( \bar R_h-\bar R_{-g})^2-\frac{1}{G-1}\sum_{h\in\mathcal H_{-g}}\widehat v_h, 0\right\},\\
\end{aligned}
\end{equation}
respectively, where $\delta>0$ denotes a fixed numerical lower bound that will be specified in Section~\ref{main-sec:implementation}. The estimators $\widehat\mu_{-g}$ and $\widehat\tau^2_{-g}$ are computed based on source data only. They are fixed when evaluating candidate response values. 

Before augmentation, let $S_g^2$ be the sample variance of the target calibration residuals. We estimate $\sigma_g^2$ by
\[
\widehat\sigma_g^2=\max(S_g^2,\delta),
\]
where $\delta>0$ is the same numerical lower bound as in \eqref{main-eq:main-source-estimates}. 

Let $\widehat v_g=\widehat\sigma_g^2/n_g$ and $\hat a_g=\widehat\tau^2_{-g}/(\widehat\tau^2_{-g}+\widehat v_g)$. Substituting these estimates into \eqref{main-eq:predictive-density} gives
\[
\begin{aligned}
 \widehat p_g^{\text{EB}}(y\mid x,\mathcal R_g,\mathcal R_{-g})
=\phi(y-f(x);\widehat M_g,\widehat\sigma_g^2+\widehat a_g \widehat v_g),
\end{aligned}
\]
where $\widehat M_g=\widehat a_g\bar R_g+(1-\widehat a_g)\widehat\mu_{-g}$, and $\mathcal R_{-g}$ denotes the source residuals. 

To treat the calibration observations and each candidate value $r=y-f(x)$ symmetrically, we re-estimate the target quantities using the augmented sample
$\mathcal R_g^+(r)=(R_{g1},\dots,R_{g n_g},r)$, and let $N_g=n_g+1$. The sample mean and sample variance of the augmented sample are
\begin{equation}
\label{main-eq:main-augmented-moments1}
\begin{aligned}
 &\bar R_g^+(r)=\frac{n_g\bar R_g+r}{N_g},\\
 \text{and }&S_g^{2,+}(r)=\frac{n_g-1}{n_g} S_g^2+\frac{(r-\bar R_g)^2}{N_g}.
\end{aligned}
\end{equation}

The corresponding variance estimators with lower bounds are
\begin{equation}
\label{main-eq:main-augmented-moments2}
 V_{g,\epsilon}(r)=\max\{S_g^{2,+}(r)/N_g,\epsilon\},\quad \text{and }
 \widehat\sigma_g^{2,+}(r)=N_g V_{g,\epsilon}(r),
\end{equation}
where $\epsilon$ is the positive lower bound specified in Section~\ref{main-sec:implementation}.  Substituting these estimates in 
\eqref{main-eq:parameter} yields the weight
\begin{equation}\label{main-eq:main-eb-weight}
\widehat a_g(r)=\frac{\widehat\tau^2_{-g}}{\widehat\tau^2_{-g}+V_{g,\epsilon}(r)},
\end{equation}
and the EB center 
\begin{equation}\label{main-eq:main-eb-posterior}
m_g^{\text{EB}}(r)=\widehat a_g(r)\bar R_g^+(r)+\left(1-\widehat a_g(r)\right)\widehat\mu_{-g}.
\end{equation}

Let $y'$ denote the response value at which we evaluate the predictive density. With the augmented weight  \eqref{main-eq:main-eb-weight} and EB center \eqref{main-eq:main-eb-posterior}, the predictive density \eqref{main-eq:predictive-density} becomes
\begin{equation}\label{main-eq:predictive-density-EB}
\begin{aligned}
 &\widehat p_g^{\text{EB}}(y'\mid x,\mathcal R_g^+(r),\mathcal R_{-g})=\phi\,\bigl(y'-f(x);m_g^{\text{EB}}(r),\widehat\sigma_g^{2,+}(r)+\widehat a_g(r)V_{g,\epsilon}(r)\bigr).
\end{aligned}
\end{equation}
For fixed $r=y-f(x)$, this is a Gaussian density in $y'$. All augmented residuals are evaluated with the same center and variance. Thus a residual receives a lower density exactly when it lies farther from $m_g^{\mathrm{EB}}(r)$. We use this distance as the nonconformity score, i.e., 
\begin{equation}\label{main-eq:main-eb-score}
 A_{gi}^{\text{EB}}(r)=|R_{gi}^+(r)-m_g^{\text{EB}}(r)|,\qquad i=1,\dots,N_g.
\end{equation}

\subsection{Robust Information Borrowing}\label{main-sec:subgroup-reb}

The EB center in \eqref{main-eq:main-eb-posterior} assigns weight $1-\widehat a_g(r)$ to the source location $\widehat\mu_{-g}$. This weight is determined by the estimated variances and does not directly reflect agreement between source and target. In particular, source subgroups may be mutually consistent yet differ from the target, leading to excessive borrowing under EB.

To address this limitation, we propose Subgroup-REB, a novel robust version that takes  account of the possible discrepancy between the target and the sources. Motivated by the Robust Bayes-Assisted Shrinkage with empirical Bayes estimation (RoBAS-EB) method \citep{ashour2026}, we define the following discrepancy measure and gating function:
\begin{equation}\label{main-eq:main-reb-gate}
\begin{aligned}
 D_g(r)&=\frac{|\bar R_g^+(r)-\widehat\mu_{-g}|}{\left(\widehat\tau^2_{-g}+V_{g,\epsilon}(r)\right)^{1/2}},\\
 \rho_g(r)&=\left(1+(D_g(r)/c)^\kappa\right)^{-1}.
\end{aligned}
\end{equation}
In \eqref{main-eq:main-reb-gate}, $D_g(r)$ quantifies the standardized difference between the augmented target mean $\bar R_g^+(r)$ and the source center $\widehat\mu_{-g}$, while $\rho_g(r)$ is the proportion of the EB source weight that is retained. If $\rho_g\equiv1$,  REB and EB are identical. Larger  $D_g(r)$ makes the weight $\rho_g(r)$ smaller, and hence reduces information borrowing from the sources. The parameter $c$ controls the scale of borrowing. For fixed $c$, the derivative of $\rho(D)=\{1+(D/c)^\kappa\}^{-1}$  at $D=c$ with respect
to $D$  is $-\kappa/(4c)$, so larger
$\kappa$ makes the slope around $D=c$ steeper. When $D_g(r)=c$, $\rho_g(r)=1/2$. That is, the gate retains half of the EB source weight. Increasing $c$ allows for more borrowing at a given discrepancy $D$. The resulting source weight is between zero and the original EB weight. 

Throughout the numerical analysis, we fix $(c,\kappa)=(2,4)$. Sensitivity analyses for $(c,\kappa)$ are given in Supplementary Material Section~\ref{supp-sec:gate-sensitivity}. Under any fixed positive values of $(c,\kappa)$, Theorem \ref{main-thm:validity} below establishes subgroup-conditional coverage.

The modified source weight and the corresponding mean in the predictive density are
\begin{equation}\label{main-eq:main-reb-center}
\begin{aligned}
 b_g^{\text{REB}}(r)&=\left(1-\widehat a_g(r)\right)\rho_g(r),\\
 m_g^{\text{REB}}(r)&=\left(1-b_g^{\text{REB}}(r)\right) \bar R_g^+(r)+b_g^{\text{REB}}(r)\widehat\mu_{-g}.
\end{aligned}
\end{equation}
Replacing $m_g^{\text{EB}}(r)$ with $m_g^{\text{REB}}(r)$  in \eqref{main-eq:main-eb-score} gives the nonconformity score for REB:
\begin{equation}\label{main-eq:main-reb-score}
A_{gi}^{\text{REB}}(r)=|R_{gi}^+(r)-m_g^{\text{REB}}(r)|,\qquad i=1,\dots,N_g.
\end{equation}

\subsection{Conformal Calibration and Subgroup-Conditional Validity}\label{main-sec:ConformalCalibration}
The EB and REB scores differ only in the weights of the source center and the target center. We use the same ranking rule for both EB and REB in the following. For method $M\in\{\text{EB},\text{REB}\}$, let the $p$-value and the $(1-\alpha)$-level prediction set be
\begin{equation}\label{main-eq:main-conformal-set}
\begin{aligned}
 p_g^M(r)&=\frac{1}{N_g}\sum_{i=1}^{N_g}\mathbf 1\left\{A_{gi}^M(r)\ge A_{g,N_g}^M(r)\right\},\\
 C_g^M(\alpha)&=\left\{y:p_g^M(y-f(x))>\alpha\right\}
\end{aligned}
\end{equation}
respectively, for any $0<\alpha<1$. When $i=N_g$, the last indicator in \eqref{main-eq:main-conformal-set} is one, so the  $p$-value $p_g^M(r)\geq1/N_g$.
The numerical details for constructing prediction sets under EB and REB are provided in Supplementary Material Section~\ref{supp-sec:computation}. In the following theorem, we show that the proposed sets achieve the desired nominal coverage. 

\begin{theorem}[Subgroup-Conditional Coverage]\label{main-thm:validity}
Fix subgroup $g$ and method $M\in\{\text{EB},\text{REB}\}$. Let $\mathcal F_{-g}$ be the $\sigma$-field generated by the training data and all source data. Let
$(X_{gi},Y_{gi})$, $i=1,\ldots,n_g$, denote the
target-calibration observations. Write $(X_{g,N_g},Y_{g,N_g})$ for a new observation
from subgroup $g$. Suppose that, conditional on $\mathcal F_{-g}$, the new observation and the $n_g$ calibration observations are jointly exchangeable. Then, for any fixed cutoff $\alpha\in(0,1)$, the prediction set evaluated at $x=X_{g,N_g}$ satisfies
\[
\Pr\{Y_{g,N_g}\in C_g^M(\alpha)\mid\mathcal F_{-g}\}
\ge 1-\frac{\lfloor N_g\alpha\rfloor}{N_g}\ge 1-\alpha.
\]
If the scores at the true response are almost surely distinct, the first inequality is an equality.
\end{theorem}

The assumption holds, for example, when the target calibration and test observations are i.i.d. within subgroup $g$ and independent of the training and source data. The residuals are exchangeable because we apply the same map $(x,y)\mapsto y-f(x)$ to each observation. Permuting these residuals permutes the EB and REB scores in the same way. The coverage guarantee holds even when the working model is misspecified, or if the source and target disagree.
 The proof is shown in Supplementary Material Section~\ref{supp-sec:proof-validity}. 

\subsection{Efficiency} 

We next compare the prediction-set lengths of EB and REB with those of the target-only Distance-to-Average (DTA) method \citep{ashour2026}. DTA uses the augmented target-sample mean as its score center. We first present conditions under which we have finite-sample gains in expected length for both EB and REB, and then we study the robustness of REB against misleading sources. 

For any measurable set $C$, define the length of $C$ by the Lebesgue measure,
\[
L(C)=\int_{\mathbb R}\mathbf1\{u\in C\}\,du.
\]
This definition excludes gaps when the set $C$ consists of disconnected intervals. Adding $f(x)$ to each accepted residual $r$ leaves this length unchanged, so we work on the residual scale in the following analysis.

\subsubsection{Finite-Sample Gains in Expected Length}\label{main-sec:finite-sample-efficiency}
Write $C_g^{\mathrm{DTA}}(\alpha)$ for the DTA prediction set applied to the target data, which is an interval \citep{bersson2024}.

\begin{theorem}[Expected Length Gains]\label{main-thm:comparison}
Fix $n_g\ge2$ and $\alpha\in[1/N_g,1)$. Suppose the target residuals are i.i.d. with $R_{gi}=\theta_g+e_{gi}$, where the errors have a finite first absolute moment and a continuous, positive density that is symmetric about zero and nonincreasing on $(0,\infty)$. Use the EB and REB scores with fixed $\epsilon>0$ and gate parameters $c,\kappa>0$. For every finite upper bound $\tau_{\max}^2\ge0$, there exists a positive accuracy tolerance $\delta_{n_g}$ such that fixed source estimates with $|\widehat\mu_{-g}-\theta_g|<\delta_{n_g}$ and $0\le\widehat\tau^2_{-g}\le\tau_{\max}^2$ satisfy
\[
\mathbb E L\bigl(C_g^{\mathrm{EB}}(\alpha)\bigr)
<\mathbb E L\bigl(C_g^{\rm REB}(\alpha)\bigr)
<\mathbb E L\bigl(C_g^{\rm DTA}(\alpha)\bigr).
\]
The expectations are over target calibration samples, with source estimates held fixed.

For $n_g\ge4$, both methods improve on DTA without a prespecified upper bound on $\widehat\tau^2_{-g}$. There exist constants $\delta_{n_g}^{*},C_{n_g}>0$ such that whenever $|\widehat\mu_{-g}-\theta_g|<\delta_{n_g}^{*}$,
\[
 \mathbb E L\bigl(C_g^{\rm DTA}(\alpha)\bigr)
 -\mathbb E L\bigl(C_g^M(\alpha)\bigr)
 \ge \frac{C_{n_g}}{1+\widehat\tau^2_{-g}}
\]
for $M\in\{\mathrm{EB},\mathrm{REB}\}$ and every finite $\widehat\tau^2_{-g}\ge0$.
\end{theorem}

All three methods have the same finite-sample coverage $\lceil N_g(1-\alpha)\rceil/N_g$ under these assumptions. We compare their average lengths over repeated draws of the target calibration sample conditional on the source data. The relative lengths may vary across samples. Under the first set of conditions, EB gives more weight than REB to an accurate estimate $\widehat\mu_{-g}$ and produces shorter sets on average.

Here $\widehat\tau^2_{-g}$ estimates variation among source-group means. In the EB--REB comparison, $\delta_{n_g}$ may depend on $\tau_{\max}^2$. Even when the source means are far apart, their weighted average $\widehat\mu_{-g}$ in \eqref{main-eq:main-source-estimates} can be close to $\theta_g$. For $n_g\ge4$ and $|\widehat\mu_{-g}-\theta_g|<\delta_{n_g}^{*}$, both methods reduce mean length relative to DTA for any finite $\widehat\tau^2_{-g}$. The lower bound on the gain decreases as $\widehat\tau^2_{-g}$ increases.

This variation among source means can persist as source samples grow. In our analysis of SPARCS data (Section~\ref{main-sec:empirical}), for example, we use records from other hospitals to predict log charges at a target hospital $g$. More records from a source hospital $h$ help us estimate its mean residual $\theta_h$ more precisely but do not reduce the gap $|\theta_h-\theta_g|$.

Fix  $n_g$ and the number of subgroups $G$ with $G \ge3$. Assume the source samples are jointly independent of the target sample. Within source $h$, assume that the residuals are i.i.d. with mean $\theta_h$ and assume $\mathbb E|R_{hi}|<\infty$. If each $\theta_h$ is sufficiently close to $\theta_g$ and all $n_h$ are sufficiently large, EB gives the shortest sets on average over both source and target samples, followed by REB and then DTA (see the end of Supplementary Material Section~\hyperref[supp-sec:large-sources]{\ref*{supp-sec:finite-length-proof}}).

\subsubsection{Large-Sample Efficiency}\label{main-sec:oracle-efficiency}
Theorem~\ref{main-thm:comparison} establishes expected length gains at a fixed target sample size under some conditions. Next we evaluate the efficiency as the target sample grows. Write a target residual as $R_g=\theta_g+e_g$, and let $\Pr(|e_g|\le q_{g,\alpha})=1-\alpha$. If the density of $e_g$ is symmetric around zero and nonincreasing on $(0,\infty)$, then the interval $[\theta_g-q_{g,\alpha},\theta_g+q_{g,\alpha}]$ is the shortest prediction interval with coverage probability $1-\alpha$. Therefore, we use this length $2q_{g,\alpha}$ as our oracle benchmark in the following evaluation. For example, if the error distribution is Gaussian with $\alpha=0.1$, this length equals approximately $3.290\sigma_g$.

\begin{theorem}[Oracle-Benchmark Length]\label{main-thm:gated-efficiency}
Fix $\alpha\in(0,1)$. Assume the calibration residuals are i.i.d. with $R_{gi}=\theta_g+e_{gi}$, and the $e_{gi}$'s have a finite first absolute moment and a continuous, positive density $h_g$ that is symmetric about zero and nonincreasing on $(0,\infty)$. Fix $c>0,\kappa\ge1$ in the gating function \eqref{main-eq:main-reb-gate},  and let $0<\epsilon\to0$.
Source estimates may vary with $n_g$ as long as they remain finite and satisfy $\widehat\tau^2_{-g}\ge0$. Then the lengths of the exact prediction sets for DTA and REB converge to $2q_{g,\alpha}$ almost surely and in $L^1$.

If the errors also have finite variance and $\epsilon=O(n_g^{-1})$, 
for $M\in\{\mathrm{DTA},\mathrm{REB}\}$,
\[
 \sqrt{n_g}\,(L(C_g^M(\alpha))-2q_{g,\alpha})
 \ \xrightarrow{d}\ N\!\left(0,\frac{\alpha(1-\alpha)}{h_g(q_{g,\alpha})^2}\right).
\]
On the same target calibration sample,
\[
\mathbb E\,|L(C_g^{\mathrm{REB}}(\alpha))-L(C_g^\mathrm{DTA}(\alpha))|=o(n_g^{-1/2}).
\]
\end{theorem}

Thus the REB prediction set attains the same asymptotic length as target-only DTA, even when the source estimate is inconsistent or the source and target distributions differ. With finite error variance and $\epsilon=O(n_g^{-1})$, the mean absolute difference vanishes faster than $n_g^{-1/2}$, the scale of the sampling error in each length.

For ordinary EB, the effect of a biased source mean depends on how much weight it retains. Suppose $\widehat\mu_{-g}\xrightarrow{p}a\ne\theta_g$ and the EB source weight $1-\widehat a_g(\bar R_g)$, \mbox{evaluated at $r=\bar R_g$}, converges in probability to $w\in[0,1]$. Then
\[
L(C_g^{\rm EB}(\alpha))\xrightarrow{p}2q_\alpha\bigl(w(a-\theta_g)\bigr),
\]
where $q_\alpha(\beta)$ denotes the $(1-\alpha)$ quantile of $|e_g-\beta|$, and $w\in[0,1]$ denotes the probability limit of the EB borrowing weight
$1-\widehat a_g(\bar R_g)
=V_{g,\epsilon}(\bar R_g)/\{\widehat\tau^2_{-g}+V_{g,\epsilon}(\bar R_g)\}$
as $n_g\to\infty$. If $h_g$ is strictly decreasing on $(0,\infty)$ and $w>0$, this limit exceeds $2q_{g,\alpha}$. Thus REB yields a shorter set than EB with probability going to one. If $w=0$, EB also achieves the oracle length. 

We next consider the shape of the exact REB prediction set.

\begin{proposition}[Shape of the REB Prediction Set]\label{main-prop:reb-interval}
Fix $c>0$ and $\kappa\ge1$. For all sufficiently large $n_g$ and $1/N_g\le\alpha<1$, the exact REB prediction set is a single bounded closed interval, possibly a singleton. This holds for every calibration sample, every $\epsilon>0$ and all finite source estimates with $\widehat\tau^2_{-g}\ge0$.
\end{proposition}

For $(c,\kappa)=(2,4)$, $n_g\ge7$ suffices when $\alpha\ge1/N_g$. 
If the desired nominal coverage level is 90\% with $\alpha=0.1$, then the requirement $1/N_g\le\alpha$ becomes $n_g\ge9$.

Even with a biased source mean, both REB endpoints approach those of DTA as $n_g$ grows. Under the assumptions of the second part of Theorem~\ref{main-thm:gated-efficiency}, let $\kappa\ge2$ and suppose \mbox{$\Pr(|\widehat\mu_{-g}-\theta_g|\ge b)\to1$} for some $b>0$. The two lower endpoints and the two upper endpoints both differ by $O_p(n_g^{-1})$. If we also have $\widehat\tau^2_{-g}=O_p(n_g^{-1})$, both differences are $O_p(n_g^{-\kappa/2})$, or $O_p(n_g^{-2})$ for the default gate. Supplementary Material Section~\ref{supp-sec:reb-interval-proof} gives the endpoint equations and proofs.

\subsubsection{Robustness of REB}\label{main-sec:fixed-target-robustness}

To evaluate the effect of disagreement between the target and the source, we add $d$ to every source residual and keep the target calibration residuals fixed. The estimated source mean in \eqref{main-eq:main-source-estimates} becomes $\widehat\mu_{-g}+d$, while $\widehat\tau^2_{-g}$ remains unchanged. Let $L_M(d)$ be the resultant set length after adding $d$ for method $M\in\{\mathrm{EB},\mathrm{REB}\}$, and $L_{\rm DTA}$ be the length of DTA based on the target data. 

\begin{corollary}[Robustness to A Common Source Shift]\label{main-cor:source-shift}
Fix $c>0$, $\kappa>1$ and $\epsilon>0$. Take any sufficiently large $n_g$ and $1/N_g\le\alpha<1$. For every calibration sample, as $|d|\to\infty$ with $n_g$ fixed,
\[
 L_{\rm REB}(d)=L_{\rm DTA}+O(|d|^{1-\kappa}),
 \qquad \frac{L_{\rm EB}(d)}{|d|}\longrightarrow 2.
\]
Each REB endpoint differs from the corresponding DTA endpoint by $O(|d|^{1-\kappa})$.
\end{corollary}

As $|d|\to\infty$, the discrepancy in \eqref{main-eq:main-reb-gate} diverges at both DTA endpoints and the gate tends to zero. For $(c,\kappa)=(2,4)$, the endpoints of REB  differ from the endpoints of DTA at rate $O(|d|^{-3})$, while the EB length is linear in $|d|$. %

\subsection{Implementation Details}\label{main-sec:implementation}
We summarize the complete procedure for  Subgroup-EB and Subgroup-REB in Algorithm~\ref{main-alg:subgroup-eb-reb}. %
For each candidate value $r$, the target-related quantities are re-computed on the augmented sample with $r$. We fix  $(c,\kappa)=(2,4)$ and use a cell-width tolerance of $0.00025$ for numerical rank inversion, except in Figure~\ref{main-fig:source-shift}, where we use $10^{-6}$ to resolve small differences from DTA. See Supplementary Material Section~\ref{supp-sec:computation}.

Given Proposition~\ref{main-prop:reb-interval}, one can instead find the two REB endpoints by bisection. For the numerical comparisons we use the same procedure for both methods. The numerical inversion returns the union of all retained intervals. After merging overlapping or adjacent intervals, the total length is obtained by summing the lengths of the individual intervals. %

The lower bound used in the source precision weights in Section \ref{main-sec:subgroup-eb} is $\delta=10^{-8}$, and the same bound is used for the target sample variance. This lower bound caps the source precision weights and keeps the target variance estimates strictly positive. We adopt $V_{g,\epsilon}(r)=\max\{S_g^{2,+}(r)/N_g,\epsilon\}$ with $\epsilon=\delta/N_g$. This choice of $\epsilon$ satisfies the condition $\epsilon=O(n_g^{-1})$ in Theorem \ref{main-thm:gated-efficiency}. %

\begin{algorithm}[!t]
\caption{Procedure for Subgroup-EB and Subgroup-REB}\label{main-alg:subgroup-eb-reb}
\fontsize{10}{11.5}\selectfont
{\raggedright\noindent\textbf{Input:} Training and calibration samples; target subgroup $g$; covariates $x$; level $\alpha\in(0,1)$; method $M\in\{\mathrm{EB},\mathrm{REB}\}$. Require $G\ge3$ and at least two calibration observations per subgroup.
\par}
\begin{enumerate}
\setlength{\itemsep}{3pt}\setlength{\parsep}{0pt}
\item Fit $f$ on the training data.
\item Obtain the calibration residuals $R_{hi}=Y_{hi}-f(X_{hi})$ for the target and source subgroups.
\item  Compute $\widehat\mu_{-g}$ and $\widehat\tau^2_{-g}$ by \eqref{main-eq:main-source-estimates}.
\item For each candidate value $r$,
\begin{enumerate}
\setlength{\itemsep}{3pt}\setlength{\parsep}{0pt}
\item Compute $\bar R_g^+(r)$, $S_g^{2,+}(r)$ and $V_{g,\epsilon}(r)$ in \eqref{main-eq:main-augmented-moments1} and \eqref{main-eq:main-augmented-moments2}. 
\item Calculate $m_g^{\text{EB}}(r)$ in \eqref{main-eq:main-eb-posterior} for EB, and $m_g^{\text{REB}}(r)$ in \eqref{main-eq:main-reb-center} for REB, using $\widehat a_g(r)$ from \eqref{main-eq:main-eb-weight} and the gate in \eqref{main-eq:main-reb-gate}.
\item Compute the scores $A_{gi}^{M}(r)$ using \eqref{main-eq:main-eb-score} for EB, or \eqref{main-eq:main-reb-score} for REB.
\item  Obtain $p_g^M(r)$ using \eqref{main-eq:main-conformal-set} and accept $r$ if $p_g^M(r)>\alpha$. 
\end{enumerate}
\item Return the numerical approximation to $C_g^M(\alpha)$ using the procedure in Supplementary Material Section~\ref{supp-sec:computation}.
\end{enumerate}
\end{algorithm}

\section{Simulation Studies}\label{main-sec:simulation}

In this section, we evaluate the finite-sample performance of Subgroup-EB and Subgroup-REB introduced in Sections~\ref{main-sec:subgroup-eb} and~\ref{main-sec:subgroup-reb}. Besides Subgroup-EB and Subgroup-REB, we include the following comparison methods. Distance-to-Origin (DTO) is ordinary
split conformal prediction with absolute-residual scores \citep{lei2018predictive}. Distance-to-Average (DTA) uses the augmented sample mean of the target as its center \citep{ashour2026}. Robust Bayes-Assisted Shrinkage with empirical Bayes estimation (RoBAS-EB) and Normal--Normal--Gamma (NNG) use leave-one-out scores from the same framework \citep{ashour2026}, where NNG integrates
location and precision under a conjugate Normal-Gamma prior
\citep{gelman2013}.

\begin{table}[!t]
\caption{Coverage and width averaged over 300 repetitions. The nominal coverage level is 90\%. Numbers inside the parentheses are the Monte Carlo standard errors. Boldface, single underlining and double underlining indicate the three smallest unrounded mean widths, respectively.}\label{main-tab:sim-eb-reb}
\centering\footnotesize
\renewcommand{\arraystretch}{0.88}\setlength{\tabcolsep}{4pt}
\begin{tabular}{lrrrr}
\toprule
&\multicolumn{2}{c}{$n_g=10$}&\multicolumn{2}{c}{$n_g=20$}\\
Method&Coverage&Width&Coverage&Width\\
\midrule
\multicolumn{5}{l}{\textit{Balanced source precision}}\\
DTO / LA-SC & 0.910 (0.005) & 7.122 (0.073) & 0.908 (0.003) & 6.864 (0.051) \\
DTA & 0.918 (0.005) & 4.098 (0.063) & 0.914 (0.003) & 3.707 (0.039) \\
NNG & 0.910 (0.005) & 5.393 (0.067) & 0.908 (0.003) & 5.002 (0.045) \\
RoBAS-EB & 0.917 (0.005) & 4.127 (0.064) & 0.914 (0.003) & 3.714 (0.039) \\
CQR & 0.920 (0.004) & \dunderline{3.929 (0.059)} & 0.916 (0.003) & \dunderline{3.691 (0.039)} \\
Subgroup-EB & 0.918 (0.004) & \textbf{3.899 (0.058)} & 0.917 (0.003) & \underline{3.682 (0.039)} \\
Subgroup-REB & 0.918 (0.004) & \underline{3.916 (0.058)} & 0.917 (0.003) & \textbf{3.681 (0.038)} \\
\addlinespace
\multicolumn{5}{l}{\textit{Unequal source precision}}\\
DTO / LA-SC & 0.910 (0.005) & 7.122 (0.073) & 0.908 (0.003) & 6.864 (0.051) \\
DTA & 0.918 (0.005) & 4.098 (0.063) & 0.914 (0.003) & 3.707 (0.039) \\
NNG & 0.910 (0.005) & 5.393 (0.067) & 0.908 (0.003) & 5.002 (0.045) \\
RoBAS-EB & 0.917 (0.005) & 4.127 (0.064) & 0.914 (0.003) & 3.714 (0.039) \\
CQR & 0.918 (0.004) & \textbf{3.897 (0.058)} & 0.915 (0.003) & \dunderline{3.676 (0.040)} \\
Subgroup-EB & 0.918 (0.004) & \underline{3.900 (0.057)} & 0.915 (0.003) & \underline{3.669 (0.038)} \\
Subgroup-REB & 0.918 (0.004) & \dunderline{3.911 (0.057)} & 0.914 (0.003) & \textbf{3.661 (0.038)} \\
\addlinespace
\multicolumn{5}{l}{\textit{Heteroscedastic, offset 1}}\\
DTO / LA-SC & 0.909 (0.001) & 5.659 (0.045) & 0.903 (0.001) & 5.361 (0.038) \\
DTA & 0.907 (0.001) & 4.613 (0.050) & 0.904 (0.001) & \dunderline{4.198 (0.042)} \\
NNG & 0.908 (0.001) & 4.954 (0.047) & 0.902 (0.001) & 4.577 (0.039) \\
RoBAS-EB & 0.908 (0.001) & 4.657 (0.050) & 0.904 (0.001) & 4.230 (0.043) \\
CQR & 0.908 (0.001) & \dunderline{4.549 (0.051)} & 0.904 (0.001) & 4.213 (0.042) \\
Subgroup-EB & 0.908 (0.001) & \textbf{4.424 (0.048)} & 0.904 (0.001) & \underline{4.134 (0.041)} \\
Subgroup-REB & 0.908 (0.001) & \underline{4.435 (0.048)} & 0.903 (0.001) & \textbf{4.132 (0.041)} \\
\addlinespace
\multicolumn{5}{l}{\textit{Isolated target conflict}}\\
DTO / LA-SC & 0.908 (0.005) & 9.002 (0.062) & 0.900 (0.004) & 8.769 (0.048) \\
DTA & 0.896 (0.005) & \textbf{3.798 (0.060)} & 0.898 (0.004) & \textbf{3.557 (0.041)} \\
NNG & 0.908 (0.005) & 6.289 (0.058) & 0.900 (0.004) & 5.915 (0.043) \\
RoBAS-EB & 0.896 (0.005) & \underline{3.806 (0.061)} & 0.898 (0.004) & \dunderline{3.558 (0.041)} \\
CQR & 0.908 (0.005) & 9.005 (0.065) & 0.900 (0.004) & 8.782 (0.050) \\
Subgroup-EB & 0.908 (0.005) & 8.765 (0.071) & 0.900 (0.004) & 8.180 (0.074) \\
Subgroup-REB & 0.896 (0.005) & \dunderline{3.808 (0.061)} & 0.898 (0.004) & \underline{3.558 (0.041)} \\
\addlinespace
\bottomrule
\end{tabular}
\end{table}

We also include two non-Bayesian methods: conformalized quantile regression (CQR)
\citep{romano2019cqr} and locally adaptive split conformal
prediction (LA-SC) \citep{lei2018predictive}. In the simulations, CQR uses the empirical 5th and 95th percentiles of the pooled source residuals. LA-SC uses a constant scale and hence gives the same results as DTO. All methods share
the fitted predictor $f$ and target calibration samples. Supplementary Material Section~\ref{supp-sec:computation-comparators} provides
implementation details for all the methods.

We generate Gaussian residuals conditional on the fitted prediction functions. In Table~\ref{main-tab:sim-eb-reb}, the number of subgroups is $G=12$, with one subgroup as the target and the remaining 11 subgroups serving as the sources. For each target, we draw 1000 independent test residuals given the subgroup parameters. Coverage is the fraction of these residuals in the prediction set on the residual scale. Width is the total length $L(C)$ of the prediction set. Source estimation excludes target-calibration samples. 

\begin{table}[!t]
\caption{Effect of the number of available subgroups at fixed $n_g=10$, based on 300 paired repetitions in each scenario. The table reports coverage and mean width. The total $G$ includes one target and $G-1$ sources. Numbers inside the parentheses are Monte Carlo standard errors. Mean widths are ranked within each row as in Table~\ref{main-tab:sim-eb-reb}.}\label{main-tab:sim-group-counts}
\centering\footnotesize
\renewcommand{\arraystretch}{0.91}\setlength{\tabcolsep}{2pt}
\resizebox{\textwidth}{!}{\begin{tabular}{lrrrrrr}
\toprule
\multicolumn{7}{l}{\textit{Balanced source precision}}\\
$G$&\multicolumn{2}{c}{CQR}&\multicolumn{2}{c}{Subgroup-EB}&\multicolumn{2}{c}{Subgroup-REB}\\
&Coverage&Width&Coverage&Width&Coverage&Width\\
6 & 0.920 (0.004) & \dunderline{3.960 (0.060)} & 0.919 (0.004) & \textbf{3.930 (0.059)} & 0.919 (0.004) & \underline{3.941 (0.059)} \\
12 & 0.920 (0.004) & \dunderline{3.929 (0.059)} & 0.918 (0.004) & \textbf{3.899 (0.058)} & 0.918 (0.004) & \underline{3.916 (0.058)} \\
24 & 0.919 (0.004) & \underline{3.900 (0.058)} & 0.918 (0.004) & \textbf{3.888 (0.058)} & 0.918 (0.004) & \dunderline{3.906 (0.058)} \\
48 & 0.919 (0.004) & \underline{3.890 (0.058)} & 0.918 (0.004) & \textbf{3.883 (0.058)} & 0.918 (0.004) & \dunderline{3.901 (0.058)} \\
\addlinespace
\multicolumn{7}{l}{\textit{Unequal source precision}}\\
$G$&\multicolumn{2}{c}{CQR}&\multicolumn{2}{c}{Subgroup-EB}&\multicolumn{2}{c}{Subgroup-REB}\\
&Coverage&Width&Coverage&Width&Coverage&Width\\
6 & 0.919 (0.004) & \underline{3.912 (0.058)} & 0.917 (0.004) & \textbf{3.909 (0.058)} & 0.917 (0.004) & \dunderline{3.923 (0.058)} \\
12 & 0.918 (0.004) & \textbf{3.897 (0.058)} & 0.918 (0.004) & \underline{3.900 (0.057)} & 0.918 (0.004) & \dunderline{3.911 (0.057)} \\
24 & 0.919 (0.004) & \underline{3.897 (0.058)} & 0.918 (0.004) & \textbf{3.891 (0.057)} & 0.918 (0.004) & \dunderline{3.905 (0.057)} \\
48 & 0.919 (0.004) & \underline{3.894 (0.058)} & 0.918 (0.004) & \textbf{3.891 (0.057)} & 0.918 (0.004) & \dunderline{3.907 (0.058)} \\
\addlinespace
\multicolumn{7}{l}{\textit{Heteroscedastic, offset 1}}\\
$G$&\multicolumn{2}{c}{CQR}&\multicolumn{2}{c}{Subgroup-EB}&\multicolumn{2}{c}{Subgroup-REB}\\
&Coverage&Width&Coverage&Width&Coverage&Width\\
6 & 0.906 (0.001) & \dunderline{4.679 (0.056)} & 0.907 (0.001) & \textbf{4.439 (0.048)} & 0.907 (0.001) & \underline{4.444 (0.048)} \\
12 & 0.908 (0.001) & \dunderline{4.549 (0.051)} & 0.908 (0.001) & \textbf{4.424 (0.048)} & 0.908 (0.001) & \underline{4.435 (0.048)} \\
24 & 0.907 (0.001) & \dunderline{4.471 (0.049)} & 0.907 (0.001) & \textbf{4.414 (0.048)} & 0.907 (0.001) & \underline{4.427 (0.048)} \\
48 & 0.907 (0.001) & \dunderline{4.434 (0.048)} & 0.907 (0.001) & \textbf{4.405 (0.048)} & 0.907 (0.001) & \underline{4.420 (0.048)} \\
\addlinespace
\multicolumn{7}{l}{\textit{Isolated target conflict}}\\
$G$&\multicolumn{2}{c}{CQR}&\multicolumn{2}{c}{Subgroup-EB}&\multicolumn{2}{c}{Subgroup-REB}\\
&Coverage&Width&Coverage&Width&Coverage&Width\\
6 & 0.908 (0.005) & \dunderline{9.023 (0.066)} & 0.908 (0.005) & \underline{8.645 (0.080)} & 0.896 (0.005) & \textbf{3.808 (0.061)} \\
12 & 0.908 (0.005) & \dunderline{9.005 (0.065)} & 0.908 (0.005) & \underline{8.765 (0.071)} & 0.896 (0.005) & \textbf{3.808 (0.061)} \\
24 & 0.908 (0.005) & \dunderline{9.009 (0.063)} & 0.908 (0.005) & \underline{8.819 (0.065)} & 0.896 (0.005) & \textbf{3.808 (0.061)} \\
48 & 0.908 (0.005) & \dunderline{8.994 (0.063)} & 0.908 (0.005) & \underline{8.860 (0.065)} & 0.896 (0.005) & \textbf{3.807 (0.061)} \\
\addlinespace
\bottomrule\end{tabular}}
\end{table}

We design four scenarios including balanced sources, unequal source precision, heteroscedasticity and source-target conflicts. Source precision refers to $n_h/\sigma_h^2$, the inverse sampling variance of the mean residual $\bar R_h$ in source subgroup $h$.
\begin{itemize}
    \item[(1)] {\spaceskip=0.25em plus 0.2em minus 0.08em Balanced sources: the target location and the 11 source locations are independently drawn from $N(2,0.15^2)$; the standard deviation is one for all subgroups; each of the 11 sources contains 20 observations.\par}
    \item[(2)] Unequal source precision: the locations are drawn as in (1), and the target standard deviation remains one; 6 of the 11 sources contain 40 observations each with standard deviation 0.5, and the remaining 5 sources each contain 5 observations with standard deviation two.
\item[(3)] Heteroscedastic: subgroup locations are drawn independently from $N(0,0.15^2)$, with $\log\sigma_g\sim N(0,0.55^2)$; a constant offset 1 is added to all calibration and test residuals. This offset represents a biased prediction function.
\item[(4)] Isolated target conflict: the target location is drawn from $\{-3,3\}$ with equal probabilities in each replication. The 11 source locations are drawn from $N(0,0.10^2)$. The standard deviation is one for all subgroups.
\end{itemize}
In scenarios (3) and (4), each source contributes $n_g$ observations. For the heteroscedastic scenario, each subgroup is treated as the target once and the results are averaged over all 12 targets within each replication. For the other three scenarios, we evaluate one designated target per replication.

Table~\ref{main-tab:sim-eb-reb} summarizes the results over 300 replications at 90\% nominal coverage level with $n_g=10,20$. For all methods, the empirical coverage is close to 90\%.  Across all scenarios and at both $n_g$ values, REB comes within 0.5\% of the smallest mean width. EB has the smallest mean width under balanced sources at $n_g=10$ (3.899), and REB has the smallest at $n_g=20$ (3.681). Under the scenario of unequal source precision with $n_g=10$, CQR has the smallest mean width (3.897), while the mean width is 3.900 for EB. At $n_g=20$, REB obtains the smallest mean width (3.661).

The heteroscedastic scenario shows a similar pattern: EB gives the smallest mean
width at $n_g=10$, and REB gives the smallest at $n_g=20$.
At $n_g=10$, EB and REB reduce the mean width of DTA
by 4.1\% and 3.9\%, respectively.

In contrast, under the scenario of isolated target conflict, REB reduces the mean width by over 56\% relative to EB at $n_g=10, 20$. Specifically, at $n_g=10$, the mean widths of EB and CQR  are 8.765 and 9.005, whereas the mean width of REB is 3.808, close to the mean width of DTA (3.798).
At $n_g=20$, REB has a mean width of 3.558, compared with 8.180 for EB and 3.557 for DTA.

To evaluate how the number of source subgroups affects borrowing in CQR, EB and REB, we fix $n_g=10$ and vary the total subgroup count $G\in\{6,12,24,48\}$. As $G$ increases, we add sources while keeping the target samples fixed. In Scenario (3), we average over the same 12 targets at each $G$. The results are reported in
Table~\ref{main-tab:sim-group-counts}. Under compatible sources, increasing the number of source subgroups moderately shortens intervals, although REB efficiency is not monotonic under unequal source precision. Under the isolated-conflict scenario, EB intervals grow wider as the number of sources increases, while REB stays close to DTA. 

Additional paired comparisons are reported in Supplementary Material Section \ref{supp-sec:pairedcomparisons}. 

To see how the effect of borrowing changes as the sources move away from the target numerically, we apply the common shift $d$ in Corollary~\ref{main-cor:source-shift} to Scenario (1). Within each replication, we  shift all 11 sources by $d$, and keep the target fixed. Let $|d|$ take values from 0 to 3 in steps of 0.05. At each grid point, we compute the width difference from DTA  at $\pm|d|$, and average the two differences within each replication.

\begin{figure}[!htbp]
\centering
\includegraphics[width=\linewidth]{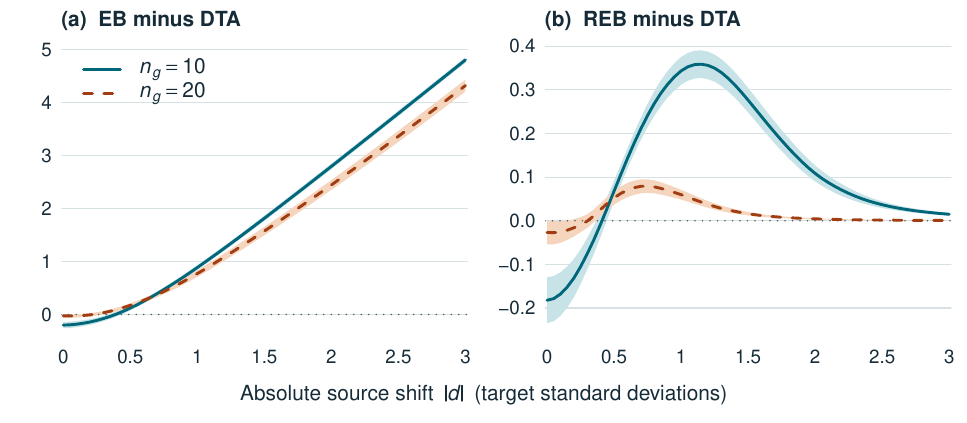}
\caption{Mean paired width differences of EB/REB relative to DTA under a common source shift $d$. Positive values indicate that EB/REB produce wider sets compared to DTA. The shaded area gives the $\pm2$ Monte Carlo standard errors over 300 replications. The vertical scales are different in the two subfigures.}\label{main-fig:source-shift}
\end{figure}

From Figure~\ref{main-fig:source-shift}, we can see that   at moderately small $|d|$, the length difference of EB/REB relative to DTA remains negative, suggesting gains from borrowing. At $n_g=10$, REB reduces mean width relative to DTA by 0.182 when $d=0$.  When $|d|=1$, a shift of one target standard deviation raises mean width above DTA by 0.343 for REB, and 0.888 for EB.  When $|d|$ increases to three, the excess width falls to 0.015 for REB and rises to 4.807 for EB. For $n_g=20$, the largest observed excess for REB is 0.079 at $|d|=0.75$, showing the robustness of REB.

\FloatBarrier

\newpage

\section{Hospital Charge  Prediction}\label{main-sec:empirical}

\subsection{Preparation}

We analyze the four cohorts described in Section~\ref{main-sec:intro}. We treat each of the 25 hospitals in turn as the target. For each target hospital, we evaluate statewide borrowing from the other 24 study hospitals.

For each chosen target hospital, at the other 24 source hospitals, we randomly select 50 records from each of the four cohorts. We use these 4,800 records to fit a single random forest $f$ to predict the natural logarithm of total charges. The predictors in the random forest model are age group, sex, race, ethnicity and admission type. Within each cohort, we use the remaining records from the source hospitals to estimate the source parameters. For each target hospital, we keep the fitted $f$ and source samples fixed across all 100 splits.  

For each split and each cohort at the target hospital, we randomly select 40\% of the records for testing, rounded down and bounded between 40 and 200 records. We then draw $n_g=10$ or $20$ calibration records from the remaining records. We construct the target ranks from the $n_g$ calibration residuals and the candidate residual.

We compare the same eight methods in Section~\ref{main-sec:simulation} at a nominal coverage level of $90\%$. All methods use the same splits at a given $n_g$. Within each split, we calculate the fraction of test responses that fall in their prediction sets and the mean set width on the log-charge scale. We average these quantities over 100 splits. We include Monte Carlo standard errors that quantify variability due to random splitting conditional on the observed records and fitted models. 

\subsection{Statewide borrowing}\label{main-sec:statewide-results}
Table~\ref{main-tab:common25-ng10} summarizes the results for all 25 hospitals. For each cohort and split, we average coverage and width across hospitals. We then average over the 100 splits. At $n_g=10,20$, REB achieves $90.3\%$ to $91.2\%$ mean coverage rates, close to those of DTA, and in the meantime REB has smaller mean widths than DTA in all four cohorts.

\begin{table}[!htbp]
\caption{Statewide borrowing across 25 target hospitals. Mean coverage (top) and width (bottom) over 100 splits. Numbers inside
the parentheses are Monte Carlo standard errors.  Boldface, single underlining and double underlining mark the three smallest unrounded mean widths, respectively.}\label{main-tab:common25-ng10}\label{main-tab:common21-primary}
\centering\footnotesize\renewcommand{\arraystretch}{1.07}\setlength{\tabcolsep}{4pt}
\resizebox{\textwidth}{!}{\begin{tabular}{@{}lrrrr@{}}\toprule
Method & Pneumonia & Heart failure & Hip replacement & Knee replacement\\\midrule
\multicolumn{5}{@{}l}{\textit{A. $n_g=10$}}\\[2pt]
DTO & \shortstack[r]{0.9099\\3.0913 (0.0181)} & \shortstack[r]{0.9097\\3.1909 (0.0173)} & \shortstack[r]{0.9100\\2.5265 (0.0154)} & \shortstack[r]{0.9109\\2.2168 (0.0142)} \\[3pt]
DTA & \shortstack[r]{0.9071\\\dunderline{2.6173 (0.0178)}} & \shortstack[r]{0.9111\\\dunderline{2.7109 (0.0186)}} & \shortstack[r]{0.9087\\\underline{2.0710 (0.0146)}} & \shortstack[r]{0.9111\\1.9374 (0.0160)} \\[3pt]
NNG & \shortstack[r]{0.9085\\2.7436 (0.0178)} & \shortstack[r]{0.9094\\2.8243 (0.0172)} & \shortstack[r]{0.9093\\2.2661 (0.0148)} & \shortstack[r]{0.9115\\2.0239 (0.0151)} \\[3pt]
RoBAS-EB & \shortstack[r]{0.9073\\2.6293 (0.0181)} & \shortstack[r]{0.9111\\2.7271 (0.0185)} & \shortstack[r]{0.9088\\2.1004 (0.0152)} & \shortstack[r]{0.9109\\\dunderline{1.9271 (0.0157)}} \\[3pt]
CQR & \shortstack[r]{0.9102\\3.1949 (0.0191)} & \shortstack[r]{0.9087\\3.2445 (0.0194)} & \shortstack[r]{0.9131\\2.4983 (0.0143)} & \shortstack[r]{0.9101\\2.2108 (0.0120)} \\[3pt]
LA-SC & \shortstack[r]{0.9096\\3.2845 (0.0224)} & \shortstack[r]{0.9093\\3.4102 (0.0239)} & \shortstack[r]{0.9116\\2.5170 (0.0156)} & \shortstack[r]{0.9123\\2.2622 (0.0149)} \\[3pt]
\addlinespace[2pt]
Subgroup-EB & \shortstack[r]{0.9074\\\textbf{2.6135 (0.0186)}} & \shortstack[r]{0.9107\\\textbf{2.6954 (0.0184)}} & \shortstack[r]{0.9090\\\dunderline{2.0715 (0.0149)}} & \shortstack[r]{0.9116\\\underline{1.9006 (0.0154)}} \\[3pt]
Subgroup-REB & \shortstack[r]{0.9074\\\underline{2.6163 (0.0185)}} & \shortstack[r]{0.9108\\\underline{2.7003 (0.0183)}} & \shortstack[r]{0.9089\\\textbf{2.0614 (0.0148)}} & \shortstack[r]{0.9115\\\textbf{1.8978 (0.0152)}} \\[3pt]
\midrule
\multicolumn{5}{@{}l}{\textit{B. $n_g=20$}}\\[2pt]
DTO & \shortstack[r]{0.9047\\2.8821 (0.0113)} & \shortstack[r]{0.9053\\3.0010 (0.0114)} & \shortstack[r]{0.9061\\2.3049 (0.0092)} & \shortstack[r]{0.9034\\2.0038 (0.0095)} \\[3pt]
DTA & \shortstack[r]{0.9055\\\dunderline{2.3160 (0.0114)}} & \shortstack[r]{0.9045\\\dunderline{2.3877 (0.0104)}} & \shortstack[r]{0.9058\\\underline{1.7739 (0.0081)}} & \shortstack[r]{0.9034\\\dunderline{1.6296 (0.0088)}} \\[3pt]
NNG & \shortstack[r]{0.9048\\2.4870 (0.0110)} & \shortstack[r]{0.9051\\2.5801 (0.0099)} & \shortstack[r]{0.9056\\2.0032 (0.0086)} & \shortstack[r]{0.9034\\1.7625 (0.0090)} \\[3pt]
RoBAS-EB & \shortstack[r]{0.9055\\2.3222 (0.0118)} & \shortstack[r]{0.9048\\2.4012 (0.0104)} & \shortstack[r]{0.9060\\1.7934 (0.0085)} & \shortstack[r]{0.9034\\1.6320 (0.0087)} \\[3pt]
CQR & \shortstack[r]{0.9049\\2.9800 (0.0123)} & \shortstack[r]{0.9053\\3.0408 (0.0128)} & \shortstack[r]{0.9060\\2.2826 (0.0082)} & \shortstack[r]{0.9049\\2.0462 (0.0079)} \\[3pt]
LA-SC & \shortstack[r]{0.9044\\3.0134 (0.0136)} & \shortstack[r]{0.9058\\3.1421 (0.0160)} & \shortstack[r]{0.9066\\2.3008 (0.0095)} & \shortstack[r]{0.9047\\2.0306 (0.0092)} \\[3pt]
\addlinespace[2pt]
Subgroup-EB & \shortstack[r]{0.9055\\\textbf{2.3130 (0.0116)}} & \shortstack[r]{0.9048\\\textbf{2.3861 (0.0102)}} & \shortstack[r]{0.9058\\\dunderline{1.7741 (0.0082)}} & \shortstack[r]{0.9037\\\textbf{1.6210 (0.0087)}} \\[3pt]
Subgroup-REB & \shortstack[r]{0.9056\\\underline{2.3140 (0.0116)}} & \shortstack[r]{0.9048\\\underline{2.3872 (0.0103)}} & \shortstack[r]{0.9059\\\textbf{1.7722 (0.0082)}} & \shortstack[r]{0.9034\\\underline{1.6213 (0.0087)}} \\[3pt]
\bottomrule\end{tabular}}
\end{table}

From the results in Table~\ref{main-tab:common25-ng10}, REB obtains the smallest mean width for both hip and knee replacement at $n_g=10$ among all the methods. For the pneumonia and heart failure cohorts, EB achieves the smallest mean width and REB follows closely as the second-best. EB has the smallest mean width for pneumonia, heart failure and knee replacement at $n_g=20$. REB has the smallest mean width for hip replacement. Across all four cohorts at $n_g=20$, the mean widths of EB and REB differ by less than $0.12\%$.

In Table~\ref{main-tab:statewide-gains}, we present the paired width differences among methods of REB, EB and DTA with the same splits. We  subtract  the width of the second method from that of the first at each split. Within each cohort, we average the paired differences across hospitals within each split. Among the 100 hospital--cohort pairs, REB has a smaller mean interval width than DTA in 68 pairs at $n_g=10$ and 66 at $n_g=20$.

The largest gain of REB over DTA happens in the cohort of knee replacement, where REB reduces the mean width by $2.04\%$ (22 of 25 hospitals) at $n_g=10$, and by $0.51\%$ (18 hospitals) at $n_g=20$. For pneumonia, the difference at $n_g=10$ is close to zero and smaller than its standard error. For hip replacement at $n_g=10$, EB shows almost no improvement over DTA, while REB reduces the mean width by $0.0096$ relative to DTA and reduces the mean width by $0.0101$ (s.e.\ $0.0013$) relative to EB with nearly identical coverage ($90.89\%$ and $90.90\%$). Supplementary Material Section~\ref{supp-sec:additional-hospital} reports comparisons with the other five comparison methods, borrowing diagnostics and individual hospital results.

\begin{table}[!htbp]
\caption{Paired width comparisons across 25 target hospitals under statewide borrowing. Negative differences favor the first method. Numbers inside
the parentheses are Monte Carlo standard errors. The last two columns report the percentage width reduction of REB relative to DTA and the number of hospitals where REB has smaller mean width than DTA.}\label{main-tab:statewide-gains}
\centering\footnotesize
\setlength{\tabcolsep}{3.3pt}\renewcommand{\arraystretch}{1.14}
\resizebox{\textwidth}{!}{\begin{tabular}{@{}llrrrrr@{}}\toprule
 & & \multicolumn{3}{c}{Mean paired width difference} & \multicolumn{2}{c@{}}{REB vs.\ DTA}\\
\cmidrule(lr){3-5}\cmidrule(l){6-7}
$n_g$ & Cohort & EB $-$ DTA & REB $-$ DTA & REB $-$ EB & Gain (\%) & Hospitals\\\midrule
10 & Pneumonia & $-$0.0038 (0.0039) & $-$0.0010 (0.0033) & 0.0028 (0.0010) & 0.04 & 15\\
10 & Heart failure & $-$0.0155 (0.0040) & $-$0.0106 (0.0033) & 0.0049 (0.0010) & 0.39 & 16\\
10 & Hip replacement & 0.0005 (0.0029) & $-$0.0096 (0.0021) & $-$0.0101 (0.0013) & 0.47 & 15\\
10 & Knee replacement & $-$0.0368 (0.0029) & $-$0.0396 (0.0021) & $-$0.0028 (0.0014) & 2.04 & 22\\
\midrule
20 & Pneumonia & $-$0.0029 (0.0016) & $-$0.0019 (0.0013) & 0.0010 (0.0004) & 0.08 & 19\\
20 & Heart failure & $-$0.0015 (0.0016) & $-$0.0005 (0.0013) & 0.0010 (0.0004) & 0.02 & 14\\
20 & Hip replacement & 0.0001 (0.0013) & $-$0.0017 (0.0008) & $-$0.0019 (0.0007) & 0.10 & 15\\
20 & Knee replacement & $-$0.0086 (0.0011) & $-$0.0083 (0.0008) & 0.0003 (0.0005) & 0.51 & 18\\\bottomrule\end{tabular}}
\end{table}

\subsection{Differences between source and target hospitals}\label{main-sec:hospitalexplain}

To study how source--target discrepancy affects these comparisons, we evaluate the standardized difference $D_g(r)$ in \eqref{main-eq:main-reb-gate}, and the EB and REB source weights at the target sample mean $r=\bar R_g$. We perform the calculations in each split, and average them over the 100 splits to obtain $\bar D$ for each hospital--cohort pair. Because the gate \eqref{main-eq:main-reb-gate} retains half of the EB weight at $D_g(r)=2$, we stratify the pairs according to whether 
$\bar D\leq2$ or $\bar D>2$ in Table~\ref{main-tab:hospital-regimes-local}. For both methods, we recompute their augmented weights at every candidate residual.

\begin{table}[!htbp]
\caption{Mean source weights at $r=\bar R_g$, empirical coverage and paired width differences. Panel A compares the same 60 hospital--cohort pairs under statewide and local (25\,km) sources; Panels B and C stratify pairs by the 100-split mean standardized difference $\bar D$. Negative differences favor the first method. Numbers inside the parentheses are Monte Carlo standard errors.}\label{main-tab:hospital-regimes-local}
\centering\footnotesize
\setlength{\tabcolsep}{2.0pt}\renewcommand{\arraystretch}{1.19}
\resizebox{\textwidth}{!}{\begin{tabular}{@{}llrrrrrrrrr@{}}\toprule
 & & & \multicolumn{2}{c}{Source weight} & \multicolumn{2}{c}{Coverage} & DTA & \multicolumn{3}{c@{}}{Mean paired width difference}\\
\cmidrule(lr){4-5}\cmidrule(lr){6-7}\cmidrule(l){9-11}
$n_g$ &   & Pairs & EB & REB & EB & REB & width & EB $-$ DTA & REB $-$ DTA & REB $-$ EB\\\midrule
\multicolumn{11}{@{}l}{\textit{A. Same 15 target hospitals, all four cohorts}}\\[2pt]
10 & Statewide & 60 & 0.102 & 0.088 & 0.9095 & 0.9094 & 2.3620 & 0.0006\,{\scriptsize (0.0025)} & $-$0.0052\,{\scriptsize (0.0019)} & $-$0.0058\,{\scriptsize (0.0009)}\\
10 & Local & 60 & 0.240 & 0.178 & 0.9095 & 0.9092 & 2.3620 & 0.0431\,{\scriptsize (0.0031)} & $-$0.0029\,{\scriptsize (0.0024)} & $-$0.0460\,{\scriptsize (0.0015)}\\
\addlinespace[2pt]
20 & Statewide & 60 & 0.060 & 0.052 & 0.9044 & 0.9044 & 2.0309 & $-$0.0010\,{\scriptsize (0.0010)} & $-$0.0016\,{\scriptsize (0.0007)} & $-$0.0006\,{\scriptsize (0.0004)}\\
20 & Local & 60 & 0.180 & 0.127 & 0.9045 & 0.9043 & 2.0309 & 0.0238\,{\scriptsize (0.0022)} & 0.0010\,{\scriptsize (0.0012)} & $-$0.0228\,{\scriptsize (0.0014)}\\
\midrule
\multicolumn{11}{@{}l}{\textit{B. Statewide sources, all 25 target hospitals}}\\[2pt]
10 & $\bar D\le2$ & 95 & 0.101 & 0.092 & 0.9093 & 0.9092 & 2.3724 & $-$0.0258\,{\scriptsize (0.0015)} & $-$0.0197\,{\scriptsize (0.0012)} & 0.0060\,{\scriptsize (0.0004)}\\
10 & $\bar D>2$ & 5 & 0.078 & 0.022 & 0.9177 & 0.9175 & 1.6080 & 0.2113\,{\scriptsize (0.0133)} & 0.0710\,{\scriptsize (0.0057)} & $-$0.1402\,{\scriptsize (0.0088)}\\
\addlinespace[2pt]
20 & $\bar D\le2$ & 95 & 0.060 & 0.055 & 0.9051 & 0.9051 & 2.0638 & $-$0.0051\,{\scriptsize (0.0007)} & $-$0.0036\,{\scriptsize (0.0006)} & 0.0014\,{\scriptsize (0.0002)}\\
20 & $\bar D>2$ & 5 & 0.042 & 0.011 & 0.9020 & 0.9020 & 1.3236 & 0.0315\,{\scriptsize (0.0049)} & 0.0063\,{\scriptsize (0.0012)} & $-$0.0252\,{\scriptsize (0.0038)}\\
\midrule
\multicolumn{11}{@{}l}{\textit{C. Local sources within 25\,km, 15 target hospitals}}\\[2pt]
10 & $\bar D\le2$ & 50 & 0.233 & 0.198 & 0.9092 & 0.9091 & 2.5073 & $-$0.0043\,{\scriptsize (0.0032)} & $-$0.0057\,{\scriptsize (0.0026)} & $-$0.0014\,{\scriptsize (0.0011)}\\
10 & $\bar D>2$ & 10 & 0.279 & 0.081 & 0.9111 & 0.9094 & 1.6353 & 0.2799\,{\scriptsize (0.0106)} & 0.0106\,{\scriptsize (0.0047)} & $-$0.2693\,{\scriptsize (0.0081)}\\
\addlinespace[2pt]
20 & $\bar D\le2$ & 49 & 0.168 & 0.142 & 0.9041 & 0.9041 & 2.1580 & 0.0006\,{\scriptsize (0.0019)} & $-$0.0009\,{\scriptsize (0.0014)} & $-$0.0015\,{\scriptsize (0.0007)}\\
20 & $\bar D>2$ & 11 & 0.231 & 0.062 & 0.9063 & 0.9055 & 1.4646 & 0.1273\,{\scriptsize (0.0074)} & 0.0096\,{\scriptsize (0.0018)} & $-$0.1177\,{\scriptsize (0.0065)}\\
\bottomrule\end{tabular}}
\end{table}

Under statewide borrowing, 95 of the 100 pairs satisfy $\bar D\le2$ at both $n_g=10,20$ by the results of Panel B in Table~\ref{main-tab:hospital-regimes-local}. Across these compatible pairs, REB retains most of the EB weight ($0.092$ versus $0.101$ on average at $n_g=10$), and REB reduces the mean width relative to DTA by $0.83\%$ at $n_g=10$ and $0.17\%$ at $n_g=20$, and the REB mean width reductions are slightly smaller than those of EB.

In contrast, for the five pairs with $\bar D>2$, the target-only method DTA obtains the shortest sets among the three methods. Here REB reduces the mean source weight from 0.078 under EB to 0.022 when $n_g=10$. It also reduces the average extra width relative to DTA from 0.2113 to 0.0710. At $n_g=20$, this extra width decreases further from 0.0315 under EB to 0.0063 under REB.

\subsection{Borrowing from nearby hospitals}\label{main-sec:local-borrowing}

Although one might restrict sources to geographically close hospitals, the neighboring hospitals can still differ substantially in procedure charges. To study the effect of local sources, we examine the 15 target hospitals with at least two other study hospitals within a 25\,km radius.
We compare the results under the statewide sources of all 24 other hospitals with the local 25\,km sources.  We fix the fitted predictors and target splits and re-estimate only \eqref {main-eq:main-source-estimates}.

Local sources have smaller estimated between-hospital variance $\widehat\tau^2_{-g}$ on average, making the source weight of EB larger. As shown in Panel A of Table~\ref{main-tab:hospital-regimes-local}, restricting sources to 25\,km increases the mean EB weight across the 60 pairs from $0.102$ to $0.240$ at $n_g=10$ and from $0.060$ to $0.180$ at $n_g=20$. When only the local sources are used, REB has shorter average intervals than EB in all four cohorts at both calibration sizes, reducing the overall mean width by $1.9\%$ and $1.1\%$, respectively.

The overall difference in mean widths  between  REB and DTA is small, though cohort-level results vary as shown in Panel A of Table~\ref{supp-tab:high-conflict-surgical} in the Supplementary Material. At $n_g=10$,   local source-target discrepancies lead to wider intervals under EB than under DTA  in the cohorts of hip and knee replacement. And for these two cohorts, REB reduces mean width below DTA by $1.02\%$ and $0.61\%$, respectively. At $n_g=20$, there is a $0.62\%$ reduction for the cohort of hip replacement.

Then we stratify the 60 local pairs by $\bar D$ and present the results in Panel C of Table~\ref{main-tab:hospital-regimes-local}. When $\bar D\le2$, EB and REB differ little. When $\bar D>2$, the gains of REB over EB are substantial.  Specifically, when $\bar D>2$, REB brings the mean local weight down from $0.279$ to $0.081$ at $n_g=10$ and from $0.231$ to $0.062$ at $n_g=20$. This corresponds to reductions of $14.1\%$ and $7.4\%$ in the mean width compared with EB, and the mean widths of REB remain only slightly above those of DTA. Much of this gain comes from two hospitals in the replacement cohorts, presented in the detailed analysis of Table~\ref{supp-tab:high-conflict-surgical} in the Supplementary Material.

\FloatBarrier
\section{Discussion}\label{main-sec:discussion}
{\emergencystretch=2em
We propose two empirical Bayes methods for conformal prediction named Subgroup-EB and Subgroup-REB. Both methods borrow information from source subgroups. Even with a misspecified model, symmetric augmentation ensures that we have finite-sample coverage guarantees given that the target observations are conditionally exchangeable. By Theorem~\ref{main-thm:comparison}, a sufficiently reliable source ensures that both EB and REB produce prediction sets with strictly smaller expected lengths than those from the target-only DTA method. Even with persistent bias in source subgroups, REB can achieve interval lengths of the oracle benchmark by Theorem~\ref{main-thm:gated-efficiency}. In contrast, ordinary EB converges to a strictly wider limit whenever it retains positive weight on a biased source center under some conditions.

\par}

We observe these theoretical features in our finite-sample simulations. If the source data agree well with the target, REB gets nearly the same efficiency benefit as EB. If the source and target differ greatly, ordinary EB produces much wider intervals while REB remains close to the target-only DTA result.

The benefits of information borrowing differ across hospitals, cohorts, and the choice of source pool in our New York SPARCS analysis. When borrowing from all the other study hospitals, REB has smaller mean widths than DTA for all four cohorts.
When we only include hospitals within 25 km as the sources,  the EB weight of the source increases due to the smaller differences among the sources. When targets differ greatly from the sources, REB works better than ordinary EB and the REB width stays close to that of DTA.

The coverage guarantees hold for prespecified subgroups. One promising direction for future work is to combine information borrowing with covariate-adaptive conformal scores. This extension will require separate development and validation.

\section*{Funding}
The first author was supported by NSFC Grants 12671343 and 12331009. The third author was supported by NSFC Grants  12625114 and 12331009.

\section*{Supplementary Material}
\paragraph*{Proofs}
{Supplementary Material Section~\ref{supp-sec:proofs} provides proofs of the theorems %
in Section~\ref{main-sec:method}. }

\paragraph*{Computational Details}
{Section~\ref{supp-sec:computation-comparators} of the Supplementary Material describes the numerical implementation of the proposed and comparison methods.}

\paragraph*{Additional Numerical Results}
{Section~\ref{supp-sec:additional-simulations} reports additional numerical results.}

\section*{Statement on AI use}
Generative AI is used in implementing simulations, checking numerical results, verifying proofs and polishing the manuscript.

\clearpage
\pdfbookmark[0]{Supplementary Material}{supplement}
\setcounter{section}{0}
\setcounter{equation}{0}
\setcounter{table}{0}
\renewcommand{\thesection}{S\arabic{section}}
\renewcommand{\theequation}{S\arabic{equation}}
\renewcommand{\thetable}{S\arabic{table}}
\renewcommand{\theHsection}{supp.\arabic{section}}
\renewcommand{\theHequation}{supp.\arabic{equation}}
\renewcommand{\theHtable}{supp.\arabic{table}}
\begin{center}
{\LARGE\bfseries Supplement to ``Robust Empirical Bayes for Subgroup Conformal Prediction''\par}
\medskip
{\large\begin{tabular}{c}\authorblock\end{tabular}}
\end{center}
\etocdepthtag.toc{supplement}
\etocsettagdepth{main}{none}
\etocsettagdepth{supplement}{subsection}
\setcounter{tocdepth}{2}
\tableofcontents
\clearpage
\section{Proofs}\label{supp-sec:proofs}
\subsection{Proof of Theorem \ref{main-thm:validity}: Subgroup-Conditional Coverage}\label{supp-sec:proof-validity}

Let $N = n_g + 1$ and work under the condition that $\mathcal F_{-g}$ is given. This fixes $f$ and $(\widehat\mu_{-g},\widehat\tau^2_{-g})$.
By assumption, the new observation $(X_{g,N},Y_{g,N})$ and the $n_g$ calibration observations $(X_{gi},Y_{gi})_{i=1}^{n_g}$ are exchangeable given $\mathcal F_{-g}$. Therefore, the residuals $\mathbf R_g^+=(Y_{gi}-f(X_{gi}))_{i=1}^N$ are conditionally exchangeable.

For any vector $\mathbf{r}=(r_1,\dots,r_N)$, define $\mathbf{r}^{(\pi)}$ as the vector $(r_{\pi(1)},\dots,r_{\pi(N)})$ obtained by reordering according to a given permutation 
$\pi$. The sample mean and the sample variance of the augmented sample are invariant under permutation:
\begin{equation}\label{supp-eq:validity-moments}
\begin{aligned}
\bar R_g^+(\mathbf r^{(\pi)})
 &=\frac1N\sum_{i=1}^N r_{\pi(i)}=\bar R_g^+(\mathbf r),\\
S_g^{2,+}(\mathbf r^{(\pi)})
 &=\frac1{N-1}\sum_{i=1}^N
 \left(r_{\pi(i)}-\bar R_g^+(\mathbf r)\right)^2
 =S_g^{2,+}(\mathbf r).
\end{aligned}
\end{equation}
The two moments in \eqref{supp-eq:validity-moments} determine the center for both EB and REB. For $M\in\{\mathrm{EB},\mathrm{REB}\}$,
\begin{equation}\label{supp-eq:validity-equivariance}
\begin{aligned}
m_g^M(\mathbf r^{(\pi)})&=m_g^M(\mathbf r),\\
A_{gi}^M(\mathbf r^{(\pi)})
 &=\bigl|r_{\pi(i)}-m_g^M(\mathbf r)\bigr|
 =A_{g,\pi(i)}^M(\mathbf r).
\end{aligned}
\end{equation}
Thus \eqref{supp-eq:validity-equivariance} and conditional exchangeability of $\mathbf R_g^+$ give
\[
\bigl(A_{gi}^M(\mathbf R_g^+)\bigr)_{i=1}^N\mid\mathcal F_{-g}
\ \overset{d}{=}\
\bigl(A_{g,\pi(i)}^M(\mathbf R_g^+)\bigr)_{i=1}^N\mid\mathcal F_{-g}.
\]
Omit $g$ and $M$ in the notation, and let
\begin{equation}\label{supp-eq:individual-p}
p_i=\frac1N\sum_{j=1}^N\mathbf1\{A_j\ge A_i\},\qquad i=1,\ldots,N.
\end{equation}
In decreasing order of scores, if $A_i$ is the $\ell$th score, then $p_i\ge\ell/N$ by \eqref{supp-eq:individual-p}, even with ties. Thus at most $\lfloor N\alpha\rfloor$ indices have $p_i\le\alpha$.
Since all $p_i$ have the same conditional distribution,
\begin{equation}\label{supp-eq:validity-rank-bound}
\begin{aligned}
\Pr(p_N\le\alpha\mid\mathcal F_{-g})
 &=\frac1N\sum_{i=1}^N\Pr(p_i\le\alpha\mid\mathcal F_{-g})\\
 &=\frac1N\,\mathbb E\!\left[
 \sum_{i=1}^N\mathbf1\{p_i\le\alpha\}\,\bigg|\,\mathcal F_{-g}\right]
 \le\frac{\lfloor N\alpha\rfloor}{N}.
\end{aligned}
\end{equation}
At $x=X_{g,N}$, \eqref{supp-eq:individual-p} and equation~\eqref{main-eq:main-conformal-set} of the main paper give $p_N=p_g^M\{Y_{g,N}-f(X_{g,N})\}$.
Taking complements in \eqref{supp-eq:validity-rank-bound} gives
\[
\Pr\{Y_{g,N}\in C_g^M(\alpha)\mid\mathcal F_{-g}\}
=1-\Pr(p_N\le\alpha\mid\mathcal F_{-g})
\ge1-\frac{\lfloor N\alpha\rfloor}{N}\ge1-\alpha.
\]
If the scores are distinct, $\lfloor N\alpha\rfloor$ indices satisfy $p_i\le\alpha$ exactly, making \eqref{supp-eq:validity-rank-bound} an equality.
If $\alpha<1/N$, every candidate is accepted since $p_g^M(r)\ge1/N$ for every $r$.

\subsection{Proof of Theorem \ref{main-thm:comparison} of the main paper: Expected Length Gains}\label{supp-sec:finite-length-proof}

We first consider the setting where the source mean equals the target mean. We then extend this analysis to the scenario where the source mean deviates slightly around the target mean.

Let $N=n+1$, and omit $g$ for simplicity. Suppose $R_i=\theta+\epsilon_i$, and let $h$ be the density function of the error $\epsilon_i$. So $h_\theta(r)=h(r-\theta)$ is the density of the target residual $R_i$. Fix the source estimates $\mu=\widehat\mu_{-g}$ and $T=\widehat\tau^2_{-g}\ge0$.
Let $C_n^M$ be the set consisting of accepted candidates on the residual scale, for method $M\in\{\mathrm{DTA},\mathrm{EB},\mathrm{REB}\}$.
Adding $f(x)$ to every value in a set does not change the length of this set, so we have $L(C_n^M)=L(C_g^M(\alpha))$.

Let $s=\sum_{i=1}^n R_i$ and $\bar R=s/n$. The centers in \eqref{main-eq:main-eb-posterior} and \eqref{main-eq:main-reb-center}  of the main paper have the common form
\begin{equation}\label{supp-eq:center-mix}
m_M(r)=\{1-b_M(r)\}m_0(r)+b_M(r)\mu,
\end{equation}
where $m_0(r)=(s+r)/N$ is the DTA center. With $V(r)=V_{g,\epsilon}(r)$ as in equation~\eqref{main-eq:main-augmented-moments2} of the main paper, the source weights are
\begin{equation}\label{supp-eq:source-weights}
b_{\rm DTA}(r)=0,\qquad
b_{\rm EB}(r)=\frac{V(r)}{T+V(r)},\qquad
b_{\rm REB}(r)=\rho_g(r)b_{\rm EB}(r).
\end{equation}
Since $V(r)\ge\epsilon>0$, the EB and REB weights in \eqref{supp-eq:source-weights} are continuous in $(r,\mu,T)$ and lie in $(0,1]$.

\paragraph*{\bfseries DTA endpoints and length bound}
Let $k=\lceil N(1-\alpha)\rceil$. The restriction $1/N\le\alpha<1$ gives $1\le k\le n$.
Since the candidate is counted in its own $p$-value, $r$ is accepted if and only if
\begin{equation}\label{supp-eq:accept-count}
\sum_{i=1}^n\mathbf 1\{|R_i-m_M(r)|\ge|r-m_M(r)|\}
\ge N-k=\lfloor N\alpha\rfloor.
\end{equation}
For DTA, the difference of squared distances in the $i$th comparison in \eqref{supp-eq:accept-count} factors as
\begin{equation}\label{supp-eq:dta-factor}
\begin{aligned}
 |R_i-m_0(r)|^2-|r-m_0(r)|^2
 &=(R_i-r)\{R_i+r-2m_0(r)\}\\
 &=\frac{N-2}{N}(R_i-r)(r-t_i),
 \end{aligned}
\end{equation}
where $t_i=(2s-NR_i)/(N-2)$.
Since $N>2$, the $i$th comparison  in \eqref{supp-eq:dta-factor} is nonnegative on the closed interval with endpoints $R_i$ and $t_i$.
Write these endpoints in increasing order as $\ell_i,u_i$.
Each interval contains $\bar R$ because by \eqref{supp-eq:dta-factor}, $t_i-\bar R=-N(R_i-\bar R)/(N-2)$, and then 
$(R_i-\bar R)(\bar R-t_i)=N(R_i-\bar R)^2/(N-2)\geq 0$.

Let $a_D$ be the $(N-k)$th smallest $\ell_i$ and $b_D$ the $(N-k)$th largest $u_i$.
For $r\le\bar R$, belonging to at least $N-k$ intervals is equivalent to $r\ge a_D$.
For $r\ge\bar R$, the condition is equivalent to $r\le b_D$.
By \eqref{supp-eq:accept-count}, $C_n^{\rm DTA}=[a_D,b_D]$ (see also \citealp{bersson2024}).

Let $A=\max_i|R_i|$ and note that
\begin{equation}\label{supp-eq:dta-range}
|t_i|=\left|-R_i+\frac{2}{n-1}\sum_{\ell\ne i}R_\ell \right|\le3A,
 \qquad C_n^{\rm DTA}\subseteq[-3A,3A].
\end{equation}
Similarly, the squaring of each comparison at the fixed center $\mu$ is
\[
\begin{aligned}
|R_i-\mu|^2-|r-\mu|^2
=(R_i-r)(r+R_i-2\mu),
\end{aligned}
\]
which is nonnegative when $r$ is between $R_i$ and $2\mu-R_i$. If $|r|>3A+2|\mu|$, the comparison in \eqref{supp-eq:accept-count} fails at both $m_0(r)$ and $\mu$ by \eqref{supp-eq:dta-factor} and \eqref{supp-eq:dta-range}.
The squaring of each comparison is an affine function of the center. Therefore, the comparison does not hold for any center between $m_0(r)$ and $\mu$. Thus, for $M\in\{\mathrm{EB},\mathrm{REB}\}$,
\begin{equation}\label{supp-eq:set-envelope}
 C_n^M\subseteq[-3A-2|\mu|,\,3A+2|\mu|],
 \qquad L(C_n^M)\le6A+4|\mu|.
\end{equation}
For DTA, $L(C_n^{\rm DTA})\le6A$. These bounds are integrable under the target moment assumption and do not depend on $T$.

\paragraph*{\bfseries An identity for expected length}
Let $Z_1,\ldots,Z_N$ be i.i.d. random variables with density $h_\theta$.
For $i=1,\ldots, N$, treat each $Z_i$ as the candidate and the others as the calibration sample.
Let $J_i^M(\mathbf Z)$ be the indicator of whether $Z_i$ is accepted under \eqref{supp-eq:accept-count} and let $I_M(\mathbf Z)$ be the set of the accepted indices $I_M(\mathbf Z)=\{i:J_i^M(\mathbf Z)=1\}$.
Given $z_1,\ldots,z_n$, the integral of $J_N^M$ over $z_N$ is exactly $L(C_n^M)$. By Tonelli's theorem,
\begin{equation}\label{supp-eq:expected-length-symmetry}
\begin{aligned}
\mathbb E_\theta L(C_n^M)
&=\int_{\mathbb R^N} J_N^M(\mathbf z)
        \prod_{\ell=1}^{N-1}h_\theta(z_\ell)\,d\mathbf z\\
&=\mathbb E_\theta\!\left[\frac{J_N^M(\mathbf Z)}{h_\theta(Z_N)}\right]
 =\frac1N\mathbb E_\theta\!\left[
       \sum_{i\in I_M(\mathbf Z)}\frac1{h_\theta(Z_i)}\right].
\end{aligned}
\end{equation}
The last equality holds by the assumption of exchangeability and \eqref{supp-eq:validity-equivariance}, which also holds for DTA. Therefore, each selected residual is weighted by $1/h_\theta(Z_i)$ and then added to the sum.

We show that the sum in \eqref{supp-eq:expected-length-symmetry} has exactly $k$ terms almost surely, i.e., $|I_M(\mathbf Z)|=k$ almost surely.
For $i\ne\ell$, equal scores $|Z_i- m_M(\mathbf Z)|=|Z_\ell-m_M(\mathbf Z)|$ require that either $Z_i=Z_\ell$ or $Z_i+Z_\ell=2m_M(\mathbf Z)$. The first equality holds with probability zero for independent and continuous random variables. To eliminate the second case, let
\[
S=\sum_{a=1}^N Z_a,\qquad Q=\sum_{a=1}^N Z_a^2,\qquad U=Z_i+Z_\ell.
\]
Given $S,Q$, the mean $S/N$ and variance $(Q-S^2/N)/(N-1)$ are fixed, and in addition by \eqref{supp-eq:center-mix} and \eqref{supp-eq:source-weights}, the center $m_M(\mathbf Z)$ is fixed. Therefore if the second equality holds, then $U=2m_M(\mathbf Z)$, which is a function of $S, Q$.

Choose $j\notin\{i,\ell\}$ and fix the other $N-3$ observations. The absolute Jacobian determinant of the transformation $(Z_i,Z_\ell,Z_j)\mapsto(S,Q,U)$ is $2|Z_i-Z_\ell|$. It is one-to-one on each side of $Z_i=Z_\ell$, since $S-U$ determines $Z_j$, leaving the sum and sum of squares of $Z_i,Z_\ell$ known.
By a change of variables on these two regions and Fubini’s theorem, the event of ties has probability zero.

When there are no ties, the $p$-values  in \eqref{supp-eq:individual-p} are $1/N,2/N,\ldots,1$. Thus $I_M$ contains the indices of the $k$ smallest scores, and by symmetry 
\begin{equation}\label{supp-eq:accepted-size}
\Pr\{N\in I_M(\mathbf Z)\}=k/N.
\end{equation}

\paragraph*{\bfseries Accurate source means}
First consider the scenario of identical means: $\mu=\theta$. Given $z_1,\ldots,z_N$, let $m_0=N^{-1}\sum_i z_i$ and $m=m_M(\mathbf z)$ for $M=\mathrm{EB}$ or $\mathrm{REB}$. Since $0<b_M\le1$, the center $m$ is between $m_0$ and $\theta$.
Let $I_0$ be the set of the accepted indices for DTA. If $I_0\neq I_M$, take $i\in I_M\setminus I_0$ and $\ell\in I_0\setminus I_M$.
Let $\psi(x)$ be the difference between the squared distances of $z_i$ and $z_\ell$ to a center $x$,
\begin{equation}\label{supp-eq:pair-difference}
\psi(x)=(z_i-x)^2-(z_\ell-x)^2=(z_i-z_\ell)(z_i+z_\ell-2x).
\end{equation}
By the choice of $i$ and $\ell$ and the
absence of ties, $\psi(m)<0<\psi(m_0)$. Since $\psi$ is affine in $x$,
\[
0>\psi(m)=(1-b_M)\psi(m_0)+b_M \psi(\theta),
\]
so $\psi(\theta)<0$. Thus $|z_i-\theta|<|z_\ell-\theta|$. By the assumption that $h$ is symmetric and nonincreasing on $(0,\infty)$, we have $h_\theta(z_i)\ge h_\theta(z_\ell)$.
By summing such pairs $(i,\ell)$, we have 
\begin{equation}\label{supp-eq:sum-dta}
 \sum_{i\in I_M}\frac1{h_\theta(z_i)}
 \le\sum_{i\in I_0}\frac1{h_\theta(z_i)}.
\end{equation}
To obtain a strict inequality in \eqref{supp-eq:sum-dta} even when $h$ is constant on some intervals, choose $\lambda>0$ such that $\lambda<h(0)$, and let $a$ be the first point in $(\theta, \infty)$ such that  $h_\theta(a)=\lambda$. Then $h_\theta(a-d)>h_\theta(a)$ for $0<d<a-\theta$. At the vector $(a,\ldots,a)$, $V=\epsilon>0$, so the center at the vector $(a,\ldots,a)$ is $m_M=a-b_M(a-\theta)<a$.

By continuity, for all sufficiently small $d>0$, the center at $(a-d,a,\ldots,a)$ is still below $a-d$. The first observation $a-d$ is then uniquely closest to the center $m_M$. At $(a-d,a,\ldots,a)$, the center for DTA is $m_0=a-d/N$, and
\[
 |(a-d)-m_0|=\frac{N-1}{N}d>\frac dN=|a-m_0|.
\]
The first observation $a-d$ is thus uniquely farthest from $m_0$. Both comparisons remain strict in a neighborhood where the first observation also has higher density than every other observation. This neighborhood has positive probability because $h_\theta>0$.
Since $1\le k<N$, the first index belongs to $I_M$ but not to $I_0$ throughout this neighborhood, apart from the null set of ties. Pairing the first index with any index in $I_0\setminus I_M$ makes the inequality \eqref{supp-eq:sum-dta} strict.
By taking expectations in \eqref{supp-eq:sum-dta} and using \eqref{supp-eq:expected-length-symmetry}, we have
\begin{equation}\label{supp-eq:strict-dta}
\mathbb E_\theta L(C_n^M)\big|_{\mu=\theta}
 <\mathbb E_\theta L(C_n^{\rm DTA}).
\end{equation}

\paragraph*{\bfseries Comparing EB with REB}
At $\mu=\theta$, the EB center lies between the REB center and $\theta$. By applying the same argument as in
\eqref{supp-eq:pair-difference}--\eqref{supp-eq:sum-dta},
with the REB and EB centers in place of
$m_0$ and $m$, respectively, we have that the sum in \eqref{supp-eq:expected-length-symmetry} satisfies
\begin{equation}\label{supp-eq:sum-eb-reb}
 \sum_{i\in I_{\rm EB}}\frac1{h_\theta(z_i)}
 \le\sum_{i\in I_{\rm REB}}\frac1{h_\theta(z_i)}.
\end{equation}
Next we show that \eqref{supp-eq:sum-eb-reb} holds strictly on an event of positive probability. Set $\theta=0$ for simplicity. Consider the pair $x=u-v$, $y=u+v$, and $N-2$ other observations $u+\lambda_j v$. Choose different $\lambda_j$'s, among which $k-1$ are from $(0,1)$ and the rest larger than one. Then the augmented mean is $u+a$ with $a=v\sum_j\lambda_j/N>0$, and $V=\max\{\epsilon,\beta v^2\}$ for a constant $\beta>0$ free of $u,v$. Choose $v$ large enough such that $v>aT/V$ and $h$ is not constant on any neighborhood of $v$. 

At $u=aT/V<v$, by Equations~\eqref{supp-eq:center-mix} and \eqref{supp-eq:source-weights} 
\begin{equation}\label{supp-eq:center-straddle}
 m_{\rm EB}-u=\frac{Ta-Vu}{T+V}=0,\qquad
 m_{\rm REB}-m_{\rm EB}=(1-\rho_g)b_{\rm EB}(u+a)>0.
\end{equation}
Since $v>aT/V$, selecting a $u$ sufficiently close to
$aT/V$ from the right makes $0<u<v$.
Since $m_{\rm EB}-u=(Ta-Vu)/(T+V)<0$,
by continuity we have $m_{\rm EB}<u<m_{\rm REB}$.
For EB, the $k$ nearest observations to the EB center
are $x$ and those with $\lambda_j\in(0,1)$.
For REB, $y$ and those with $\lambda_j\in(0,1)$ are
closer to its center than $x$, so $x$ is not accepted.
That is, $x$ is accepted by EB but rejected by REB.
The observations accepted by EB have absolute
values less than $y$, whereas the observations
rejected by EB are at least $y$.
In addition, $h(x)=h(v-u)>h(v+u)=h(y)$ by the
choice of $v$.
By symmetry and monotonicity of $h$, replacing
$x$ by any observation rejected by EB strictly
increases the sum of reciprocal densities, while
the other replacements cannot decrease this sum.
Therefore, the EB sum is strictly smaller at this
chosen vector of observations.
By continuity, the strict inequality holds on an
open set with positive probability.
Thus, taking expectations in \eqref{supp-eq:sum-eb-reb}
and using \eqref{supp-eq:expected-length-symmetry}, we have\begin{equation}\label{supp-eq:strict-eb-reb}
\mathbb E_\theta L(C_n^{\rm EB})\big|_{\mu=\theta}
 <\mathbb E_\theta L(C_n^{\rm REB})\big|_{\mu=\theta}.
\end{equation}

\paragraph*{\bfseries A neighborhood of accurate source means}
We first show the continuity of
$\mathcal R_M(\mu,T)$ in $(\mu,T)$, where $\mathcal R_M(\mu,T)=\mathbb E_\theta L(C_n^M)$ is the expected length when the source parameters are $(\mu, T)$. 
Let $\{(\mu_j,T_j)\}_{j\geq1}$ be any sequence in
$\mathbb R\times[0,\infty)$ converging to $(\mu,T)$. 
For almost every augmented sample $(R_1,\ldots,R_n,r)$, there are no ties in the scores at $(\mu,T)$ by the proof of \eqref{supp-eq:accepted-size}. Then each comparison in \eqref{supp-eq:accept-count} is strict.
By continuity of the center in \eqref{supp-eq:center-mix}, each comparison then has the same outcome for all sufficiently large $j$.
Let $H=\sup_j|\mu_j|<\infty$ and $A=\max_i|R_i|$.
By the prediction-set bound in \eqref{supp-eq:set-envelope}, we have
\[
 \mathbf{1}\{r\in C_n^M(\mu_j,T_j)\}
 \leq \mathbf{1}\{|r|\leq 3A+2|\mu_j|\}
 \leq \mathbf{1}\{|r|\leq 3A+2H\}.
\]
The last bound is integrable by the assumption of finite first absolute moment.
By the dominated convergence theorem,  $\mathcal R_M(\mu_j,T_j)\to\mathcal R_M(\mu,T)$, including at $T=0$.

For a finite $\tau_{\max}^2\ge0$, continuity and the strict inequalities \eqref{supp-eq:strict-dta} and \eqref{supp-eq:strict-eb-reb} imply
\begin{equation}\label{supp-eq:compact-gap}
\gamma=\min_{0\le T\le\tau_{\max}^2}\min\big\{
 \mathcal R_D-\mathcal R_{\rm REB}(\theta,T),\
 \mathcal R_{\rm REB}(\theta,T)-\mathcal R_{\rm EB}(\theta,T)\big\}>0,
\end{equation}
where $\mathcal R_D=\mathbb E_\theta L(C_n^{DTA})$.

Since $\mathcal R_{\rm EB}$ and $\mathcal R_{\rm REB}$
are continuous,  on the compact set
$[\theta-1,\theta+1]\times[0,\tau_{\max}^2]$,
they are uniformly continuous.
Hence, there exists a positive tolerance $\delta_n\in(0,1]$, such that when the fixed source estimates $(\mu, T)$ satisfy  $|\mu-\theta|<\delta_n$ and $0\le T\le\tau_{\max}^2$, we have
\begin{equation}\label{supp-eq:compact-order}
\mathcal R_{\rm EB}(\mu,T)+\gamma/2
 \le\mathcal R_{\rm REB}(\mu,T)\le\mathcal R_D-\gamma/2.
\end{equation}
This completes the proof for the first part of Theorem~\ref{main-thm:comparison} of the main paper.

\paragraph*{\bfseries A common accuracy tolerance for all source variances}
Suppose $n\ge4$. We seek a tolerance independent of $T$ for the two comparisons with DTA. It suffices to bound the gain from below for large $T$ with $T\ge1$, since Equation~\eqref{supp-eq:compact-order} with $\tau_{\max}^2=1$ covers $0\le T\le1$. Fix $T\ge1$. Let $d=|\mu-\theta|$ and suppose $d\le1$. Without loss of generality, let $\theta=0$ and $\mu=d$.

For $M\in\{\mathrm{EB},\mathrm{REB}\}$, let $t$ be the mean of the fixed augmented sample. By \eqref{supp-eq:center-mix}, the center of method M moves from $t$ to $m=m_M=t+b_M(d-t)$. We examine how the set of the $k$
nearest observations changes as the center moves from
$t$ to $m$. The set of the $k$ nearest observations can change only when the center crosses the midpoint $u$ of two observations $x<y$.
At $u=(x+y)/2$, the observations closer to the center $u$ than this pair $(x,y)$ are
precisely those in $(x,y)$. A replacement occurs if and only if
there are $k-1$ such observations. A crossing to the right replaces
$x$ by $y$, contributing $1/h(x)-1/h(y)$ to the difference of the
two sums in \eqref{supp-eq:expected-length-symmetry}. A crossing to the left
reverses the sign. Since distinct pairs have distinct midpoints almost surely,
we can consider each crossing separately.

Write $x=u-v$, $y=u+v$ with $v>0$, and write the other $p=N-2$
observations as $z_j=u+s_j$, $1\le j\le p$. Then
\begin{equation}\label{supp-eq:cross-moments}
 a=t-u=\frac1N\sum_{j=1}^p s_j,\qquad
 V=\max\left\{\epsilon,\frac{2v^2+\sum_j s_j^2-Na^2}{N(N-1)}\right\}.
\end{equation}
Let $E$ denote the condition $\#\{j\mid |s_j|<v\}=k-1$ and let
$\xi=\mathbf1\{t<u<m\}-\mathbf1\{m<u<t\}$.
Summing the signed replacements in \eqref{supp-eq:expected-length-symmetry} and integrating with respect to the joint density gives
\begin{equation}\label{supp-eq:cross-integral}
 \mathcal R_D-\mathcal R_M(d,T)
 =2(N-1)\!\int_{v>0}\!\!
 \mathbf1_E\,\xi\,\{h(u+v)-h(u-v)\}
 \prod_{j=1}^p h(u+s_j)\,d\mathbf s\,du\,dv .
\end{equation}
The factor $2(N-1)$ in \eqref{supp-eq:cross-integral} combines the $N(N-1)$ ordered choices of labels for $x<y$, the factor $1/N$ in \eqref{supp-eq:expected-length-symmetry} and the absolute Jacobian $2$ of $(u,v)\mapsto(x,y)$.
To check absolute integrability in \eqref{supp-eq:cross-integral}, fix $z_j=u+s_j$. At a crossing, $u$ lies between $t$ and $m$, hence between $t$ and $d$ by \eqref{supp-eq:center-mix}. By \eqref{supp-eq:cross-moments},
\[
 t-u=\frac{p}{N}\left(\frac{1}{p}\sum_j (z_j-u)\right),
\]
so $t$ and $p^{-1}\sum_j z_j$ lie on the same side of $u$.
Hence, $u$ also lies between $p^{-1}\sum_j z_j$ and $d$. Thus the range
of $u$ has length at most $|d|+p^{-1}\sum_j|z_j|\leq 1+p^{-1}\sum_j|z_j|$. Moreover, a change of variables gives
\[
 \int_0^\infty \{h(u+v)+h(u-v)\}\,dv
 =\int_u^\infty h(w)\,dw
 +\int_{-\infty}^u h(w)\,dw=1.
\]
Integrating the bound $1+p^{-1}\sum_j|z_j|$ against $\prod_j h(z_j)$ gives $1+\int_{\mathbb R}|z|h(z)\,dz<\infty$, proving absolute integrability in \eqref{supp-eq:cross-integral}.

We then bound the magnitude of the negative contributions to \eqref{supp-eq:cross-integral} for $M\in\{\mathrm{EB},\mathrm{REB}\}$.

Since $m$ lies between $t$ and $d$, symmetry and monotonicity
of $h$ imply that a negative contribution can occur only at
a crossing to the right with $0<u<d$.
At a rightward crossing, $t<u<m$. Equation~\eqref{supp-eq:cross-moments} gives $a=t-u<0$. Since
\[
 m-u=(1-b_M)a+b_M(d-u)>0,
\]
solving for $-a$ gives
\begin{equation}\label{supp-eq:negative-crossing}
0<-a<\frac{b_M}{1-b_M}(d-u)
 \leq \frac{V}{T}(d-u)=\lambda V,
\end{equation}
where $\lambda=(d-u)/T$. The upper bound in \eqref{supp-eq:negative-crossing} follows from $b_M\le b_{\rm EB}=V/(T+V)<1$ in \eqref{supp-eq:source-weights}.

For fixed $u\in(0,d)$, define
\[
 D_u(v)=h(v-u)-h(v+u),\qquad v>0.
\]
By symmetry and monotonicity of $h$, $D_u(v)\geq0$.
To integrate the negative part of \eqref{supp-eq:cross-integral}, we bound the zeroth and second moments of $D_u$ on $(0,\infty)$.
First, a change of variables gives
\begin{equation}\label{supp-eq:density-mass}
 \int_0^\infty D_u(v)\,dv
 =\int_{-u}^\infty h(z)\,dz-\int_u^\infty h(z)\,dz
 =\int_{-u}^u h(z)\,dz\leq1.
\end{equation}

To bound $\int_0^\infty v^2D_u(v)\,dv$ without assuming a finite second moment of $h$, truncate the integral at $A>2u$.
Substituting $z=v-u$ and $z=v+u$ in the two terms gives
\[
\begin{aligned}
 \int_0^A v^2D_u(v)\,dv
 &=\int_{-u}^{A-u}(z+u)^2h(z)\,dz
   -\int_u^{A+u}(z-u)^2h(z)\,dz\\
 &=\int_{-u}^u(z+u)^2h(z)\,dz
   +4u\int_u^{A-u}zh(z)\,dz\\
 &\quad-\int_{A-u}^{A+u}(z-u)^2h(z)\,dz\\
 &\leq\int_{-u}^u(z+u)^2h(z)\,dz
   +4u\int_u^\infty zh(z)\,dz.
\end{aligned}
\]
The identity $(z+u)^2-(z-u)^2=4uz$ on $[u,A-u]$ cancels the quadratic terms. Dropping the nonpositive integral over $[A-u,A+u]$ and extending the integral of $zh(z)$ to infinity give the upper bound.

Since $D_u(v)\geq0$, the monotone convergence theorem
allows us to let $A\to\infty$. For $0<u<1$, we obtain
\begin{equation}\label{supp-eq:density-second}
\begin{aligned}
 \int_0^\infty v^2D_u(v)\,dv
 &\leq\int_{-u}^u(z+u)^2h(z)\,dz
      +4u\int_u^\infty zh(z)\,dz\\
 &\leq 4u^2+4u\int_0^\infty zh(z)\,dz\\
 &\leq 4+2\int_{\mathbb R}|z|h(z)\,dz<\infty.
\end{aligned}
\end{equation}
The bounds in \eqref{supp-eq:density-mass} and \eqref{supp-eq:density-second} are uniform over $0<u<1$.

Relabel the observations so that
$|s_1|=\min_{1\leq j\leq p}|s_j|$. Let $R$ and $R'$ denote the largest and second largest
values among $|s_1|,\ldots,|s_p|$, respectively,
and let $S=\sum_{j=1}^p s_j$. Since $p\ge3$, both $R$ and $R'$ occur among $|s_2|,\ldots,|s_p|$. The triangle inequality gives $R\le |S|+(p-1)R'$, hence $R^2\le R|S|+(p-1)RR'$. Define $B=1+v^2+\sum_{2\le i<j\le p}|s_i s_j|$. Using $\sum_j s_j^2\le pR^2$ and $RR'\le B$ in \eqref{supp-eq:cross-moments} yields
\begin{equation}\label{supp-eq:variance-control}
 V\le C(B+R|S|),
\end{equation}
where $C$ is independent of $d,u,T$.

Since $S=Na$ by \eqref{supp-eq:cross-moments}, the bound in \eqref{supp-eq:negative-crossing} implies
\begin{equation}\label{supp-eq:offset-crossing}
 0<-S<N\lambda V.
\end{equation}
If $CN\lambda R\le1/2$, substituting \eqref{supp-eq:offset-crossing} into \eqref{supp-eq:variance-control} gives $V\le CB+V/2$, hence $V\le2CB$. By \eqref{supp-eq:offset-crossing}, $-2CN\lambda B<S<0$. For fixed $v,s_2,\ldots,s_p$, $B$ does not depend on $s_1$, so the admissible interval for $s_1$ has length at most $2CN\lambda B$. Bound $h(u+s_1)$ by $h(0)$ and sum over the $p$ choices of the smallest absolute deviation. In the integral of $B$ against $D_u(v)\prod_{j=2}^p h(u+s_j)$, Equations~\eqref{supp-eq:density-mass} and \eqref{supp-eq:density-second} control the terms $1$ and $v^2$. Each product $|s_i s_j|$ has distinct indices, and $\int |s|h(u+s)\,ds\le 1+\int |z|h(z)\,dz$ for $0<u<1$. Thus the negative contributions at fixed $u$ are at most a constant times $\lambda$.

If $CN\lambda R>1/2$, use $R\le\sum_j|s_j|$ under the original product density $\prod_j h(u+s_j)$. The first moment of $R$ is bounded uniformly in $0<u<1$. Markov's inequality bounds $\Pr\{R>1/(2CN\lambda)\}$ by $2CN\lambda\,\mathbb E R$. By \eqref{supp-eq:density-mass}, the negative contributions at fixed $u$ in this region are also at most a constant times $\lambda$. Let $L_-$ and $L_+$ denote the magnitudes of the negative
and positive contributions to \eqref{supp-eq:cross-integral},
respectively. Since a negative contribution can occur only
when $0<u<d$ and $t<u<m$, we have
\[
 L_-=\int_0^d \ell_-(u)\,du,
\]
where
\[
\begin{aligned}
 \ell_-(u)
 &=2(N-1)\int_0^\infty\int_{\mathbb R^p}
 \mathbf1_E\mathbf1\{t<u<m\}D_u(v)\prod_{j=1}^p h(u+s_j)\,d\mathbf s\,dv.
\end{aligned}
\]
Combining the bounds for $CN\lambda R\leq 1/2$
and $CN\lambda R>1/2$ gives
$\ell_-(u)\leq 2C_1\lambda$ for some constant
$C_1>0$ independent of $d,u,T$.
Since $\lambda=(d-u)/T$, integration over $u$ gives
\begin{equation}\label{supp-eq:total-loss}
 L_-\leq 2C_1\int_0^d\frac{d-u}{T}\,du
 =\frac{C_1d^2}{T}.
\end{equation}

We next bound  $L_+$ whose contribution is positive.  Use the original labeling of the $s_j$'s and choose $v_0>2$ with $h(2v_0)<h(0)$. Near $(u,v)=(-v_0,v_0)$, $h(u+v)-h(u-v)$ is bounded below by a positive constant. For the event $E$ in \eqref{supp-eq:cross-integral}, exactly $q=p-(k-1)=n-k$ of the $s_j$ must lie outside $(-v,v)$, apart from ties. 

Our goal here is to construct a configuration such that the augmented
sample mean equals the midpoint $u$ and exactly $k-1$
of the remaining observations lie in $(u-v,u+v)$.
We also require that no other observation lies at either
endpoint, so that the number of interior observations
remains unchanged under small perturbations.
At $v=v_0$, these requirements are equivalent to
\[
 \sum_{j=1}^p s_j=0,\qquad
 \#\{j:|s_j|>v_0\}=q,\qquad
 |s_j|\ne v_0\quad\text{for all }j.
\]
We can choose the following values of $ (s_{1}, \ldots, s_{p}) / v_{0} $ , whose sum is zero:
\begin{equation}\label{supp-eq:gain-configuration}
 \begin{cases}
 (0,\ldots,0),& \text{If } q=0,\\
 (3/2,-3/\{2(p-1)\},\ldots,-3/\{2(p-1)\}),& \text{If } q=1,\\
 (\underbrace{2,\ldots,2}_{q-1},-2(q-1),\underbrace{0,\ldots,0}_{p-q}),& \text{If } q\ge2.
 \end{cases}
\end{equation}
Since $p\ge3$, in each case, the constructed  vector has exactly $q$ entries of absolute value greater than one and none of absolute value one.

To obtain a positive lower bound on $L_+$, we extend
the configuration in \eqref{supp-eq:gain-configuration}
to a region with positive probability.
Let $u$ and $v$ vary in fixed neighborhoods of $-v_0$
and $v_0$, respectively, and let $s_2,\ldots,s_p$
vary in the fixed neighborhoods of their corresponding
values in \eqref{supp-eq:gain-configuration} multiplied by $v_0$.

 We perturb $s_1$ slightly to move the augmented sample mean
$t$ just below $u$, while preserving the event $E$, so that
borrowing can move the center across $u$. Choose $s_1$ so that $-\eta/T<a<0$ in \eqref{supp-eq:cross-moments}. For sufficiently small fixed neighborhoods and $\eta>0$, $E$ holds and $1\le d-t\le v_0+3$. Since $T\ge1$ and $V\ge\epsilon$, \eqref{supp-eq:source-weights} and the gate in equation~\eqref{main-eq:main-reb-gate} of the main paper imply
\begin{equation}\label{supp-eq:weight-lower}
b_M\ge\frac{\epsilon}{T+\epsilon}\frac{1}{1+\{(v_0+3)/c\}^\kappa}
 \ge\frac{b_*}{T},
\end{equation}
where $b_*=\frac{\epsilon}{(1+\epsilon)[1+\{(v_0+3)/c\}^\kappa]}>0$.
Take $0<\eta<b_*$. By \eqref{supp-eq:weight-lower}, $m-u=a+b_M(d-t)>(b_*-\eta)/T>0$. Hence $t<u<m$ and $y$ replaces $x$. Continuity and positivity of $h$ bound each factor $h(u+s_j)$ away from zero on the bounded region. By \eqref{supp-eq:cross-moments}, the interval for $s_1$ has length $N\eta/T$, while the other intervals have fixed positive lengths. Thus $L_+\ge C_2/T$ for some $C_2>0$.

Subtracting the negative contributions bound \eqref{supp-eq:total-loss} from the lower bound on $L_+$ yields 
\[
\mathcal R_D-\mathcal R_M(d,T)=L_+-L_-\ge(C_2-C_1d^2)/T
\]
for $T\ge1$, with the same constants for EB and REB. Choose $d$ small enough that $C_1d^2\le C_2/2$. Combining the resulting lower bound $C_2/(2T)$ with \eqref{supp-eq:compact-order} for $\tau_{\max}^2=1$ gives constants $\delta_n^*,C_n>0$ such that
\[
 |\mu-\theta|<\delta_n^{*}
 \quad\Longrightarrow\quad
 \mathcal R_D-\mathcal R_M(\mu,T)\ge\frac{C_n}{1+T}
 \qquad (T\ge0).
\]

\phantomsection\label{supp-sec:large-sources}
\paragraph*{\bfseries Increasing source sample sizes}
To check the unconditional ordering stated at the end of Section \ref{main-sec:finite-sample-efficiency} in the main paper, fix $n$ and take \(G\ge 3\). Set \(\tau_{\max}^2 = 1\) in \eqref{supp-eq:compact-order}, and choose \(\eta>0\) such that \(2\eta<\delta_n\) and \(8\eta^2 \le 1\).
 Suppose $\max_{h\ne g}|\theta_h-\theta|\le\eta$, and let $U=\max_{h\ne g}|\bar R_h-\theta_h|$. Because $G$ is fixed, by the  law of large numbers, we have $\mathbb E U\to0$ as $\min_{h\ne g}n_h\to\infty$. By \eqref{main-eq:main-source-estimates} in the main paper,
\[
 |\widehat\mu_{-g}-\theta|\le\eta+U,\qquad
 0\le\widehat\tau^2_{-g}\le\frac{\sum_{h\ne g}(\bar R_h-\theta)^2}{G-2}\le2(\eta+U)^2.
\]
Because the source samples are independent of the target sample as a whole, conditioning on the source samples does not change the target distribution. Let $\Delta$ denote either conditional expected length difference, $\mathcal R_{\rm REB}-\mathcal R_{\rm EB}$ or $\mathcal R_D-\mathcal R_{\rm REB}$. On the event $\{U\le\eta\}$, by \eqref{supp-eq:compact-order}, we have $\Delta\ge\gamma/2$, while \eqref{supp-eq:dta-range} and \eqref{supp-eq:set-envelope} imply $|\Delta|\le C(1+U)$ for every source sample. Taking expectations over the source samples therefore, we obtain
\[
 \mathbb E\Delta\ge \tfrac{\gamma}{2}\Pr(U\le\eta)
 -C\{\Pr(U>\eta)+\mathbb E U\}\longrightarrow \tfrac{\gamma}{2}>0,
\]
as $\min_{h\ne g}n_h\to\infty$.

\subsection{Proof of Theorem~\ref{main-thm:gated-efficiency}: Oracle-Benchmark Length}\label{supp-sec:oracle-proof}

Keep the notation used in Section~\ref{supp-sec:finite-length-proof}. Let $\epsilon$ be the variance floor in Equation~\eqref{main-eq:main-augmented-moments2} of the main paper. For fixed $\alpha\in(0,1)$, $k=\lceil N(1-\alpha)\rceil\le n$ for all sufficiently large $n$, where $N=n+1$. 

\paragraph*{\bfseries A deterministic length bound}
Let $$q_n(a)=Q_k\{|R_i-a|:1\le i\le n\},$$ where $Q_k$ denotes the $k$th smallest value of the given vector. If the center were fixed at $\bar R$, the accepted residuals would form an interval of radius
$q_n(\bar R)=Q_k\{|R_i-\bar R|:1\le i\le n\}$.
 For two centers $a$ and $b$, by the reverse triangle inequality, the change in each absolute deviation is bounded by $|a-b|$. The same bound holds for their $k$th order statistic. We have
\begin{equation}\label{supp-eq:radius-lip}
|q_n(a)-q_n(b)|\le |a-b|.
\end{equation}

Let $C_n^M$ be the set of residuals accepted using the center $m_M(r)$ in \eqref{supp-eq:center-mix}. By the definition of $q_n(a)$,
\[
 q_n(m_M(r))=Q_k\{|R_i-m_M(r)|:1\le i\le n\}.
\]
By \eqref{supp-eq:accept-count}, at most $k-1$ calibration scores can be strictly smaller than the score of an accepted candidate. That is,
\begin{equation}\label{supp-eq:supp-gate-rank}
r\in C_n^M\quad\Longleftrightarrow\quad
 |r-m_M(r)|\le q_n(m_M(r)).
\end{equation}
Suppose there exist finite constants $t,d\ge0$ such that
\begin{equation}\label{supp-eq:center-condition}
 |m_M(r)-\bar R|\le t|r-\bar R|+d
 \quad\text{for all }r\in\mathbb R,\qquad 2t<1.
\end{equation}
Let $x=|r-\bar R|$. By \eqref{supp-eq:center-condition}, 
$|m_M(r)-\bar R|\le tx+d$. By the reverse triangle inequality 
and \eqref{supp-eq:radius-lip}, for all $r\in\mathbb R$, respectively,
\begin{equation}\label{supp-eq:deviation-band}
\begin{aligned}
(1-t)x-d
&\le |r-m_M(r)|\le (1+t)x+d,\\
q_n(\bar R)-tx-d
&\le q_n(m_M(r))\le q_n(\bar R)+tx+d.
\end{aligned}
\end{equation}

Combining \eqref{supp-eq:deviation-band} and \eqref{supp-eq:supp-gate-rank}, we have
\begin{equation}\label{supp-eq:radius-inclusions}
\{r:(1+2t)|r-\bar R|\le q_n(\bar R)-2d\}\subseteq C_n^M\subseteq\{r:(1-2t)|r-\bar R|\le q_n(\bar R)+2d\}.
\end{equation}
Taking lengths in \eqref{supp-eq:radius-inclusions} gives
\begin{equation}\label{supp-eq:supp-gate-length}
 \frac{2(q_n(\bar R)-2d)_+}{1+2t}
 \le L(C_n^M)\le
 \frac{2(q_n(\bar R)+2d)}{1-2t}.
\end{equation}
Subtracting $2q_n(\bar R)$ from the bounds in \eqref{supp-eq:supp-gate-length} yields
\begin{equation}\label{supp-eq:supp-length-error}
\big|L(C_n^M)-2q_n(\bar R)\big|\le\frac{4(d+tq_n(\bar R))}{1-2t}.
\end{equation}
Equation~\eqref{supp-eq:supp-length-error} also holds for disconnected sets. Similarly, Equations~\eqref{supp-eq:center-condition} to \eqref{supp-eq:supp-length-error} hold if we replace $\bar R$ and $q_n(\bar R)$ with any other point $a$ and the corresponding radius $q_n(a)$.

\paragraph*{\bfseries Control of the REB center}
Write $T=\widehat\tau^2_{-g}\ge0$, $V=V(r)=\max\{S^{2,+}(r)/N,\epsilon\}$,
$\Delta=m_0(r)-\mu$ and $D=|\Delta|/\sqrt{T+V}$.
By \eqref{main-eq:main-reb-gate} and \eqref{main-eq:main-reb-center} of the main paper,
\begin{equation}\label{supp-eq:gate-control}
\begin{aligned}
 |m_{\rm REB}(r)-m_0(r)|
 &=\frac{V}{T+V}\frac{|\Delta|}{1+(D/c)^\kappa}\\
 &=\frac{V}{\sqrt{T+V}}\frac{D}{1+(D/c)^\kappa}
 \le c\sqrt V.
\end{aligned}
\end{equation}
The last inequality is from $\kappa\ge1$, $D/c\le1+(D/c)^\kappa$ and $V/\sqrt{T+V}\le\sqrt V$. The bound $c\sqrt V$ in \eqref{supp-eq:gate-control} does not depend on the source estimates.

Let $s_n^2$ be the unbiased sample variance of $R_1,\ldots,R_n$. By \eqref{main-eq:main-augmented-moments1} in the main paper, 
\begin{equation}\label{supp-eq:augmented-expansion}
|m_0(r)-\bar R|=\frac{x}{N},\qquad
 \frac{S^{2,+}(r)}{N}
 =\frac{(n-1)s_n^2}{nN}+\frac{x^2}{N^2},
\end{equation}
where $x=|r-\bar R|$. By the inequalities $\max(a,b)\le a+b$ and $\sqrt{a+b}\le\sqrt a+\sqrt b$ for $a,b\ge0$, 
\begin{equation}\label{supp-eq:variance-root}
\sqrt{V(r)}
 \le\left\{\frac{(n-1)s_n^2}{nN}+\epsilon\right\}^{1/2}
       +\frac{x}{N}.
\end{equation}
Combining \eqref{supp-eq:gate-control}, \eqref{supp-eq:augmented-expansion} and \eqref{supp-eq:variance-root} and using the triangle inequality, we have
\[
 |m_{\rm REB}(r)-\bar R|
 \le\frac{x}{N}+c\sqrt{V(r)}
 \le t_n x+d_n,
\]
where
\begin{equation}\label{supp-eq:reb-constants}
 t_n=\frac{1+c}{N},\qquad
 d_n=c\left\{\frac{(n-1)s_n^2}{nN}+\epsilon\right\}^{1/2}.
\end{equation}
Thus \eqref{supp-eq:center-condition} holds for REB with $(t,d)=(t_n,d_n)$ for sufficiently large $n$. For DTA,  $(t,d)=(1/N,0)$ by \eqref{supp-eq:augmented-expansion}.

\paragraph*{\bfseries Lipschitz continuity of the REB center}

By \eqref{supp-eq:center-mix} and \eqref{supp-eq:source-weights},
the REB center can be written as
\[
m_{\rm REB}(r)
=m_0(r)+\frac{V(r)}{T+V(r)}
\frac{\mu-m_0(r)}
{1+\left\{\frac{|\mu-m_0(r)|}
{c\sqrt{T+V(r)}}\right\}^{\kappa}}.
\]
It depends on $r$ through $m_0(r)$ and $V(r)$.
To have Lipschitz continuity, we work with
$w(r)=\sqrt{V(r)}$. By \eqref{supp-eq:augmented-expansion},
\[
w(r)=\max\left\{
\sqrt{\frac{(n-1)s_n^2}{nN}
+\frac{(r-\bar R)^2}{N^2}},
\sqrt{\epsilon}
\right\}.
\]
Both $m_0(r)$ and $w(r)$ are Lipschitz continuous
in $r$ with Lipschitz constant $1/N$.
By the reverse triangle inequality, the values of the
square root term at $r$ and $r'$ differ by at most
$|r-r'|/N$. Since
$|\max\{a,c\}-\max\{b,c\}|\le |a-b|$
for any $a,b,c\in\mathbb R$, taking the maximum
with $\sqrt{\epsilon}$ does not increase this difference $|r-r'|/N$.

It therefore suffices to bound the partial derivatives
of the REB center with respect to $m_0(r)$ and $w(r)$.
For simplicity, we omit the notation $r$ in deriving the derivatives.
Let $\sigma=\sqrt{T+w^2}$ and let $u=(\mu-m_0)/\sigma$ be the standardized
difference between the source and target means.
Since $|u|=D_g(r)$, the gating function in
\eqref{main-eq:main-reb-gate} of the main paper becomes
\[
\rho(u)=\frac{1}{1+(|u|/c)^\kappa}.
\]
Let $\psi(u)=u\rho(u)$. Then
\[
m_{\rm REB}=m_0+\frac{w^2}{\sigma}\psi(u).
\]
Let $\rho=\rho(u)$ and take $M=\mathrm{REB}$ in the derivative calculations below. We obtain
\begin{equation}\label{supp-eq:center-partials}
\begin{aligned}
 \frac{\partial m_M}{\partial m_0}
 &=1-\tfrac{w^2}{\sigma^2}\{\rho-\kappa\rho(1-\rho)\},\\
 \frac{\partial m_M}{\partial w}
 &=\frac{w}{\sigma}\psi(u)\{2(1-\tfrac{w^2}{\sigma^2})+\kappa \tfrac{w^2}{\sigma^2}(1-\rho)\}.
\end{aligned}
\end{equation}
The derivatives in \eqref{supp-eq:center-partials} still hold at $u=0$, since
$\psi'(0)=\lim_{u\to0}\rho(u)=1$.
For $0\le\rho\le1$, $\rho-\kappa\rho(1-\rho)$ ranges from $-(\kappa-1)^2/(4\kappa)$ to $1$. In $\partial m_M/\partial w$, the factor multiplying $(w/\sigma)\psi(u)$ is a weighted average of $2$ and $\kappa(1-\rho)$. Since $0<w/\sigma=\sqrt{V/(T+V)}\le1$, by \eqref{supp-eq:center-partials}  and the Lipschitz constants of $m_0$ and $w$,  we have
$ |m_M(r)-m_M(r')| \le (B/N)|r-r'|$, with
\begin{equation}\label{supp-eq:center-lip}
\begin{aligned}
B&=1+\frac{(\kappa-1)^2}{4\kappa}
+\max\left\{2\sup_u|\psi(u)|,\ 
\kappa\sup_u\{|\psi(u)|(1-\rho(u))\}\right\}\\
&=1+\frac{(\kappa-1)^2}{4\kappa}
+\max\left\{
2\sup_u\frac{|u|}{1+(|u|/c)^\kappa},\
\kappa\sup_u\frac{|u|(|u|/c)^\kappa}
{\{1+(|u|/c)^\kappa\}^2}
\right\}.
\end{aligned}
\end{equation}
The constant $B$ in \eqref{supp-eq:center-lip} is finite for $\kappa\ge1$. For $(c,\kappa)=(2,4)$, the two suprema are attained at $(|u|/2)^4=1/3$ and $5/3$, respectively. The first term in the maximum is larger, giving $B=25/16+3^{3/4}<4$.

\paragraph*{\bfseries Convergence to the oracle length}
Let $q_\alpha$ denote the $(1-\alpha)$ quantile of
$|\epsilon_i|$, where $\epsilon_i=R_i-\theta$. By the conditions of Theorem~\ref{main-thm:gated-efficiency},  $\mathbb E|\epsilon_1|<\infty$ and the variance lower bound $\epsilon\to0$. In addition $\mathbb E \epsilon_1=0$ by symmetry, so $\bar R\to\theta$ almost surely and in $L^1$. Recall that $q_n(\theta)$ is the $k$th order statistic of
$|\epsilon_1|,\ldots,|\epsilon_n|$ and
$k/n\to1-\alpha$, so we have
$q_n(\theta)\to q_\alpha$ almost surely.
 Also, by definition,
\begin{equation}\label{supp-eq:quantile-control}
 (n-k+1)q_n(\theta)\le\sum_{i=1}^n |\epsilon_i|.
\end{equation}
The average of $|\epsilon_i|$ converges in $L^1$ and $(n-k+1)/n\to\alpha>0$. Therefore, we have  uniform integrability of $q_n(\theta)$. 
Since $|q_n(\bar R)-q_n(\theta)|
\le |\bar R-\theta|$ by \eqref{supp-eq:radius-lip}, we obtain
\begin{equation}\label{supp-eq:radius-limit}
q_n(\bar R)\longrightarrow q_\alpha\quad\text{almost surely and in }L^1.
\end{equation}

To control $d_n$ in \eqref{supp-eq:reb-constants} without assuming finite variance, use $(n-1)s_n^2\le\sum_i \epsilon_i^2$. For any $A>0$,
\begin{equation}\label{supp-eq:truncated-scale}
 \frac{d_n}{c}\le \sqrt{\epsilon}+\frac{\sqrt{\sum_i \epsilon_i^2}}{n}
 \le\sqrt{\epsilon}+\frac{A}{\sqrt n}
       +\frac1n\sum_{i=1}^n|\epsilon_i|\mathbf1\{|\epsilon_i|>A\}.
\end{equation}
For each fixed positive integer $A$, by the law of large
numbers and \eqref{supp-eq:truncated-scale}, 
\[
0\le \limsup_{n\to\infty}\frac{d_n}{c}
\le \mathbb E\bigl[|\epsilon_1|
\mathbf1\{|\epsilon_1|>A\}\bigr], 
\quad\text{almost surely}.
\]
Since $\mathbb E|\epsilon_1|<\infty$, by the dominated
convergence theorem, this upper bound
tends to zero as $A\to\infty$.
Thus $d_n\to0$ almost surely. Taking expectations in \eqref{supp-eq:truncated-scale}
and letting $n\to\infty$ first and then $A\to\infty$
also gives $\mathbb E d_n\to0$.
Since $d_n\ge0$, we also have $d_n\to0$ in $L^1$.
 By \eqref{supp-eq:supp-length-error}, \eqref{supp-eq:reb-constants} and \eqref{supp-eq:radius-limit},
\begin{equation}\label{supp-eq:oracle-limit}
L(C_n^M)\longrightarrow 2q_\alpha\quad\text{almost surely and in }L^1,\qquad M\in\{\mathrm{DTA},\mathrm{REB}\}.
\end{equation}
By the assumption that $h$ is symmetric and nonincreasing on $(0,\infty)$, $2q_\alpha$ is optimal.

\paragraph*{\bfseries First-order comparison on the same sample}
Now assume that the errors have finite variance and $\epsilon=O(n^{-1})$. By the central limit theorem and the law of large
numbers, respectively, we have
\begin{equation}\label{supp-eq:finite-variance}
 \bar R-\theta=O_p(n^{-1/2}),\qquad s_n^2=O_p(1).
\end{equation}

Let $F$ be the CDF of $|\epsilon_1|$. The random variables $F(|R_i-\theta|)$ are i.i.d. with the $U(0,1)$ distribution. Therefore, the $k$th order statistic $F(q_n(\theta))\sim \mathrm{Beta}(k,N-k)$. Hence,
\[
\mathbb E F(q_n(\theta))=\frac{k}{N}=1-\alpha+O(n^{-1}), 
 \qquad \text{and } \operatorname{Var}\{F(q_n(\theta))\}
 =\frac{k(N-k)}{N^2(N+1)}=O(n^{-1}).
\]
By Chebyshev's inequality,
$F(q_n(\theta))-k/N=O_p(n^{-1/2}).$
Since $k/N=1-\alpha+O(n^{-1})$ and
$F(q_\alpha)=1-\alpha$, it follows that
$F(q_n(\theta))-F(q_\alpha)=O_p(n^{-1/2}).$
Since $F'(q_\alpha)=2h(q_\alpha)>0$, the inverse of $F$ is locally Lipschitz at $1-\alpha$. It follows that $q_n(\theta)-q_\alpha=O_p(n^{-1/2})$ (see also \citealp{vandervaart1998}).
Together with \eqref{supp-eq:radius-lip}
and \eqref{supp-eq:finite-variance}, we obtain
\begin{equation}\label{supp-eq:radius-rate}
 |q_n(\bar R)-q_\alpha|
 \le |q_n(\bar R)-q_n(\theta)|+|q_n(\theta)-q_\alpha|
 =O_p(n^{-1/2}).
\end{equation}
For REB, we have $d_n=O_p(n^{-1/2})$ and $t_n=O(n^{-1})$ by \eqref{supp-eq:reb-constants} and \eqref{supp-eq:finite-variance}. In \eqref{supp-eq:supp-length-error}, using $(t,d)=(1/N,0)$ for DTA and $(t_n,d_n)$ for REB, we obtain
\begin{equation}\label{supp-eq:length-rates}
\begin{aligned}
L(C_n^{\rm DTA})&=2q_n(\bar R)+O_p(n^{-1}),\\
L(C_n^{\rm REB})&=2q_n(\bar R)+O_p(n^{-1/2}).
\end{aligned}
\end{equation}
By \eqref{supp-eq:radius-rate} and \eqref{supp-eq:length-rates}, both lengths equal $2q_\alpha+O_p(n^{-1/2})$, even when the source estimates vary with $n$.

To obtain a more accurate approximation to the prediction set length, we use $a_M=m_M(\bar R)$ as the reference center for $M\in\{\mathrm{DTA},\mathrm{REB}\}$. For DTA, $a_{\rm DTA}=\bar R$. For REB, \eqref{supp-eq:gate-control}, \eqref{supp-eq:augmented-expansion} and \eqref{supp-eq:finite-variance} give $|a_{\rm REB}-\bar R|\le c\sqrt{V(\bar R)}=O_p(n^{-1/2})$. The DTA center $m_0(r)$ has Lipschitz constant $1/N$.
Since $B\ge1$, \eqref{supp-eq:center-lip} implies that
both the DTA and REB centers have Lipschitz constants
bounded by $B/N$. Thus
\[
 |m_M(r)-a_M|\le \frac{B}{N}|r-\bar R|
 \le \frac{B}{N}\bigl(|r-a_M|+|a_M-\bar R|\bigr).
\]
By \eqref{supp-eq:radius-lip} and \eqref{supp-eq:radius-rate},
\[
|q_n(a_M)-q_n(\bar R)|
\le |a_M-\bar R|=O_p(n^{-1/2}),
\]
so $q_n(a_M)=q_\alpha+O_p(n^{-1/2})=O_p(1)$.
Applying \eqref{supp-eq:supp-length-error} with reference
point $a_M$, $t=B/N$ and $d=B|a_M-\bar R|/N$, we obtain
\begin{equation}\label{supp-eq:local-length}
\begin{aligned}
|L(C_n^M)-2q_n(a_M)|
&\le \frac{4B}{N-2B}
\bigl\{|a_M-\bar R|+q_n(a_M)\bigr\}=O_p(n^{-1}).
\end{aligned}
\end{equation}

By \eqref{supp-eq:local-length}, it suffices to study the
asymptotic behavior of the sample quantile $q_n(a_M)$.
For this purpose, define the empirical distribution
function of the absolute deviations from $a$ as
\[
H_n(a,q)=\frac1n\sum_{i=1}^n
\mathbf1\{|R_i-a|\le q\}.
\]
By definition,
\[
q_n(a)=\inf\{q\ge0:H_n(a,q)\ge k/n\}.
\]
We use a local expansion of $H_n(a,q)$ around
$(\theta,q_\alpha)$ to derive the first-order
expansion of $q_n(a_M)$. For any fixed $K>0$, the following expansion holds uniformly over all $(a,q)$ in the set of $\{(a,q):|a-\theta|+|q-q_\alpha|\le K/\sqrt n\}$.
\begin{equation}\label{supp-eq:local-radius-expansion}
 H_n(a,q)-H_n(\theta,q_\alpha)
 =2h(q_\alpha)(q-q_\alpha)+o_p(n^{-1/2}).
\end{equation}
We defer the proof of \eqref{supp-eq:local-radius-expansion} to the end of this subsection. 

Since $a_{\rm DTA}=\bar R$ and $|a_{\rm REB}-\bar R|\le c\sqrt{V(\bar R)}$ by \eqref{supp-eq:gate-control}, equations \eqref{supp-eq:augmented-expansion} and \eqref{supp-eq:finite-variance} give $a_M-\theta=O_p(n^{-1/2})$ for both methods.
By \eqref{supp-eq:radius-lip} and \eqref{supp-eq:radius-rate}, $q_n(a_M)-q_\alpha=O_p(n^{-1/2})$ as well. Therefore, we can set $a=a_M$ and $q=q_n(a_M)$ in \eqref{supp-eq:local-radius-expansion}.
The residuals are almost surely distinct, and at most two can be at the same distance from any $a$. Hence
$k/n\le H_n(a_M,q_n(a_M))\le(k+1)/n$.
Substituting $H_n(a_M,q_n(a_M))=1-\alpha+O(n^{-1})$ into \eqref{supp-eq:local-radius-expansion} and using \eqref{supp-eq:local-length}, we have
\begin{equation}\label{supp-eq:common-expansion}
\sqrt n\{L(C_n^M)-2q_\alpha\}
 =\frac{\sqrt n\{1-\alpha-H_n(\theta,q_\alpha)\}}{h(q_\alpha)}
 +o_p(1).
\end{equation}
The leading term in \eqref{supp-eq:common-expansion} is the same for DTA and REB on the same sample, so
$L(C_n^{\rm REB})-L(C_n^{\rm DTA})=o_p(n^{-1/2})$.
By the central limit theorem and
\eqref{supp-eq:common-expansion}, for 
$M\in\{\mathrm{DTA},\mathrm{REB}\}$,
\[
\sqrt n\{L(C_n^M)-2q_\alpha\}
\xrightarrow{d}
N\left(0,\frac{\alpha(1-\alpha)}
{h(q_\alpha)^2}\right).
\]

Lastly, we show that the convergence also holds in mean absolute difference. As in
\eqref{supp-eq:quantile-control}, we have
\[
(n-k+1)q_n(\bar R)^2
\le \sum_{i=1}^n(R_i-\bar R)^2
=(n-1)s_n^2.
\]
Since $(n-k+1)/n\to\alpha>0$, we have
$q_n(\bar R)^2\le C_1s_n^2$
for all sufficiently large $n$ for some constant $C_1$.

We apply \eqref{supp-eq:supp-length-error} with $(t,d)=(1/N,0)$ for DTA and $(t,d)=(t_n,d_n)$ from \eqref{supp-eq:reb-constants} for REB.
The triangle inequality then gives, for some constant $C_2$,
\[
|L(C_n^{\rm REB})-L(C_n^{\rm DTA})|
\le C_2\left(d_n+\frac{q_n(\bar R)}{n}\right).
\]
By \eqref{supp-eq:reb-constants} and the assumption that $\epsilon=O(n^{-1})$,
\[
nd_n^2
=c^2\left\{\frac{n-1}{N}s_n^2+n\epsilon\right\}
\le C_3(1+s_n^2).
\]
Therefore, we have
\begin{equation}\label{supp-eq:scaled-gap}
\begin{aligned}
&n\{L(C_n^{\rm REB})-L(C_n^{\rm DTA})\}^2 \le 2C_2^2
\left\{nd_n^2+\frac{q_n(\bar R)^2}{n}\right\} \le C_0(1+s_n^2).
\end{aligned}
\end{equation}
Here the constants $C_0, C_1, C_2, C_3$ are independent of $n$ and
the source estimates.

Since $\mathbb E s_n^2=\operatorname{Var}(\epsilon_1)
<\infty$, \eqref{supp-eq:scaled-gap} implies that
$\sqrt n\,|L(C_n^{\rm REB})-L(C_n^{\rm DTA})|$
is bounded in $L^2$ and hence uniformly integrable.
By \eqref{supp-eq:common-expansion}, the scaled absolute difference converges to zero in probability. Therefore,
\[
\mathbb E|L(C_n^{\rm REB})-L(C_n^{\rm DTA})|=o(n^{-1/2}).
\]

\paragraph*{\bfseries The limiting length of EB}
Under the first-moment assumptions of Theorem~\ref{main-thm:gated-efficiency}, suppose $\mu\xrightarrow{p}a$ and the source weight $w_n=V(\bar R)/(T+V(\bar R))$ converges in probability to $w\in[0,1]$.  Here the constant $a$ is the limiting precision-weighted mean of
the source subgroups, and the constant
$w$ depends on the relative magnitudes of the estimated
between-source variance and the sampling variance of
the target mean.

To account for the asymptotic bias $\beta=w(a-\theta)$,
let $q_\alpha(\beta)$ denote the $(1-\alpha)$ quantile of
$|\epsilon_1-\beta|$. In particular, $q_\alpha(0)=q_\alpha$.
Since the EB center is a convex combination of
$m_0(r)$ and $\mu$, by \eqref{supp-eq:augmented-expansion},
\[
|m_{\rm EB}(r)-\bar R|
\le |m_0(r)-\bar R|+|\mu-\bar R|
=\frac{|r-\bar R|}{N}+|\mu-\bar R|.
\]
By \eqref{supp-eq:radius-inclusions} with $t=1/N$ and $d=|\mu-\bar R|$, for every $r\in C_n^{\rm EB}$, we have
\begin{equation}\label{supp-eq:eb-localization}
(1-2/N)|r-\bar R|
\le q_n(\bar R)+2|\mu-\bar R|.
\end{equation}
The right-hand side converges in probability to
$q_\alpha+2|a-\theta|$.
Let $K=q_\alpha+2|a-\theta|+1$ and define the
fixed interval $J=[\theta-K,\theta+K]$.
Then $\Pr(C_n^{\rm EB}\subseteq J)\to1$.
Moreover, since $q_\alpha(\beta)\le q_\alpha+|\beta|$
and $|\beta|\le|a-\theta|$, the interval $J$ also
contains $\theta+\beta\pm(q_\alpha(\beta)+1)$.

By \eqref{supp-eq:augmented-expansion}, %
$0\le V(r)-V(\bar R)\le(r-\bar R)^2/N^2$. To bound the denominator, by \eqref{supp-eq:augmented-expansion} and the Cauchy--Schwarz inequality, we have
\[
nV(\bar R)\ge \frac{n-1}{N}s_n^2
\ge \frac{n}{N}\left(\frac1n\sum_{i=1}^n|R_i-\bar R|\right)^2.
\]
The average inside the square differs from $n^{-1}\sum_{i=1}^n|\epsilon_i|$ by at most $|\bar R-\theta|$.
By the strong law of large numbers, the average converges almost surely to $\mathbb E|\epsilon_1|>0$.
Thus $nV(\bar R)$ is bounded away from zero with probability tending to one.
Since $J$ is bounded and $\bar R\to\theta$ almost surely,
\[
\sup_{r\in J}\left|\frac{V(r)}{V(\bar R)}-1\right|
\le \frac{\sup_{r\in J}(r-\bar R)^2}{N^2 V(\bar R)}
=O_p(n^{-1})=o_p(1).
\]
Since the difference between $V(r)/(T+V(r))$ and $w_n$ is at most $|V(r)/V(\bar R)-1|$, the source weight converges uniformly to $w$ in probability. By \eqref{supp-eq:center-mix},
$\eta_n=\sup_{r\in J}|m_{\rm EB}(r)-(\theta+\beta)|=o_p(1)$.

The $k$th smallest $|R_i-(\theta+\beta)|$, denoted by $q_n(\theta+\beta)$, converges to $q_\alpha(\beta)$. Since $\eta_n=o_p(1)$, we have $q_n(\theta+\beta)+2\eta_n\le q_\alpha(\beta)+1$ with probability tending to one.
On this event, both intervals in \eqref{supp-eq:eb-sandwich} lie in $J$.
Together with $C_n^{\rm EB}\subseteq J$, this allows us to apply the bound defining $\eta_n$ to both inclusions.
By \eqref{supp-eq:radius-lip} and \eqref{supp-eq:supp-gate-rank}, we therefore have, with probability tending to one,
\begin{equation}\label{supp-eq:eb-sandwich}
\{|r-\theta-\beta|\le q_n(\theta+\beta)-2\eta_n\}\subseteq C_n^{\rm EB}
 \subseteq\{|r-\theta-\beta|\le q_n(\theta+\beta)+2\eta_n\}.
\end{equation}
Taking the lengths of all the sets in \eqref{supp-eq:eb-sandwich}, we have
\begin{equation}\label{supp-eq:eb-limit}
L(C_n^{\rm EB})\xrightarrow{p}2q_\alpha(\beta)= 2q_\alpha(w(a-\theta)).
\end{equation}
The limiting source weight $w$ depends on the relative
magnitudes of the between-source variance estimate $T$
and the target variance $V(\bar R)$.
Suppose $\operatorname{Var}(\epsilon_1)<\infty$ and
$n\epsilon\to e_0<\infty$. By
\eqref{supp-eq:augmented-expansion},
\[
nV(\bar R)
=\max\left\{\frac{n-1}{N}s_n^2,n\epsilon\right\}
\xrightarrow{p}
\max\{\operatorname{Var}(\epsilon_1),e_0\}.
\]
If $nT\xrightarrow{p}\lambda\in[0,\infty]$, then
\[
w=
\frac{\max\{\operatorname{Var}(\epsilon_1),e_0\}}
{\lambda+\max\{\operatorname{Var}(\epsilon_1),e_0\}},
\]
with $w=0$ when $\lambda=\infty$.
In particular, $w=1$ when $T=o_p(n^{-1})$,
whereas $w=0$ when $T$ converges in probability
to a positive constant.

If $h$ is strictly decreasing on $(0,\infty)$, the even function $H_\alpha(u)=\Pr(|\epsilon_1-u|\le q_\alpha)$ satisfies $H_\alpha'(u)=h(u+q_\alpha)-h(u-q_\alpha)<0$ for $u>0$. Hence $q_\alpha(\beta)>q_\alpha$ whenever $\beta\ne0$. Under this strict monotonicity assumption, if $\beta\ne0$, \eqref{supp-eq:oracle-limit} and \eqref{supp-eq:eb-limit} imply that $\Pr\{L(C_n^{\rm REB})<L(C_n^{\rm EB})\}\to1$.

\paragraph*{\bfseries Proof of
\eqref{supp-eq:local-radius-expansion}}
Let $f_{a,q}(r)=\mathbf1\{|r-a|\le q\}$ and
$H(a,q)=\Pr(|R-a|\le q)$. For any fixed $K>0$, define
\[
\mathcal F_n=
\left\{f_{a,q}-f_{\theta,q_\alpha}:
|a-\theta|+|q-q_\alpha|\le K/\sqrt n\right\}.
\]
The class of interval indicators is a bounded VC class.
Hence $\bigcup_n\mathcal F_n$ is $P$-Donsker
\citep[Section~19.2]{vandervaart1998}.
Since the density is continuous at both endpoints,
\[
\sup_{f\in\mathcal F_n}\mathbb E[f(R)^2]
=O(n^{-1/2}).
\]
By Lemma~2.1 of \citet{vandervaartwellner2007}, 
\[
H_n(a,q)-H_n(\theta,q_\alpha)
=H(a,q)-H(\theta,q_\alpha)+o_p(n^{-1/2})
\]
uniformly over the given set.
By symmetry of $h$,
\[
\frac{\partial H}{\partial a}(\theta,q_\alpha)=0,
\qquad
\frac{\partial H}{\partial q}(\theta,q_\alpha)
=2h(q_\alpha).
\]
Then by the first-order Taylor expansion of $H$ at
$(\theta,q_\alpha)$, we complete the proof of  \eqref{supp-eq:local-radius-expansion}.

\newpage
\subsection{Proof of Proposition~\ref{main-prop:reb-interval}: Shape of the REB Prediction Set}\label{supp-sec:reb-interval-proof}

\paragraph*{\bfseries Interval Property}

Suppose $1/N\le\alpha<1$ and consider method $M={\rm REB}$. The Lipschitz bound \eqref{supp-eq:center-lip} holds for every given sample.
By Equation~\eqref{supp-eq:radius-lip}, $|q_n(m_M(r))-q_n(m_M(r'))|\le|m_M(r)-m_M(r')|$. Define the following two functions
\begin{equation}\label{supp-eq:endpoint-map}
 F_+(r)=m_M(r)+ q_n(m_M(r)),\qquad F_-(r)=m_M(r)- q_n(m_M(r)),
\end{equation}
whose Lipschitz constant is at most $2B/N$. If $N>2B$, both functions $r-F_+(r)$ and $r-F_-(r)$ are strictly increasing, with limits $-\infty$ and $+\infty$ as $r$ goes to the respective extremes. Let $r_-$ and $r_+$ be the unique solutions of
\begin{equation}\label{supp-eq:endpoint-roots}
 r_-=F_-(r_-),\qquad \text{and } r_+=F_+(r_+),
\end{equation}
respectively. Since $F_-\le F_+$, we also have $r_-\le r_+$. By \eqref{supp-eq:supp-gate-rank} and \eqref{supp-eq:endpoint-map},
\[
 r\in C_n^{\rm REB}\quad\Longleftrightarrow\quad
 F_-(r)\le r\le F_+(r)\quad\Longleftrightarrow\quad r_-\le r\le r_+.
\]
The endpoints on the response  scale are $f(x)+r_-$ and $f(x)+r_+$. 

Next, to compare the REB and DTA endpoints, we first
bound the distance from an arbitrary candidate
$r$ to the corresponding endpoint $r_\pm$.
For any candidate value $r$, by \eqref{supp-eq:endpoint-roots}, $|r-r_\pm|\le|r-F_\pm(r)|+(2B/N)|r-r_\pm|$. Hence
\begin{equation}\label{supp-eq:endpoint-error}
 |r-r_\pm|\le\frac{|r-F_\pm(r)|}{1-2B/N}.
\end{equation}
For DTA, $m_0(r)=(s+r)/N$ has Lipschitz constant $1/N$, so \eqref{supp-eq:endpoint-map}--\eqref{supp-eq:endpoint-error} hold with $B=1$.

\paragraph*{\bfseries Endpoint differences under a source bias}
Under the finite-variance assumptions of Theorem~\ref{main-thm:gated-efficiency}, suppose $\kappa\ge2$ and $\Pr(|\mu-\theta|\ge b)\to1$ for some $b>0$.
Let $r_\pm^M$ be the endpoints under method $M={\rm REB}$ or {\rm DTA}.
At either DTA endpoint $r=r_\pm^{\rm DTA}$, use $(t,d)=(1/N,0)$ in \eqref{supp-eq:radius-inclusions}. Then by \eqref{supp-eq:radius-rate}, $|r-\bar R|=O_p(1)$.
By \eqref{supp-eq:augmented-expansion} and \eqref{supp-eq:finite-variance}, $V=O_p(n^{-1})$ and $m_0(r)\to\theta$ in probability. Recall that $\Delta=m_0(r)-\mu$. Since $\Pr(|\mu-\theta|\ge b)\to1$ and
$m_0(r)\xrightarrow{p}\theta$, by the reverse triangle
inequality, we have
$\Pr(|\Delta|\ge b/2)\to1$.
On the event $|\Delta|\ge b/2$, by the inequality that $D^2/\{1+(D/c)^\kappa\}\le c^2$ for $\kappa\ge2$ in \eqref{supp-eq:gate-control}, we have
\begin{equation}\label{supp-eq:persistent-bias}
 |m_{\rm REB}(r)-m_0(r)|
 =\frac{V}{|\Delta|}\frac{D^2}{1+(D/c)^\kappa}
 \le \frac{c^2 V}{|\Delta|}.
\end{equation}
At the DTA solution in \eqref{supp-eq:endpoint-roots}, the change in the endpoint function \eqref{supp-eq:endpoint-map} is at most twice the center change by \eqref{supp-eq:radius-lip}. By Equations~\eqref{supp-eq:endpoint-error} and \eqref{supp-eq:persistent-bias}, we have
\begin{equation}\label{supp-eq:endpoint-comparison}
 |r_\pm^{\rm REB}-r_\pm^{\rm DTA}|
 \le \frac{2|m_{\rm REB}(r)-m_0(r)|}{1-2B/N}
 =O_p(n^{-1}).
\end{equation}
If $T=O_p(n^{-1})$, using $1+(D/c)^\kappa\ge(D/c)^\kappa$ in \eqref{supp-eq:gate-control}, we have
\[
 |m_{\rm REB}(r)-m_0(r)|
 \le c^\kappa V(T+V)^{\kappa/2-1}|\Delta|^{1-\kappa}
 =O_p(n^{-\kappa/2}).
\]
Then by \eqref{supp-eq:endpoint-comparison}, we have $|r_\pm^{\rm REB}-r_\pm^{\rm DTA}|=O_p(n^{-\kappa/2})$.

\newpage
\subsection{Proof of Corollary~\ref{main-cor:source-shift}: Robustness to A Common Source Shift}\label{supp-sec:shift-proof}

Let $\mu_d=\mu+d$ and $T=\widehat\tau^2_{-g}$. When we add $d$ to all the residuals within each source, its variance within the source will remain the same. Thus the weights in \eqref{main-eq:main-source-estimates} of the main paper stay fixed, as do the differences $\bar R_h-\bar R_{-g}$. It follows that the estimated source mean becomes $\mu_d$ and the estimated between-source variance remains $T$. Assume that $1/N\le\alpha<1$ and $N>2B$, where $B$ is defined in \eqref{supp-eq:center-lip}. At $(c,\kappa)=(2,4)$ we have $B<4$, so $n\ge9$ satisfies both conditions at $\alpha=0.1$.

\paragraph*{\bfseries REB endpoints}
Let $r_D$ be either DTA endpoint on the residual scale and let $r_d$ be the corresponding REB endpoint. At $r_D$, let $V=V(r_D)$ and $\Delta_d=\mu_d-m_0(r_D)$ for simplicity. Here $V$ is fixed and $|\Delta_d|/|d|\to1$. By \eqref{supp-eq:gate-control} with the source mean $\mu_d$, we have
\begin{equation}\label{supp-eq:shift-gap}
 \bigl|m_{{\rm REB},d}(r_D)-m_0(r_D)\bigr|
 =\frac{V}{T+V}\frac{|\Delta_d|}{1+\{|\Delta_d|/(c\sqrt{T+V})\}^{\kappa}}
 \le c^\kappa V(T+V)^{\kappa/2-1}|\Delta_d|^{1-\kappa}
\end{equation}
for $\Delta_d\ne0$. Let $F_{\pm,d}$ be the functions in \eqref{supp-eq:endpoint-map} with the new REB center. At the DTA solution $r_D$ in \eqref{supp-eq:endpoint-roots}, the bound in \eqref{supp-eq:radius-lip} gives, for the corresponding sign,
\begin{equation}\label{supp-eq:shift-map-bound}
 |r_D-F_{\pm,d}(r_D)|
 \le 2|m_{{\rm REB},d}(r_D)-m_0(r_D)|.
\end{equation}
Combining \eqref{supp-eq:shift-map-bound} with \eqref{supp-eq:endpoint-error} and \eqref{supp-eq:shift-gap}, we have
\begin{equation}\label{supp-eq:shift-endpoint}
 |r_d-r_D|\le
 \frac{2|m_{{\rm REB},d}(r_D)-m_0(r_D)|}{1-2B/N}
 =O(|d|^{1-\kappa}).
\end{equation}
Then for the length, we have $|L_{\rm REB}(d)-L_{\rm DTA}|=O(|d|^{1-\kappa})$.

\paragraph*{\bfseries EB length}
Let $C_d$ denote the EB set on the residual scale. For fixed $u\ne0$, consider the candidate $r=d u$. By Equation~\eqref{supp-eq:augmented-expansion} and the floor in equation~\eqref{main-eq:main-augmented-moments2} of the main paper, we have $V(du)\ge(du-\bar R)^2/N^2$, so the EB source weight $V(du)/\{T+V(du)\}$ tends to one. As $\mu_d/d\to1$ and $m_0(du)/d\to u/N$, we have $m_{{\rm EB},d}(du)/d\to1$. Consequently,
\begin{equation}\label{supp-eq:shift-scores}
 \frac{|du-m_{{\rm EB},d}(du)|}{|d|}\longrightarrow |u-1|,
 \qquad
 \frac{|R_i-m_{{\rm EB},d}(du)|}{|d|}\longrightarrow 1,\quad 1\le i\le n.
\end{equation}
By \eqref{supp-eq:shift-scores}, for $0<u<2$, $|u-1|<1$, so the candidate eventually has the smallest score. For $u<0$ or $u>2$, $|u-1|>1$, so the candidate eventually has the largest score. By Equation~\eqref{supp-eq:individual-p}, $p_N=1$ and $p_N=1/N$, respectively. Since $1/N\le\alpha<1$, $\mathbf1\{du\in C_d\}\to\mathbf1\{0<u<2\}$ for $u\notin\{0,2\}$.

Let $A=\max_{1\le i\le n}|R_i|$. By \eqref{supp-eq:set-envelope}, $du\in C_d$ implies $|du|\le3A+2|\mu_d|$. Hence, for $|d|\ge1$,
\begin{equation}\label{supp-eq:shift-domination}
\mathbf1\{du\in C_d\}\le\mathbf1\{|u|\le3A+2|\mu|+2\}.
\end{equation}
Applying dominated convergence with \eqref{supp-eq:shift-domination}, we have
\begin{equation}\label{supp-eq:shift-limit}
 \frac{L_{\rm EB}(d)}{|d|}
 =\int_{\mathbb R}\mathbf1\{d u\in C_d\}\,\mathrm{d}u
 \longrightarrow \int_0^2\mathrm{d}u=2.
\end{equation}

\paragraph*{\bfseries Mean lengths}
For random samples, assume $\mathbb E(A+|\mu|)<\infty$. For $|d|\ge1$, by integrating \eqref{supp-eq:shift-domination}, we have $L_{\rm EB}(d)/|d|\le 6A+4|\mu|+4$. This integrable bound and \eqref{supp-eq:shift-limit} yield $\mathbb E L_{\rm EB}(d)/|d|\to2$. For REB, by \eqref{supp-eq:gate-control}, we have $|m_{{\rm REB},d}(r_D)-m_0(r_D)|\le c\sqrt V$ for every $d$. Since $|r_D|\le3A$ by \eqref{supp-eq:dta-range}, \eqref{supp-eq:variance-root} gives $\sqrt V\le C(1+A)$ for a constant $C$ independent of $d$. Thus \eqref{supp-eq:shift-endpoint} bounds each endpoint error by an integrable multiple of $1+A$. As $\kappa>1$, both errors tend to zero. By the dominated convergence theorem,
\[
 \mathbb E\bigl|L_{\rm REB}(d)-L_{\rm DTA}\bigr|\longrightarrow0.
\]

\newpage

\begingroup
\fontsize{10.5}{12.5}\selectfont
\section{Computation details}\label{supp-sec:computation-comparators}
\subsection{Numerical computation of EB and REB}\label{supp-sec:computation}
In Step 4  of Algorithm~\ref{main-alg:subgroup-eb-reb}, we describe how to test a single candidate $r$. We now describe how to obtain a numerical
approximation to the complete set. 

Suppose our calibration residuals  are $R_1,\ldots,R_n$ with $n=n_g$. Let $N=n+1>2$, $s=\sum_i R_i$, $R_{\min}=\min_i R_i$, and $R_{\max}=\max_i R_i$. For a candidate $r$, both the EB and REB centers $m_M(r)$ are convex combinations of $m_0(r)=(s+r)/N$ and $\mu=\widehat\mu_{-g}$. To make the search efficient and reliable, we use the following practical bounds:
\begin{align*}
 L&=\min\left\{R_{ \min},2\mu-R_{\max},\frac{2s-NR_{\max}}{N-2}\right\}-1,\\
 U&=\max\left\{R_{ \max},2\mu-R_{\min},\frac{2s-NR_{\min}}{N-2}\right\}+1.
\end{align*}
Importantly, when \(r>U\), \(m_0(r)\) and \(\mu\) would fall below \((r+R_{\min})/2\). As a result, \(|r-m_M(r)|>|R_i-m_M(r)|\) for all \(i=1,\dots,n\), so the corresponding $p$-value becomes \(p(r)=1/N\). Similarly, for \(r<L\), we also have \(p(r)=1/N\).
Therefore, when $\alpha\ge1/N$, candidates outside $[L,U]$ will not be included. By the fact that the $p$-value $p(r)\geq1/N, \forall r$ (Section~\ref{main-sec:ConformalCalibration} of the main paper),  if $\alpha<1/N$, the prediction set becomes all of $\mathbb{R}$ and the length is infinite. 

\paragraph*{\bfseries Procedure used for the numerical studies}
To compute the prediction set in practice, we divide $[L,U]$ into 128 equal subintervals. On each cell $I=[l,u]$, the augmented mean $m_0(r)$ is between $m_0(l)$ and $m_0(u)$. By \eqref{main-eq:main-augmented-moments1} and \eqref{main-eq:main-augmented-moments2} of the main paper, the minimum and maximum of $|r-\bar R|$ with $\bar R=s/n$, bound the variance term $V(r)$. For EB, the source weight $V(r)/\{T+V(r)\}$ is nondecreasing in $V(r)$. For REB, we can similarly bound $D_g(r)$ in \eqref{main-eq:main-reb-gate} of the main paper. We obtain conservative but valid bounds on the overall center $m_M(r) = m_0(r) + b_M(r)\{\mu - m_0(r)\}$ over $I$, using interval arithmetic.

For each calibration residual $R_i$, the rank comparison simplifies to  
\[
 |R_i-m_M(r)|\ge |r-m_M(r)|
 \iff
 (R_i-r)\{R_i+r-2m_M(r)\}\ge0.
\]
We bound each factor over $I$, and let $[a_i,b_i]$ contain their product. Then we have the lower and upper bounds on the p-value:
\[
p_-=\frac{1+\sum_{i=1}^{n}\mathbf1\{a_i\ge0\}}{N},\qquad
 p_+=\frac{1+\sum_{i=1}^{n}\mathbf1\{b_i\ge0\}}{N}.
\]
Thus for every $r \in I$, we have $p_- \le p(r) \le p_+$. We drop the interval $I$ if $p_+ \le \alpha$, and keep it if $p_- > \alpha$.  Otherwise, we keep bisecting the interval and repeat the same procedure until the interval length is at most \(0.00025\) (or \(10^{-6}\) for Figure~\ref{main-fig:source-shift} of the main paper). If a cell remains undecided when its width reaches
the tolerance, we keep the entire cell.

Finally, we merge the overlapping or neighboring intervals into non-overlapping intervals \([\ell_k,u_k]\), for \(k=1,\dots,J\). We then return the set \(f(x)+\bigcup_{k=1}^J [\ell_k,u_k]\). The total length equals \(\sum_{k=1}^J (u_k-\ell_k)\).

\paragraph*{\bfseries Finding Endpoints for REB}
Alternatively, we can also compute each REB endpoint
by bisection on $[L,U]$.  For \(1/N \le \alpha < 1\) and \(N>2B\), Section~\ref{supp-sec:reb-interval-proof} shows that the REB endpoints are the unique roots of \(r-F_\pm(r)=0\). We run bisection on \([L,U]\) for each root until the bracketing intervals \([\ell_-,u_-]\) and \([\ell_+,u_+]\) are no wider than \(\eta\). With exact computation,
\(C_n^{\text{REB}} \subseteq I_\eta = [\ell_-,u_+],
\qquad
0 \le L(I_\eta)-L(C_n^{\text{REB}}) \le 2\eta.\)
This guarantees that the coverage lower bound remains valid. If we use the exact DTA endpoints and set \(\eta=o(n^{-1/2})\), the limiting distribution and the convergence rate for the mean absolute length difference in Theorem~\ref{main-thm:gated-efficiency} stay unchanged.

\newpage
\subsection{Implementation of comparison methods}\label{supp-sec:comparators}
All methods use the same $f$ and calibration sample. We omit the subscript $g$ for simplicity. Let $\mathbf z=(R_1,\ldots,R_n,r)$ denote the vector including the candidate $r$, and $\mathbf z_{-i}$ be the vector with the $i$-th entry removed. 

For DTO, CQR and LA-SC, the cutoff $q$ is taken as the $\lceil(n+1)(1-\alpha)\rceil$th smallest  nonconformity score among the $n$ scores, or infinity if this index exceeds $n$. 

\paragraph*{DTO}
We use the absolute residuals $|R_i|$ as the nonconformity score and a target-only cutoff \citep{lei2018predictive}. The resulting prediction interval on the residual scale is simply $[-q, q]$.

\paragraph*{DTA}
For DTA, the nonconformity score is $|z_i-\bar z|$, where $\bar z$  is the sample mean including the candidate $r$.  As shown in Section~\ref{supp-sec:finite-length-proof}, the DTA set is an interval.  

\paragraph*{RoBAS-EB}
Following \citet {ashour2026}, let $R=\max_i|R_i|$ and
$c_0=t_{-N}\bar z_{-N}/(t_{-N}+v_{-N})$
be the shrinkage estimate based on the $n$
calibration residuals. We calculate the Gaussian variance \(\widehat{\sigma}_{-i}^2\) on each leave-one-out sample \(\mathbf z_{-i}\). We use denominator n and bound the variance from below at \(10^{-8}\). The nonconformity score is
\[
 A_i=\left|z_i-\frac{t_{-i}}{t_{-i}+v_{-i}}\bar z_{-i}\right|,
\]
where $v_{-i}=\widehat\sigma_{-i}^2/n$ and $t_{-i}=\max\{\bar z_{-i}^{\,2}-v_{-i},0\}$.
We apply the cell procedure in Section~\ref{supp-sec:computation} to the leave-one-out score differences. For $R=\max_i|R_i|$ and shrinkage estimate $c_0$ from the $n$ calibration residuals, note that $p(r)=1/N$ whenever $|r|>1+\{|c_0|+(2-1/n)R\}/(1-1/n)$.

\paragraph*{NNG}
We use the Normal--Gamma predictive score \citep{ashour2026,gelman2013}, with $\theta\mid\lambda\sim N\{0,(n\lambda)^{-1}\}$ and $\lambda\sim\operatorname{Gamma}(10^{-3},10^{-3})$ where $10^{-3},10^{-3}$ are the shape-rate parameters. The posterior mean of $\theta$ gives equal weight to zero and the mean of $\mathbf z_{-i}$. Each score is the negative log density of the Student-$t$ distribution given $\mathbf z_{-i}$, including its scale normalizing constant. To have a reliable result, we floor the variance with denominator $n$ at $10^{-8}$ before updating. We repeatedly double the search radius until
we have $p(r)=1/N$
for all candidates outside the search interval.

\paragraph*{CQR}
We use the standard CQR nonconformity score \(\max\{\ell(X_i)-R_i,\,R_i-u(X_i)\}\) \citep{romano2019cqr}, where \(\ell(x)\) and \(u(x)\) estimate the lower and upper quantiles of the residual distribution at $x$. The interval on the residual scale is \([\ell(x)-q,\,u(x)+q]\). In our residual simulation studies, we set \(\ell\) and u to the 0.05 and 0.95 empirical quantiles of the combined source residuals by the inverse empirical distribution function. For hospital data, we fit quantile regressions at these levels to the out-of-bag residuals. We order the two predictions at each $x$ to
ensure $\ell(x)\le u(x)$.

\paragraph*{LA-SC}
The nonconformity score for LA-SC is $|R_i|/s(X_i)$ \citep{lei2018predictive}, where $s(x)>0$ estimates the residual scale. The resulting residual interval is $[-qs(x),qs(x)]$. When $s(x)$ is a constant, LA-SC and DTO give the same results in our residual simulation studies.
For hospital data, we fit a second random forest to the absolute out-of-bag training residuals and bound its scale predictions below by $10^{-3}$ to have stability numerically.

\newpage

\endgroup
\section{Additional numerical studies}\label{supp-sec:additional-simulations}

\subsection{Gate sensitivity}\label{supp-sec:gate-sensitivity}
We study how the gate parameters $(c,\kappa)$ affect REB.
Tables~\ref{supp-tab:gate-tuning}--\ref{supp-tab:gate-conflict} report empirical coverage and mean width for the four scenarios in Section~\ref{main-sec:simulation} of the main paper.
For each scenario, we use the same 300 replications for all 15 parameter pairs, with $n_g=10$ and $G=12$.
The width $W_M$ is the total length of the prediction set for method $M$, and $\bar W_M$ is its average over the 300 replications. For each pair $(c,\kappa)$, $\Delta W$ gives the mean paired difference in width between REB and DTA. Negative values favor REB. Parentheses give Monte Carlo standard errors. Boldface, single underlining and double underlining identify the three smallest unrounded mean widths in that order.

\begin{table}[!htbp]
\caption{Gate sensitivity under Scenario (1): balanced sources. $\bar W_{\rm DTA}= 4.098$.}\label{supp-tab:gate-tuning}
\centering\footnotesize\renewcommand{\arraystretch}{0.94}
\setlength{\tabcolsep}{4pt}
\begin{tabular}{rrrrr}\toprule
$c$&$\kappa$&Coverage&Width&$\Delta W$\\
\midrule
1 & 2 & 0.919 (0.004) & 3.971 (0.059) & -0.128 (0.016) \\
1 & 4 & 0.919 (0.004) & 4.008 (0.060) & -0.090 (0.018) \\
1 & 8 & 0.919 (0.005) & 4.036 (0.061) & -0.062 (0.020) \\
1.5 & 2 & 0.919 (0.004) & 3.934 (0.059) & -0.164 (0.020) \\
1.5 & 4 & 0.919 (0.004) & 3.946 (0.058) & -0.152 (0.023) \\
1.5 & 8 & 0.920 (0.004) & 3.963 (0.059) & -0.135 (0.025) \\
2 & 2 & 0.918 (0.004) & 3.916 (0.058) & -0.182 (0.023) \\
2 & 4 & 0.918 (0.004) & 3.916 (0.058) & -0.182 (0.026) \\
2 & 8 & 0.918 (0.004) & 3.922 (0.059) & -0.177 (0.029) \\
3 & 2 & 0.918 (0.004) & 3.903 (0.058) & -0.195 (0.026) \\
3 & 4 & 0.918 (0.004) & \dunderline{3.900 (0.058)} & -0.199 (0.029) \\
3 & 8 & 0.917 (0.004) & \textbf{3.898 (0.058)} & -0.200 (0.030) \\
4 & 2 & 0.918 (0.004) & 3.900 (0.058) & -0.198 (0.028) \\
4 & 4 & 0.918 (0.004) & \underline{3.900 (0.058)} & -0.199 (0.030) \\
4 & 8 & 0.918 (0.004) & 3.901 (0.058) & -0.197 (0.030) \\
\bottomrule\end{tabular}
\end{table}

\begin{table}[!htbp]
\caption{Gate sensitivity under Scenario (2): unequal source precision. $\bar W_{\rm DTA}=4.098$.}\label{supp-tab:gate-unequal}
\centering\footnotesize\renewcommand{\arraystretch}{0.94}
\setlength{\tabcolsep}{4pt}
\begin{tabular}{rrrrr}\toprule
$c$&$\kappa$&Coverage&Width&$\Delta W$\\
\midrule
1 & 2 & 0.918 (0.004) & 3.962 (0.059) & -0.136 (0.014) \\
1 & 4 & 0.919 (0.004) & 3.988 (0.059) & -0.110 (0.016) \\
1 & 8 & 0.919 (0.004) & 4.010 (0.060) & -0.088 (0.018) \\
1.5 & 2 & 0.918 (0.004) & 3.928 (0.058) & -0.170 (0.018) \\
1.5 & 4 & 0.918 (0.004) & 3.931 (0.057) & -0.167 (0.021) \\
1.5 & 8 & 0.918 (0.004) & 3.939 (0.058) & -0.159 (0.023) \\
2 & 2 & 0.918 (0.004) & 3.912 (0.058) & -0.187 (0.021) \\
2 & 4 & 0.918 (0.004) & 3.911 (0.057) & -0.188 (0.024) \\
2 & 8 & 0.917 (0.004) & 3.913 (0.057) & -0.185 (0.026) \\
3 & 2 & 0.918 (0.004) & 3.901 (0.057) & -0.197 (0.024) \\
3 & 4 & 0.917 (0.004) & \textbf{3.899 (0.057)} & -0.199 (0.026) \\
3 & 8 & 0.917 (0.004) & 3.901 (0.057) & -0.197 (0.027) \\
4 & 2 & 0.918 (0.004) & \underline{3.900 (0.057)} & -0.199 (0.025) \\
4 & 4 & 0.918 (0.004) & \dunderline{3.900 (0.057)} & -0.198 (0.027) \\
4 & 8 & 0.918 (0.004) & 3.902 (0.057) & -0.196 (0.027) \\
\bottomrule\end{tabular}
\end{table}

\FloatBarrier

\newpage
At the default values $(c,\kappa)=(2,4)$, REB reduces mean width relative to DTA by 0.182, 0.188 and 0.178 in the balanced, unequal source precision and heteroscedastic scenarios, respectively.
In the isolated-conflict scenario, the mean width is 3.808 for REB and 3.798 for DTA.
When $c$ increases to 4, the mean width for REB ranges from 4.338 to 5.076, depending on $\kappa$.

Given a fixed standardized difference $D$, increasing $c$ gives more weight to the source mean (see \eqref{main-eq:main-reb-gate} in the main paper).
A larger $c$ can reduce the interval length when sources agree with the target, but make the interval wider when they disagree.
For fixed $c$, increasing $\kappa$ increases borrowing when $0<D<c$ and decreases it when $D>c$.
At $D=c$, REB uses half of the EB source weight for any $\kappa$.

\begin{table}[!htbp]
\caption{Gate sensitivity under Scenario (3): heteroscedastic. $\bar W_{\rm DTA}=4.613$.}\label{supp-tab:gate-hetero}
\centering\footnotesize\renewcommand{\arraystretch}{0.94}
\setlength{\tabcolsep}{4pt}
\begin{tabular}{rrrrr}\toprule
$c$&$\kappa$&Coverage&Width&$\Delta W$\\
\midrule
1 & 2 & 0.907 (0.001) & 4.473 (0.049) & -0.140 (0.006) \\
1 & 4 & 0.907 (0.001) & 4.507 (0.049) & -0.105 (0.006) \\
1 & 8 & 0.907 (0.001) & 4.533 (0.049) & -0.080 (0.007) \\
1.5 & 2 & 0.907 (0.001) & 4.440 (0.048) & -0.172 (0.008) \\
1.5 & 4 & 0.907 (0.001) & 4.459 (0.049) & -0.154 (0.008) \\
1.5 & 8 & 0.908 (0.001) & 4.483 (0.049) & -0.130 (0.009) \\
2 & 2 & 0.907 (0.001) & 4.427 (0.048) & -0.186 (0.009) \\
2 & 4 & 0.908 (0.001) & 4.435 (0.048) & -0.178 (0.009) \\
2 & 8 & 0.908 (0.001) & 4.449 (0.049) & -0.164 (0.010) \\
3 & 2 & 0.908 (0.001) & \textbf{4.420 (0.048)} & -0.193 (0.010) \\
3 & 4 & 0.908 (0.001) & \dunderline{4.423 (0.048)} & -0.190 (0.010) \\
3 & 8 & 0.908 (0.001) & 4.426 (0.048) & -0.187 (0.011) \\
4 & 2 & 0.908 (0.001) & \underline{4.420 (0.048)} & -0.192 (0.010) \\
4 & 4 & 0.908 (0.001) & 4.424 (0.048) & -0.189 (0.011) \\
4 & 8 & 0.908 (0.001) & 4.425 (0.048) & -0.188 (0.011) \\ 
\bottomrule\end{tabular}
\end{table}

\begin{table}[!htbp]
\caption{Gate sensitivity under Scenario (4): isolated target conflict. $\bar W_{\rm DTA}=3.798$.}\label{supp-tab:gate-conflict}
\centering\footnotesize\renewcommand{\arraystretch}{0.94}
\setlength{\tabcolsep}{4pt}
\begin{tabular}{rrrrr}\toprule
$c$&$\kappa$&Coverage&Width&$\Delta W$\\
\midrule
1 & 2 & 0.896 (0.005) & 3.811 (0.061) & 0.013 (0.005) \\
1 & 4 & 0.896 (0.005) & 3.799 (0.061) & 0.001 (0.000) \\
1 & 8 & 0.896 (0.005) & \textbf{3.799 (0.060)} & 0.000 (0.000) \\
1.5 & 2 & 0.897 (0.005) & 3.847 (0.063) & 0.049 (0.010) \\
1.5 & 4 & 0.896 (0.005) & 3.801 (0.061) & 0.003 (0.001) \\
1.5 & 8 & 0.896 (0.005) & \underline{3.799 (0.060)} & 0.000 (0.000) \\
2 & 2 & 0.898 (0.005) & 3.932 (0.066) & 0.133 (0.018) \\
2 & 4 & 0.896 (0.005) & 3.808 (0.061) & 0.009 (0.003) \\
2 & 8 & 0.896 (0.005) & \dunderline{3.799 (0.061)} & 0.000 (0.000) \\
3 & 2 & 0.901 (0.005) & 4.329 (0.081) & 0.530 (0.036) \\
3 & 4 & 0.896 (0.005) & 3.884 (0.068) & 0.085 (0.018) \\
3 & 8 & 0.896 (0.005) & 3.828 (0.065) & 0.029 (0.015) \\
4 & 2 & 0.903 (0.005) & 5.076 (0.099) & 1.277 (0.054) \\
4 & 4 & 0.898 (0.005) & 4.390 (0.108) & 0.591 (0.061) \\
4 & 8 & 0.895 (0.005) & 4.338 (0.117) & 0.539 (0.070) \\
\bottomrule\end{tabular}
\end{table}

\FloatBarrier

\newpage

\subsection{Paired width comparisons in simulations}\label{supp-sec:pairedcomparisons}
In each replication, we compare two methods $M$ and $M^{\prime}$ on the same data and compute the paired width difference $\Delta W_{M,M^{\prime}}=W_M-W_{M^{\prime}}$.
A negative value means that $M$ gives a shorter prediction set.
In the heteroscedastic scenario, we first average widths over the targets evaluated in each replication. We report the mean difference over 300 replications and its Monte Carlo standard error.

For $G=12$, Tables~\ref{supp-tab:paired-simulation} and~\ref{supp-tab:paired-simulation-n20} compare EB and REB with the other six methods at $n_g=10$ and $20$, respectively. DTO and LA-SC give the same widths in these simulations.
In the first three scenarios, EB and REB give shorter prediction sets on average than most other methods. The reductions in mean width relative to DTA are larger at $n_g=10$ than at $n_g=20$.
With unequal source precision, both methods give slightly wider sets than CQR at $n_g=10$ and slightly shorter sets at $n_g=20$.
Under isolated conflict, REB, DTA and RoBAS-EB have similar mean widths. The mean width for EB is greater than that for DTA by 4.966 at $n_g=10$ and 4.623 at $n_g=20$.

Table~\ref{supp-tab:paired-groups} reports the differences for $G=6,12,24,48$ at $n_g=10$.
In the first three scenarios, the mean widths for EB and REB generally decrease relative to DTA as $G$ increases.
With unequal source precision, the reduction for REB is nearly the same at $G=24$ (0.194) and $G=48$ (0.191).
Under isolated conflict, the mean width difference from DTA increases from 4.847 to 5.061 for EB and stays near 0.009 for REB.

\begin{table}[!htbp]
\caption{Mean paired width differences over 300 repetitions at $n_g=10$ and $G=12$. Numbers in parentheses are Monte Carlo standard errors. The nominal coverage is $90\%$, and REB uses $(c,\kappa)=(2,4)$. }\label{supp-tab:paired-simulation}
\centering\scriptsize
\setlength{\tabcolsep}{4pt}
\begin{tabular}{lrrrr}\toprule
Comparison & Balanced & Unequal precision & Heteroscedastic & Isolated conflict\\\midrule
EB -- DTO / LA-SC & -3.222 (0.061) & -3.222 (0.059) & -1.235 (0.018) & -0.237 (0.028)\\
EB -- DTA & -0.199 (0.030) & -0.198 (0.027) & -0.189 (0.011) & 4.966 (0.060)\\
EB -- NNG & -1.493 (0.052) & -1.492 (0.050) & -0.530 (0.013) & 2.476 (0.033)\\
EB -- RoBAS-EB & -0.227 (0.031) & -0.226 (0.028) & -0.233 (0.011) & 4.959 (0.059)\\
EB -- CQR & -0.030 (0.011) & 0.003 (0.015) & -0.125 (0.010) & -0.241 (0.029)\\
\midrule
REB -- DTO / LA-SC & -3.206 (0.060) & -3.211 (0.058) & -1.224 (0.018) & -5.194 (0.053)\\
REB -- DTA & -0.182 (0.026) & -0.188 (0.024) & -0.178 (0.009) & 0.009 (0.003)\\
REB -- NNG & -1.477 (0.051) & -1.482 (0.049) & -0.519 (0.012) & -2.481 (0.042)\\
REB -- RoBAS-EB & -0.210 (0.028) & -0.216 (0.025) & -0.222 (0.010) & 0.002 (0.002)\\
REB -- CQR & -0.013 (0.013) & 0.013 (0.016) & -0.114 (0.011) & -5.198 (0.056)\\
\midrule
REB -- EB & 0.017 (0.007) & 0.010 (0.006) & 0.011 (0.003) & -4.957 (0.060)\\
\bottomrule\end{tabular}
\end{table}

\begin{table}[!htbp]
\caption{Mean paired width differences over 300 repetitions at $n_g=20$ and $G=12$. Numbers in parentheses are Monte Carlo standard errors. The nominal coverage is $90\%$, and REB uses $(c,\kappa)=(2,4)$.}\label{supp-tab:paired-simulation-n20}
\centering\scriptsize
\setlength{\tabcolsep}{4pt}
\begin{tabular}{lrrrr}\toprule
Comparison & Balanced & Unequal precision & Heteroscedastic & Isolated conflict\\
\midrule
EB -- DTO / LA-SC & -3.182 (0.046) & -3.195 (0.046) & -1.227 (0.014) & -0.589 (0.048)\\
EB -- DTA & -0.025 (0.017) & -0.038 (0.016) & -0.064 (0.007) & 4.623 (0.065)\\
EB -- NNG & -1.320 (0.038) & -1.333 (0.038) & -0.443 (0.010) & 2.264 (0.049)\\
EB -- RoBAS-EB & -0.033 (0.018) & -0.045 (0.016) & -0.096 (0.008) & 4.621 (0.064)\\
EB -- CQR & -0.009 (0.012) & -0.007 (0.014) & -0.079 (0.007) & -0.602 (0.049)\\
\midrule
REB -- DTO / LA-SC & -3.183 (0.047) & -3.204 (0.046) & -1.229 (0.014) & -5.211 (0.040)\\
REB -- DTA & -0.027 (0.014) & -0.047 (0.013) & -0.066 (0.006) & 0.001 (0.000)\\
REB -- NNG & -1.321 (0.038) & -1.341 (0.038) & -0.445 (0.009) & -2.358 (0.034)\\
REB -- RoBAS-EB & -0.034 (0.014) & -0.054 (0.013) & -0.098 (0.007) & -0.001 (0.001)\\
REB -- CQR & -0.010 (0.014) & -0.016 (0.015) & -0.082 (0.008) & -5.224 (0.042)\\
\midrule
REB -- EB & -0.001 (0.007) & -0.009 (0.006) & -0.002 (0.003) & -4.622 (0.065)\\
\bottomrule\end{tabular}
\end{table}

\begin{table}[p]
\caption{Mean paired width differences over 300 repetitions at $n_g=10$ and $G=6, 12, 24, 48$. Numbers in parentheses are Monte Carlo standard errors. The nominal coverage is $90\%$, and REB uses $(c,\kappa)=(2,4)$. In Scenario (1), each source contributes 20 observations. In Scenario (2), the numbers of high- and low-precision sources are $(3,2)$, $(6,5)$, $(13,10)$ and $(26,21)$ for the four values of $G$, respectively. In both scenarios, the total source sample size increases with $G$.}\label{supp-tab:paired-groups}\centering
\scriptsize
\setlength{\tabcolsep}{4pt}
\renewcommand{\arraystretch}{0.95}
\begin{tabular}{lrrrr}
\toprule
Comparison & $G=6$ & $G=12$ & $G=24$ & $G=48$ \\
\midrule
\multicolumn{5}{l}{\textit{Balanced source precision}}\\
\addlinespace[2pt]
EB -- DTO / LA-SC
& -3.192 (0.061) & -3.222 (0.061)
& -3.234 (0.060) & -3.238 (0.060)\\
EB -- DTA
& -0.168 (0.031) & -0.199 (0.030)
& -0.210 (0.029) & -0.215 (0.029)\\
EB -- NNG
& -1.463 (0.052) & -1.493 (0.052)
& -1.505 (0.051) & -1.509 (0.051)\\
EB -- RoBAS-EB
& -0.197 (0.032) & -0.227 (0.031)
& -0.239 (0.030) & -0.243 (0.030)\\
EB -- CQR
& -0.030 (0.016) & -0.030 (0.011)
& -0.012 (0.009) & -0.007 (0.007)\\
\addlinespace[2pt]
REB -- DTO / LA-SC
& -3.181 (0.060) & -3.206 (0.060)
& -3.216 (0.060) & -3.221 (0.059)\\
REB -- DTA
& -0.157 (0.027) & -0.182 (0.026)
& -0.192 (0.026) & -0.197 (0.026)\\
REB -- NNG
& -1.452 (0.051) & -1.477 (0.051)
& -1.486 (0.051) & -1.491 (0.050)\\
REB -- RoBAS-EB
& -0.186 (0.028) & -0.210 (0.028)
& -0.220 (0.027) & -0.225 (0.027)\\
REB -- CQR
& -0.019 (0.018) & -0.013 (0.013)
& 0.006 (0.011) & 0.011 (0.010)\\
REB -- EB
& 0.011 (0.007) & 0.017 (0.007)
& 0.018 (0.006) & 0.018 (0.006)\\

\midrule
\multicolumn{5}{l}{\textit{Unequal source precision}}\\
\addlinespace[2pt]
EB -- DTO / LA-SC
& -3.213 (0.059) & -3.222 (0.059)
& -3.231 (0.059) & -3.231 (0.059)\\
EB -- DTA
& -0.189 (0.027) & -0.198 (0.027)
& -0.207 (0.027) & -0.207 (0.027)\\
EB -- NNG
& -1.484 (0.050) & -1.492 (0.050)
& -1.502 (0.050) & -1.502 (0.050)\\
EB -- RoBAS-EB
& -0.218 (0.028) & -0.226 (0.028)
& -0.236 (0.028) & -0.236 (0.028)\\
EB -- CQR
& -0.003 (0.018) & 0.003 (0.015)
& -0.006 (0.013) & -0.003 (0.011)\\
\addlinespace[2pt]
REB -- DTO / LA-SC
& -3.199 (0.059) & -3.211 (0.058)
& -3.217 (0.058) & -3.215 (0.059)\\
REB -- DTA
& -0.175 (0.024) & -0.188 (0.024)
& -0.194 (0.024) & -0.191 (0.024)\\
REB -- NNG
& -1.470 (0.050) & -1.482 (0.049)
& -1.488 (0.049) & -1.486 (0.050)\\
REB -- RoBAS-EB
& -0.204 (0.025) & -0.216 (0.025)
& -0.222 (0.025) & -0.220 (0.025)\\
REB -- CQR
& 0.011 (0.019) & 0.013 (0.016)
& 0.007 (0.014) & 0.013 (0.013)\\
REB -- EB
& 0.014 (0.007) & 0.010 (0.006)
& 0.014 (0.006) & 0.016 (0.006)\\

\midrule
\multicolumn{5}{l}{\textit{Heteroscedastic, offset 1}}\\
\addlinespace[2pt]
EB -- DTO / LA-SC
& -1.220 (0.018) & -1.235 (0.018)
& -1.245 (0.018) & -1.254 (0.018)\\
EB -- DTA
& -0.174 (0.011) & -0.189 (0.011)
& -0.198 (0.011) & -0.208 (0.011)\\
EB -- NNG
& -0.515 (0.013) & -0.530 (0.013)
& -0.539 (0.013) & -0.549 (0.012)\\
EB -- RoBAS-EB
& -0.218 (0.011) & -0.233 (0.011)
& -0.242 (0.011) & -0.252 (0.011)\\
EB -- CQR
& -0.240 (0.018) & -0.125 (0.010)
& -0.057 (0.006) & -0.029 (0.005)\\
\addlinespace[2pt]
REB -- DTO / LA-SC
& -1.215 (0.018) & -1.224 (0.018)
& -1.232 (0.018) & -1.239 (0.018)\\
REB -- DTA
& -0.169 (0.010) & -0.178 (0.009)
& -0.185 (0.009) & -0.193 (0.009)\\
REB -- NNG
& -0.510 (0.013) & -0.519 (0.012)
& -0.526 (0.012) & -0.534 (0.012)\\
REB -- RoBAS-EB
& -0.213 (0.010) & -0.222 (0.010)
& -0.229 (0.010) & -0.237 (0.010)\\
REB -- CQR
& -0.235 (0.018) & -0.114 (0.011)
& -0.044 (0.007) & -0.014 (0.006)\\
REB -- EB
& 0.005 (0.004) & 0.011 (0.003)
& 0.013 (0.003) & 0.015 (0.003)\\

\midrule
\multicolumn{5}{l}{\textit{Isolated target conflict}}\\
\addlinespace[2pt]
EB -- DTO / LA-SC
& -0.356 (0.042) & -0.237 (0.028)
& -0.183 (0.018) & -0.142 (0.012)\\
EB -- DTA
& 4.847 (0.069) & 4.966 (0.060)
& 5.021 (0.055) & 5.061 (0.055)\\
EB -- NNG
& 2.357 (0.046) & 2.476 (0.033)
& 2.531 (0.025) & 2.571 (0.021)\\
EB -- RoBAS-EB
& 4.840 (0.068) & 4.959 (0.059)
& 5.014 (0.054) & 5.054 (0.053)\\
EB -- CQR
& -0.378 (0.043) & -0.241 (0.029)
& -0.189 (0.019) & -0.134 (0.012)\\
\addlinespace[2pt]
REB -- DTO / LA-SC
& -5.194 (0.053) & -5.194 (0.053)
& -5.194 (0.054) & -5.195 (0.054)\\
REB -- DTA
& 0.009 (0.003) & 0.009 (0.003)
& 0.009 (0.002) & 0.009 (0.002)\\
REB -- NNG
& -2.481 (0.042) & -2.481 (0.042)
& -2.481 (0.042) & -2.482 (0.042)\\
REB -- RoBAS-EB
& 0.002 (0.002) & 0.002 (0.002)
& 0.002 (0.002) & 0.001 (0.002)\\
REB -- CQR
& -5.215 (0.057) & -5.198 (0.056)
& -5.201 (0.054) & -5.187 (0.054)\\
REB -- EB
& -4.838 (0.069) & -4.957 (0.060)
& -5.011 (0.054) & -5.053 (0.054)\\
\bottomrule
\end{tabular}
\end{table}

\FloatBarrier
\newpage
\subsection{Additional hospital results}\label{supp-sec:additional-hospital}
In this subsection, we provide additional statewide and local comparisons for the SPARCS hospital analysis in Section~\ref{main-sec:empirical} of the main paper. We use the same fitted random forest models and the same splitting for $n_g=10, 20$. %

In Table~\ref{main-tab:statewide-gains} of the main paper, we show the comparisons among EB, REB and DTA.  Now we report the comparison of EB/REB with the remaining five comparison methods (DTO, NNG, RoBAS-EB, CQR and LA-SC).
 As in Table~\ref{main-tab:statewide-gains} of the main paper, at each split, we take the averaged difference from the 25 target hospitals, and then compute the mean and s.e. from the 100 splits.
Across all four cohorts at both $n_g=10, 20$, both EB and REB achieve substantially shorter sets than DTO, NNG, CQR and LA-SC. The reductions in mean width relative to RoBAS-EB are more modest.

\begin{table}[!htbp]\hypersetup{linkcolor=black,filecolor=black}
\caption{Mean paired width differences over all 25 target hospitals and 100 splits. Pairwise comparisons among EB, REB and DTA are reported in Table~\ref{main-tab:statewide-gains} of the main paper. Numbers in parentheses are Monte Carlo standard errors. Negative values mean that the first method gives shorter sets on average.}\label{supp-pair-h-Average-ng10}\label{supp-pair-h-Average}
\centering\footnotesize\renewcommand{\arraystretch}{1.11}\setlength{\tabcolsep}{4pt}
\resizebox{\textwidth}{!}{\begin{tabular}{@{}lrrrr@{}}\toprule
Comparison & Pneumonia & Heart failure & Hip replacement & Knee replacement\\\midrule
\multicolumn{5}{@{}l}{\textit{A. $n_g=10$}}\\[2pt]
EB -- DTO & -0.4778 (0.0098) & -0.4955 (0.0105) & -0.4550 (0.0064) & -0.3162 (0.0067)\\
EB -- NNG & -0.1301 (0.0062) & -0.1289 (0.0065) & -0.1946 (0.0032) & -0.1233 (0.0038)\\
EB -- RoBAS-EB & -0.0158 (0.0029) & -0.0317 (0.0028) & -0.0289 (0.0027) & -0.0265 (0.0025)\\
EB -- CQR & -0.5814 (0.0121) & -0.5491 (0.0127) & -0.4268 (0.0090) & -0.3102 (0.0096)\\
EB -- LA-SC & -0.6710 (0.0149) & -0.7149 (0.0179) & -0.4455 (0.0117) & -0.3616 (0.0135)\\
\addlinespace[4pt]
REB -- DTO & -0.4750 (0.0100) & -0.4905 (0.0109) & -0.4651 (0.0067) & -0.3190 (0.0068)\\
REB -- NNG & -0.1273 (0.0064) & -0.1240 (0.0070) & -0.2047 (0.0035) & -0.1261 (0.0040)\\
REB -- RoBAS-EB & -0.0130 (0.0023) & -0.0267 (0.0022) & -0.0391 (0.0020) & -0.0294 (0.0016)\\
REB -- CQR & -0.5786 (0.0122) & -0.5442 (0.0130) & -0.4370 (0.0090) & -0.3130 (0.0096)\\
REB -- LA-SC & -0.6682 (0.0150) & -0.7099 (0.0181) & -0.4556 (0.0114) & -0.3644 (0.0133)\\
\midrule
\multicolumn{5}{@{}l}{\textit{B. $n_g=20$}}\\[2pt]
EB -- DTO & -0.5690 (0.0081) & -0.6149 (0.0086) & -0.5309 (0.0045) & -0.3828 (0.0055)\\
EB -- NNG & -0.1740 (0.0051) & -0.1940 (0.0056) & -0.2292 (0.0025) & -0.1414 (0.0033)\\
EB -- RoBAS-EB & -0.0091 (0.0017) & -0.0151 (0.0016) & -0.0194 (0.0016) & -0.0110 (0.0013)\\
EB -- CQR & -0.6669 (0.0100) & -0.6546 (0.0103) & -0.5086 (0.0067) & -0.4252 (0.0065)\\
EB -- LA-SC & -0.7004 (0.0117) & -0.7560 (0.0128) & -0.5267 (0.0081) & -0.4095 (0.0082)\\
\addlinespace[4pt]
REB -- DTO & -0.5681 (0.0082) & -0.6138 (0.0087) & -0.5327 (0.0046) & -0.3825 (0.0056)\\
REB -- NNG & -0.1730 (0.0052) & -0.1929 (0.0057) & -0.2310 (0.0028) & -0.1412 (0.0034)\\
REB -- RoBAS-EB & -0.0082 (0.0015) & -0.0140 (0.0015) & -0.0212 (0.0013) & -0.0107 (0.0011)\\
REB -- CQR & -0.6660 (0.0101) & -0.6536 (0.0104) & -0.5104 (0.0068) & -0.4249 (0.0066)\\
REB -- LA-SC & -0.6994 (0.0117) & -0.7550 (0.0129) & -0.5286 (0.0080) & -0.4092 (0.0082)\\
\bottomrule\end{tabular}}
\end{table}

\clearpage
\paragraph*{\bfseries Borrowing diagnostics}
In Table~\ref{supp-tab:hospital-diagnostics}, we evaluate the weight of sources for  EB and REB at 
$n_g=10, 20$. Under each target and each split, we compute $a=\bar R_g-\widehat\mu_{-g}$. Then we calculate the standardized difference $D=D_g(r)$, the gate $\rho=\rho_g(r)$ and the source weights $b_{\rm EB}=1-\widehat a_g(r)$ and $b_{\rm REB}=\rho b_{\rm EB}$ at $r=\bar R_g$ using Equations \eqref{main-eq:main-reb-gate} and \eqref{main-eq:main-reb-center} of the main paper.

Let $[a_D,b_D]$ be the interval by DTA  on the residual scale. We define the alignment measure in the last column of Table~\ref{supp-tab:hospital-diagnostics} as the proportion of splits satisfying $\bar R_g^+(a_D)\le\widehat\mu_{-g}\le\bar R_g^+(b_D)$, showing that the source center $\widehat\mu_{-g}$ is between the augmented target means when the candidate residual is evaluated at the two DTA endpoints.

We focus on two hospitals with different geographic settings. Our Lady of Lourdes Memorial Hospital in Binghamton (ID 43) is 106.8\,km from the nearest other study hospital. BronxCare Hospital Center in the Bronx (ID 1178) has 10 other study hospitals within 25\,km and 13 within 50\,km. 

EB assigns more weight to the sources at Hospital 43 than at Hospital 1178 in all four cohorts. For heart failure at $n_g=20$, the mean weights at the two hospitals are 0.0536 and 0.0162, respectively. 
Even though EB has a smaller weight at Hospital 1178 than 43, EB still reduces the average width by 0.0118 compared with DTA. For Hospital 43, EB raises the average width by 0.0005. This means a higher source weight by itself does not guarantee a bigger improvement.

\begin{table}[!htbp]
\caption{Diagnostics for the hospital data averaged over 100 splits. Rows labeled ``All'' report averages across all 25 target hospitals, and Alignment gives the proportion of splits in which $\bar R_g^+(a_D)\le\widehat\mu_{-g}\le\bar R_g^+(b_D)$.}\label{supp-tab:hospital-diagnostics-ng10}\label{supp-tab:hospital-diagnostics}
\centering\footnotesize\renewcommand{\arraystretch}{0.93}\setlength{\tabcolsep}{4pt}
\resizebox{0.94\textwidth}{!}{\begin{tabular}{@{}llrrrrrrr@{}}\toprule
Hospital & Cohort & $a$ & $|a|$ & $D$ & $\rho$ & $b_{\rm EB}$ & $b_{\rm REB}$ & Alignment\\\midrule
\multicolumn{9}{@{}l}{\textit{A. $n_g=10$}}\\[2pt]
43 & Pneumonia & -0.5357 & 0.5357 & 0.9445 & 0.9259 & 0.1053 & 0.0961 & 0.0000\\
43 & Heart failure & -0.6742 & 0.6742 & 1.1179 & 0.8835 & 0.0932 & 0.0821 & 0.0100\\
43 & Hip replacement & -0.1210 & 0.1587 & 0.3744 & 0.9942 & 0.1095 & 0.1090 & 0.3600\\
43 & Knee replacement & -0.2111 & 0.2157 & 0.4493 & 0.9939 & 0.0512 & 0.0510 & 0.1100\\
\addlinespace[2pt]
1178 & Pneumonia & -0.4391 & 0.4391 & 0.8097 & 0.9670 & 0.0303 & 0.0296 & 0.0000\\
1178 & Heart failure & -0.5571 & 0.5571 & 0.9594 & 0.9407 & 0.0277 & 0.0265 & 0.0000\\
1178 & Hip replacement & -0.6822 & 0.6822 & 1.7046 & 0.6511 & 0.0930 & 0.0631 & 0.0000\\
1178 & Knee replacement & -0.8900 & 0.8900 & 2.0883 & 0.4629 & 0.0454 & 0.0220 & 0.0000\\
\addlinespace[2pt]
All & Pneumonia & 0.0311 & 0.5122 & 0.9139 & 0.8956 & 0.1040 & 0.0932 & 0.1028\\
All & Heart failure & 0.0383 & 0.5585 & 0.9272 & 0.8975 & 0.0979 & 0.0878 & 0.0912\\
All & Hip replacement & -0.0443 & 0.3674 & 0.8942 & 0.8709 & 0.1138 & 0.1001 & 0.1648\\
All & Knee replacement & -0.1887 & 0.4106 & 0.9349 & 0.8510 & 0.0826 & 0.0727 & 0.1660\\
\midrule
\multicolumn{9}{@{}l}{\textit{B. $n_g=20$}}\\[2pt]
43 & Pneumonia & -0.5105 & 0.5105 & 0.9229 & 0.9425 & 0.0653 & 0.0611 & 0.0000\\
43 & Heart failure & -0.6451 & 0.6451 & 1.0942 & 0.9032 & 0.0536 & 0.0482 & 0.0000\\
43 & Hip replacement & -0.1299 & 0.1444 & 0.3485 & 0.9960 & 0.0661 & 0.0658 & 0.1800\\
43 & Knee replacement & -0.1933 & 0.1936 & 0.4071 & 0.9963 & 0.0302 & 0.0301 & 0.0100\\
\addlinespace[2pt]
1178 & Pneumonia & -0.4420 & 0.4420 & 0.8193 & 0.9688 & 0.0175 & 0.0171 & 0.0000\\
1178 & Heart failure & -0.5584 & 0.5584 & 0.9664 & 0.9446 & 0.0162 & 0.0154 & 0.0000\\
1178 & Hip replacement & -0.6536 & 0.6536 & 1.6581 & 0.6755 & 0.0648 & 0.0452 & 0.0000\\
1178 & Knee replacement & -0.9030 & 0.9030 & 2.1411 & 0.4366 & 0.0247 & 0.0110 & 0.0000\\
\addlinespace[2pt]
All & Pneumonia & 0.0311 & 0.5050 & 0.9234 & 0.8962 & 0.0620 & 0.0555 & 0.0400\\
All & Heart failure & 0.0441 & 0.5526 & 0.9388 & 0.9005 & 0.0576 & 0.0517 & 0.0312\\
All & Hip replacement & -0.0436 & 0.3506 & 0.8769 & 0.8752 & 0.0683 & 0.0604 & 0.0640\\
All & Knee replacement & -0.1896 & 0.4018 & 0.9336 & 0.8508 & 0.0486 & 0.0429 & 0.0796\\
\bottomrule\end{tabular}}
\end{table}

\clearpage
\paragraph*{\bfseries Hospital 43}
In Tables \ref {supp-tab:hospital-43-main} and \ref {supp-pair-h-43}, we report the coverage, mean width, and paired width differences when Lourdes Hospital (ID 43) is the target. For hip and knee replacement with \(n_g=10\), both EB and REB give shorter intervals on average than DTA. On the other hand, DTA obtains slightly shorter intervals for the two cohorts of pneumonia and heart failure. These results match those in Table \ref {supp-tab:hospital-diagnostics}. For both calibration sample sizes, LA-SC achieves the smallest mean width in the two replacement cohorts.

\begin{table}[!htbp]
\caption{Lourdes Hospital (ID 43) as the target. Mean coverage (top) and width (bottom) over 100 splits. Parentheses give Monte Carlo standard errors for mean widths. Boldface, single underlining and double underlining mark the three smallest unrounded mean widths, respectively.}\label{supp-tab:hospital-43-ng10}\label{supp-tab:hospital-43-main}
\centering\footnotesize\renewcommand{\arraystretch}{1.02}\setlength{\tabcolsep}{4pt}
\resizebox{\textwidth}{!}{\begin{tabular}{@{}lrrrr@{}}\toprule
Method & Pneumonia & Heart failure & Hip replacement & Knee replacement\\\midrule
\multicolumn{5}{@{}l}{\textit{A. $n_g=10$}}\\[2pt]
DTO & \shortstack[r]{0.9180\\3.7491 (0.1274)} & \shortstack[r]{0.9075\\3.7353 (0.1094)} & \shortstack[r]{0.9164\\2.3534 (0.1255)} & \shortstack[r]{0.8971\\\dunderline{1.4368 (0.0504)}} \\[2pt]
DTA & \shortstack[r]{0.9099\\\textbf{2.8366 (0.1087)}} & \shortstack[r]{0.9148\\\textbf{2.6567 (0.0948)}} & \shortstack[r]{0.9166\\2.2845 (0.1264)} & \shortstack[r]{0.9087\\1.5677 (0.0481)} \\[2pt]
NNG & \shortstack[r]{0.9161\\3.1572 (0.1189)} & \shortstack[r]{0.9074\\3.0678 (0.1029)} & \shortstack[r]{0.9155\\2.3113 (0.1259)} & \shortstack[r]{0.9055\\1.4832 (0.0492)} \\[2pt]
RoBAS-EB & \shortstack[r]{0.9111\\2.8960 (0.1162)} & \shortstack[r]{0.9135\\2.7140 (0.1024)} & \shortstack[r]{0.9168\\2.3051 (0.1263)} & \shortstack[r]{0.9041\\1.5068 (0.0493)} \\[2pt]
CQR & \shortstack[r]{0.9184\\4.1143 (0.1640)} & \shortstack[r]{0.9086\\4.1763 (0.1534)} & \shortstack[r]{0.9116\\2.2486 (0.1211)} & \shortstack[r]{0.9021\\\underline{1.4191 (0.0294)}} \\[2pt]
LA-SC & \shortstack[r]{0.9189\\4.5817 (0.2308)} & \shortstack[r]{0.9105\\4.6363 (0.2037)} & \shortstack[r]{0.9153\\\textbf{2.1879 (0.1432)}} & \shortstack[r]{0.8951\\\textbf{1.3081 (0.0292)}} \\[2pt]
\addlinespace[2pt]
Subgroup-EB & \shortstack[r]{0.9106\\\underline{2.8618 (0.1187)}} & \shortstack[r]{0.9140\\\underline{2.6931 (0.1019)}} & \shortstack[r]{0.9161\\\underline{2.2354 (0.1239)}} & \shortstack[r]{0.9095\\1.5320 (0.0459)} \\[2pt]
Subgroup-REB & \shortstack[r]{0.9107\\\dunderline{2.8636 (0.1182)}} & \shortstack[r]{0.9145\\\dunderline{2.6956 (0.1018)}} & \shortstack[r]{0.9161\\\dunderline{2.2359 (0.1239)}} & \shortstack[r]{0.9095\\1.5326 (0.0459)} \\[2pt]
\midrule
\multicolumn{5}{@{}l}{\textit{B. $n_g=20$}}\\[2pt]
DTO & \shortstack[r]{0.9055\\3.4065 (0.0980)} & \shortstack[r]{0.9073\\3.4475 (0.0694)} & \shortstack[r]{0.9038\\1.8656 (0.0901)} & \shortstack[r]{0.9013\\\dunderline{1.3400 (0.0376)}} \\[2pt]
DTA & \shortstack[r]{0.9079\\\dunderline{2.5511 (0.0790)}} & \shortstack[r]{0.9130\\\textbf{2.3964 (0.0584)}} & \shortstack[r]{0.9072\\1.7539 (0.0801)} & \shortstack[r]{0.8983\\1.3604 (0.0338)} \\[2pt]
NNG & \shortstack[r]{0.9009\\2.7603 (0.0908)} & \shortstack[r]{0.9063\\2.7310 (0.0634)} & \shortstack[r]{0.9055\\1.7944 (0.0853)} & \shortstack[r]{0.8995\\\underline{1.3373 (0.0362)}} \\[2pt]
RoBAS-EB & \shortstack[r]{0.9072\\2.5527 (0.0808)} & \shortstack[r]{0.9125\\2.4034 (0.0591)} & \shortstack[r]{0.9074\\1.7957 (0.0832)} & \shortstack[r]{0.8995\\1.3468 (0.0358)} \\[2pt]
CQR & \shortstack[r]{0.9048\\3.6843 (0.1306)} & \shortstack[r]{0.9039\\3.6987 (0.1093)} & \shortstack[r]{0.8964\\1.8012 (0.0771)} & \shortstack[r]{0.9063\\1.3758 (0.0224)} \\[2pt]
LA-SC & \shortstack[r]{0.9036\\3.8968 (0.1637)} & \shortstack[r]{0.9070\\3.9865 (0.1469)} & \shortstack[r]{0.9064\\\textbf{1.6872 (0.0797)}} & \shortstack[r]{0.9001\\\textbf{1.2903 (0.0224)}} \\[2pt]
\addlinespace[2pt]
Subgroup-EB & \shortstack[r]{0.9080\\\textbf{2.5462 (0.0822)}} & \shortstack[r]{0.9125\\\underline{2.3969 (0.0599)}} & \shortstack[r]{0.9070\\\underline{1.7363 (0.0785)}} & \shortstack[r]{0.8988\\1.3519 (0.0333)} \\[2pt]
Subgroup-REB & \shortstack[r]{0.9079\\\underline{2.5472 (0.0820)}} & \shortstack[r]{0.9122\\\dunderline{2.3989 (0.0597)}} & \shortstack[r]{0.9070\\\dunderline{1.7366 (0.0786)}} & \shortstack[r]{0.8988\\1.3520 (0.0333)} \\[2pt]
\bottomrule\end{tabular}}
\end{table}

\clearpage
At $n_g=20$, EB gives the smallest mean width for pneumonia, followed by REB and DTA. For heart failure, DTA ranks first, followed by EB and REB. In both cohorts, the paired differences from DTA are small relative to their Monte Carlo standard errors (Table~\ref{supp-pair-h-43}). For hip replacement, EB and REB rank second and third and reduce mean width relative to DTA by 1.00\% and 0.98\%, respectively. For knee replacement, both methods reduce mean width by about 0.62\% relative to DTA. %

\begin{table}[!htbp]
\caption{Hospital 43. Mean paired width differences over 100 splits. Numbers in parentheses are Monte Carlo standard errors. Negative values mean that the first method gives shorter sets on average.}\label{supp-pair-h-43-ng10}\label{supp-pair-h-43}
\centering\footnotesize\renewcommand{\arraystretch}{1.11}\setlength{\tabcolsep}{4pt}
\resizebox{\textwidth}{!}{\begin{tabular}{@{}lrrrr@{}}\toprule
Comparison & Pneumonia & Heart failure & Hip replacement & Knee replacement\\\midrule
\multicolumn{5}{@{}l}{\textit{A. $n_g=10$}}\\[2pt]
EB -- DTO & -0.8874 (0.0593) & -1.0422 (0.0526) & -0.1179 (0.0271) & 0.0952 (0.0173)\\
EB -- DTA & 0.0252 (0.0223) & 0.0364 (0.0201) & -0.0490 (0.0079) & -0.0357 (0.0035)\\
EB -- NNG & -0.2954 (0.0397) & -0.3747 (0.0371) & -0.0759 (0.0155) & 0.0488 (0.0093)\\
EB -- RoBAS-EB & -0.0342 (0.0147) & -0.0209 (0.0135) & -0.0696 (0.0118) & 0.0252 (0.0077)\\
EB -- CQR & -1.2526 (0.0885) & -1.4832 (0.0860) & -0.0132 (0.0299) & 0.1129 (0.0348)\\
EB -- LA-SC & -1.7199 (0.1483) & -1.9432 (0.1391) & 0.0475 (0.0588) & 0.2239 (0.0262)\\
\addlinespace[4pt]
REB -- DTO & -0.8855 (0.0602) & -1.0397 (0.0539) & -0.1175 (0.0271) & 0.0958 (0.0173)\\
REB -- DTA & 0.0270 (0.0208) & 0.0389 (0.0178) & -0.0486 (0.0078) & -0.0352 (0.0034)\\
REB -- NNG & -0.2936 (0.0406) & -0.3722 (0.0386) & -0.0754 (0.0155) & 0.0494 (0.0094)\\
REB -- RoBAS-EB & -0.0324 (0.0131) & -0.0184 (0.0111) & -0.0692 (0.0118) & 0.0258 (0.0077)\\
REB -- CQR & -1.2507 (0.0894) & -1.4807 (0.0871) & -0.0128 (0.0300) & 0.1135 (0.0348)\\
REB -- LA-SC & -1.7181 (0.1492) & -1.9406 (0.1398) & 0.0479 (0.0588) & 0.2245 (0.0263)\\
\addlinespace[4pt]
REB -- EB & 0.0018 (0.0019) & 0.0025 (0.0033) & 0.0004 (0.0001) & 0.0006 (0.0001)\\
\midrule
\multicolumn{5}{@{}l}{\textit{B. $n_g=20$}}\\[2pt]
EB -- DTO & -0.8603 (0.0590) & -1.0506 (0.0474) & -0.1293 (0.0249) & 0.0120 (0.0115)\\
EB -- DTA & -0.0049 (0.0093) & 0.0005 (0.0078) & -0.0176 (0.0040) & -0.0085 (0.0012)\\
EB -- NNG & -0.2141 (0.0455) & -0.3341 (0.0398) & -0.0581 (0.0144) & 0.0147 (0.0067)\\
EB -- RoBAS-EB & -0.0065 (0.0046) & -0.0065 (0.0042) & -0.0594 (0.0114) & 0.0052 (0.0074)\\
EB -- CQR & -1.1381 (0.0864) & -1.3018 (0.0797) & -0.0650 (0.0248) & -0.0238 (0.0252)\\
EB -- LA-SC & -1.3506 (0.1156) & -1.5896 (0.1188) & 0.0490 (0.0338) & 0.0617 (0.0225)\\
\addlinespace[4pt]
REB -- DTO & -0.8593 (0.0595) & -1.0487 (0.0478) & -0.1290 (0.0249) & 0.0121 (0.0115)\\
REB -- DTA & -0.0039 (0.0086) & 0.0025 (0.0068) & -0.0173 (0.0039) & -0.0084 (0.0012)\\
REB -- NNG & -0.2131 (0.0460) & -0.3321 (0.0403) & -0.0577 (0.0144) & 0.0147 (0.0068)\\
REB -- RoBAS-EB & -0.0056 (0.0038) & -0.0045 (0.0030) & -0.0591 (0.0114) & 0.0052 (0.0074)\\
REB -- CQR & -1.1371 (0.0868) & -1.2998 (0.0801) & -0.0646 (0.0248) & -0.0238 (0.0252)\\
REB -- LA-SC & -1.3496 (0.1160) & -1.5876 (0.1191) & 0.0494 (0.0338) & 0.0617 (0.0225)\\
\addlinespace[4pt]
REB -- EB & 0.0010 (0.0009) & 0.0020 (0.0012) & 0.0004 (0.0001) & 0.0001 (0.0000)\\
\bottomrule\end{tabular}}
\end{table}

\clearpage
\paragraph*{\bfseries Hospital 1178}
The corresponding numerical results for BronxCare Hospital Center (ID 1178) are given in Tables~\ref{supp-tab:hospital-1178-ng10} and~\ref{supp-pair-h-1178-ng10}. At $n_g=10$, EB has the smallest mean width, and REB has the second-smallest mean width, across all four cohorts. REB yields clear reductions from DTA for pneumonia and heart failure, while the differences in the two replacement cohorts are small compared to their Monte Carlo standard errors.

\begin{table}[!htbp]
\caption{BronxCare Hospital Center (ID 1178) as the target. Mean coverage (top) and width (bottom) over 100 splits. Parentheses give Monte Carlo standard errors for mean widths. Boldface, single underlining and double underlining mark the three smallest unrounded mean widths, respectively.}\label{supp-tab:hospital-1178-ng10}\label{supp-tab:sparcs-primary}
\centering\footnotesize\renewcommand{\arraystretch}{1.02}\setlength{\tabcolsep}{4pt}
\resizebox{\textwidth}{!}{\begin{tabular}{@{}lrrrr@{}}\toprule
Method & Pneumonia & Heart failure & Hip replacement & Knee replacement\\\midrule
\multicolumn{5}{@{}l}{\textit{A. $n_g=10$}}\\[2pt]
DTO & \shortstack[r]{0.9137\\2.1185 (0.0275)} & \shortstack[r]{0.9147\\2.0536 (0.0279)} & \shortstack[r]{0.9050\\2.1381 (0.0445)} & \shortstack[r]{0.9259\\2.3056 (0.0289)} \\[2pt]
DTA & \shortstack[r]{0.8956\\1.3916 (0.0866)} & \shortstack[r]{0.9101\\1.4919 (0.0709)} & \shortstack[r]{0.8918\\\dunderline{1.8524 (0.0650)}} & \shortstack[r]{0.9141\\1.3566 (0.0455)} \\[2pt]
NNG & \shortstack[r]{0.9085\\1.6294 (0.0489)} & \shortstack[r]{0.9110\\1.5739 (0.0368)} & \shortstack[r]{0.8940\\1.9102 (0.0473)} & \shortstack[r]{0.9264\\1.7292 (0.0278)} \\[2pt]
RoBAS-EB & \shortstack[r]{0.8946\\\dunderline{1.3715 (0.0828)}} & \shortstack[r]{0.9108\\\dunderline{1.4667 (0.0676)}} & \shortstack[r]{0.8925\\1.8629 (0.0620)} & \shortstack[r]{0.9153\\\dunderline{1.3538 (0.0443)}} \\[2pt]
CQR & \shortstack[r]{0.8969\\2.1568 (0.0236)} & \shortstack[r]{0.9060\\2.1796 (0.0361)} & \shortstack[r]{0.9080\\2.6300 (0.0518)} & \shortstack[r]{0.9185\\2.7455 (0.0386)} \\[2pt]
LA-SC & \shortstack[r]{0.8966\\2.3160 (0.0438)} & \shortstack[r]{0.9066\\2.3231 (0.0523)} & \shortstack[r]{0.9068\\2.2280 (0.0373)} & \shortstack[r]{0.9274\\2.3978 (0.0321)} \\[2pt]
\addlinespace[2pt]
Subgroup-EB & \shortstack[r]{0.8954\\\textbf{1.3530 (0.0809)}} & \shortstack[r]{0.9110\\\textbf{1.4447 (0.0657)}} & \shortstack[r]{0.8913\\\textbf{1.8319 (0.0577)}} & \shortstack[r]{0.9164\\\textbf{1.3459 (0.0402)}} \\[2pt]
Subgroup-REB & \shortstack[r]{0.8954\\\underline{1.3546 (0.0810)}} & \shortstack[r]{0.9110\\\underline{1.4477 (0.0659)}} & \shortstack[r]{0.8920\\\underline{1.8456 (0.0606)}} & \shortstack[r]{0.9162\\\underline{1.3508 (0.0427)}} \\[2pt]
\midrule
\multicolumn{5}{@{}l}{\textit{B. $n_g=20$}}\\[2pt]
DTO & \shortstack[r]{0.9013\\2.0172 (0.0184)} & \shortstack[r]{0.9073\\1.9920 (0.0212)} & \shortstack[r]{0.9038\\2.0228 (0.0184)} & \shortstack[r]{0.9089\\2.2030 (0.0235)} \\[2pt]
DTA & \shortstack[r]{0.8963\\1.1281 (0.0462)} & \shortstack[r]{0.9179\\1.2922 (0.0401)} & \shortstack[r]{0.9203\\1.8578 (0.0496)} & \shortstack[r]{0.9020\\\textbf{1.1919 (0.0250)}} \\[2pt]
NNG & \shortstack[r]{0.8987\\1.4513 (0.0273)} & \shortstack[r]{0.9109\\1.4684 (0.0227)} & \shortstack[r]{0.9107\\1.8932 (0.0324)} & \shortstack[r]{0.9090\\1.5801 (0.0213)} \\[2pt]
RoBAS-EB & \shortstack[r]{0.8963\\\dunderline{1.1268 (0.0449)}} & \shortstack[r]{0.9175\\\dunderline{1.2840 (0.0391)}} & \shortstack[r]{0.9197\\\dunderline{1.8515 (0.0469)}} & \shortstack[r]{0.9021\\\underline{1.1935 (0.0249)}} \\[2pt]
CQR & \shortstack[r]{0.9041\\2.1295 (0.0140)} & \shortstack[r]{0.9042\\2.1033 (0.0196)} & \shortstack[r]{0.9087\\2.5087 (0.0268)} & \shortstack[r]{0.9096\\2.6110 (0.0248)} \\[2pt]
LA-SC & \shortstack[r]{0.8933\\2.1744 (0.0189)} & \shortstack[r]{0.9121\\2.2099 (0.0250)} & \shortstack[r]{0.9042\\2.1719 (0.0217)} & \shortstack[r]{0.9087\\2.2986 (0.0272)} \\[2pt]
\addlinespace[2pt]
Subgroup-EB & \shortstack[r]{0.8962\\\textbf{1.1243 (0.0450)}} & \shortstack[r]{0.9174\\\textbf{1.2805 (0.0388)}} & \shortstack[r]{0.9187\\\textbf{1.8402 (0.0452)}} & \shortstack[r]{0.9017\\1.1970 (0.0247)} \\[2pt]
Subgroup-REB & \shortstack[r]{0.8961\\\underline{1.1245 (0.0450)}} & \shortstack[r]{0.9173\\\underline{1.2812 (0.0389)}} & \shortstack[r]{0.9195\\\underline{1.8453 (0.0463)}} & \shortstack[r]{0.9025\\\dunderline{1.1947 (0.0249)}} \\[2pt]
\bottomrule\end{tabular}}
\end{table}

\clearpage
At $n_g=20$, EB, REB and RoBAS-EB give the three smallest mean widths, in that order, for pneumonia, heart failure and hip replacement. For knee replacement, DTA ranks first, followed by RoBAS-EB and REB. 

For knee replacement at Hospital 1178 with $n_g=20$, the mean gate is 0.4366. The mean source weight falls from 0.0247 for EB to 0.0110 for REB. The mean width for REB is 0.0023 smaller than that for EB and 0.0028 larger than that for DTA. 

\begin{table}[!htbp]
\caption{Hospital 1178. Mean paired width differences over 100 splits. Numbers in parentheses are Monte Carlo standard errors. Negative values mean that the first method gives shorter sets on average.}\label{supp-pair-h-1178-ng10}\label{supp-pair-h-1178}
\centering\footnotesize\renewcommand{\arraystretch}{1.11}\setlength{\tabcolsep}{4pt}
\resizebox{\textwidth}{!}{\begin{tabular}{@{}lrrrr@{}}\toprule
Comparison & Pneumonia & Heart failure & Hip replacement & Knee replacement\\\midrule
\multicolumn{5}{@{}l}{\textit{A. $n_g=10$}}\\[2pt]
EB -- DTO & -0.7656 (0.0694) & -0.6089 (0.0637) & -0.3062 (0.0411) & -0.9597 (0.0326)\\
EB -- DTA & -0.0387 (0.0061) & -0.0472 (0.0059) & -0.0205 (0.0197) & -0.0108 (0.0123)\\
EB -- NNG & -0.2764 (0.0428) & -0.1292 (0.0442) & -0.0783 (0.0186) & -0.3833 (0.0259)\\
EB -- RoBAS-EB & -0.0186 (0.0025) & -0.0220 (0.0029) & -0.0310 (0.0123) & -0.0080 (0.0098)\\
EB -- CQR & -0.8039 (0.0705) & -0.7349 (0.0668) & -0.7981 (0.0490) & -1.3996 (0.0381)\\
EB -- LA-SC & -0.9630 (0.0747) & -0.8784 (0.0734) & -0.3961 (0.0484) & -1.0520 (0.0397)\\
\addlinespace[4pt]
REB -- DTO & -0.7640 (0.0695) & -0.6059 (0.0640) & -0.2924 (0.0460) & -0.9548 (0.0371)\\
REB -- DTA & -0.0371 (0.0060) & -0.0442 (0.0056) & -0.0067 (0.0137) & -0.0058 (0.0063)\\
REB -- NNG & -0.2749 (0.0429) & -0.1262 (0.0445) & -0.0645 (0.0239) & -0.3784 (0.0309)\\
REB -- RoBAS-EB & -0.0170 (0.0023) & -0.0190 (0.0026) & -0.0173 (0.0061) & -0.0030 (0.0037)\\
REB -- CQR & -0.8023 (0.0706) & -0.7319 (0.0670) & -0.7843 (0.0532) & -1.3947 (0.0420)\\
REB -- LA-SC & -0.9614 (0.0748) & -0.8754 (0.0736) & -0.3824 (0.0526) & -1.0470 (0.0432)\\
\addlinespace[4pt]
REB -- EB & 0.0016 (0.0002) & 0.0030 (0.0004) & 0.0138 (0.0070) & 0.0049 (0.0064)\\
\midrule
\multicolumn{5}{@{}l}{\textit{B. $n_g=20$}}\\[2pt]
EB -- DTO & -0.8929 (0.0404) & -0.7115 (0.0409) & -0.1826 (0.0430) & -1.0060 (0.0283)\\
EB -- DTA & -0.0038 (0.0020) & -0.0118 (0.0022) & -0.0177 (0.0095) & 0.0051 (0.0051)\\
EB -- NNG & -0.3270 (0.0286) & -0.1879 (0.0330) & -0.0530 (0.0210) & -0.3831 (0.0222)\\
EB -- RoBAS-EB & -0.0024 (0.0007) & -0.0035 (0.0006) & -0.0113 (0.0047) & 0.0035 (0.0038)\\
EB -- CQR & -1.0051 (0.0411) & -0.8228 (0.0394) & -0.6685 (0.0499) & -1.4140 (0.0296)\\
EB -- LA-SC & -1.0500 (0.0440) & -0.9294 (0.0405) & -0.3317 (0.0482) & -1.1016 (0.0339)\\
\addlinespace[4pt]
REB -- DTO & -0.8927 (0.0404) & -0.7108 (0.0410) & -0.1775 (0.0442) & -1.0082 (0.0288)\\
REB -- DTA & -0.0036 (0.0020) & -0.0110 (0.0021) & -0.0125 (0.0067) & 0.0028 (0.0024)\\
REB -- NNG & -0.3268 (0.0286) & -0.1871 (0.0330) & -0.0479 (0.0230) & -0.3854 (0.0228)\\
REB -- RoBAS-EB & -0.0023 (0.0006) & -0.0027 (0.0005) & -0.0062 (0.0019) & 0.0012 (0.0010)\\
REB -- CQR & -1.0050 (0.0411) & -0.8221 (0.0395) & -0.6634 (0.0512) & -1.4163 (0.0300)\\
REB -- LA-SC & -1.0498 (0.0441) & -0.9286 (0.0405) & -0.3266 (0.0494) & -1.1039 (0.0341)\\
\addlinespace[4pt]
REB -- EB & 0.0002 (0.0001) & 0.0008 (0.0001) & 0.0051 (0.0033) & -0.0023 (0.0029)\\
\bottomrule\end{tabular}}
\end{table}

\clearpage
\paragraph*{\bfseries Local borrowing}
In the local source analysis of Section~\ref{main-sec:local-borrowing} of the main paper, each of the 15 eligible target hospitals has 2 to 10 study hospitals within 25\,km, and the stratification by $\bar D$ is held fixed across splits. Now we show the detailed comparisons. 

In Table~\ref{supp-tab:high-conflict-surgical},  we report the cohort-level local comparisons in Panel A.
In addition, we choose two hospitals, Hospitals 511 and 1304, and report  their individual cohort-level results from statewide sources and from local sources in Panels B and C, respectively. 

Under local borrowing, the gains of REB over EB are clear in hip and knee replacement. In Panel C, for example, for knee replacement at Hospital 511 with $n_g=10$, $\bar D$ reaches $7.19$, and by calculation, the gate lowers the mean local source weight from $0.335$ to $0.003$. This down-weighting from the gate protection leads to the reduction of the mean width from $2.979$ under EB to $1.520$ under REB, close to $1.484$ for DTA.

These two hospitals account for most of the overall local difference in Table~\ref{main-tab:hospital-regimes-local} of the main paper (Panel A). Removing these two hospitals will reduce the mean width advantage of REB over EB  from $0.0460$ to $0.0011$ (s.e.\ $0.0014$) at $n_g=10$ and from $0.0228$ to $0.0042$ (s.e.\ $0.0010$) at $n_g=20$.

\begin{table}[!htbp]
\caption{ Coverage and mean paired width differences over 100 splits for local and high-discrepancy hospital comparisons. Panel A averages across the 15 targets with at least two sources within 25\,km. Panels B and C compare Hospitals 511 and 1304 under statewide and local pools. Here $\bar D$ is the 100-split mean standardized difference, with Monte Carlo standard errors in parentheses.}\label{supp-tab:high-conflict-surgical}
\centering\scriptsize
\setlength{\tabcolsep}{2.6pt}\renewcommand{\arraystretch}{1.0}
\resizebox{\textwidth}{!}{\begin{tabular}{@{}llrrrrrrr@{}}\toprule
 & &  & \multicolumn{2}{c}{Coverage} & DTA & \multicolumn{3}{c@{}}{Mean paired width difference}\\
\cmidrule(lr){4-5}\cmidrule(l){7-9}
$n_g$ & Target or cohort & $\bar D$ & EB & REB & width & EB $-$ DTA & REB $-$ DTA & REB $-$ EB\\\midrule
\multicolumn{9}{@{}l}{\textit{A. Local sources, all 15 eligible targets}}\\[2pt]
10 & Pneumonia & 1.14 & 0.9095 & 0.9094 & 2.7224 & 0.0187 (0.0069) & 0.0167 (0.0055) & $-$0.0020 (0.0023)\\
10 & Heart failure & 1.23 & 0.9102 & 0.9101 & 2.7781 & 0.0046 (0.0083) & 0.0042 (0.0064) & $-$0.0004 (0.0033)\\
10 & Hip replacement & 1.28 & 0.9095 & 0.9075 & 2.0870 & 0.0512 (0.0058) & $-$0.0213 (0.0033) & $-$0.0725 (0.0040)\\
10 & Knee replacement & 1.44 & 0.9089 & 0.9098 & 1.8604 & 0.0978 (0.0037) & $-$0.0114 (0.0022) & $-$0.1092 (0.0029)\\
\addlinespace[2pt]
20 & Pneumonia & 1.19 & 0.9047 & 0.9045 & 2.3797 & 0.0105 (0.0046) & 0.0066 (0.0033) & $-$0.0039 (0.0019)\\
20 & Heart failure & 1.24 & 0.9032 & 0.9033 & 2.4483 & 0.0060 (0.0039) & 0.0049 (0.0028) & $-$0.0011 (0.0017)\\
20 & Hip replacement & 1.31 & 0.9055 & 0.9050 & 1.7723 & 0.0254 (0.0038) & $-$0.0110 (0.0014) & $-$0.0364 (0.0032)\\
20 & Knee replacement & 1.50 & 0.9046 & 0.9045 & 1.5233 & 0.0535 (0.0036) & 0.0037 (0.0010) & $-$0.0498 (0.0032)\\
\midrule
\multicolumn{9}{@{}l}{\textit{B. Statewide sources, Hospitals 511 and 1304}}\\[2pt]
10 & 511, hip & 2.44 & 0.9175 & 0.9164 & 2.0049 & 0.3186 (0.0337) & 0.1406 (0.0169) & $-$0.1780 (0.0205)\\
10 & 511, knee & 2.82 & 0.9308 & 0.9312 & 1.4845 & 0.2122 (0.0349) & 0.0647 (0.0141) & $-$0.1475 (0.0234)\\
10 & 1304, hip & 2.65 & 0.9192 & 0.9156 & 1.9485 & 0.3727 (0.0338) & 0.1282 (0.0162) & $-$0.2446 (0.0242)\\
10 & 1304, knee & 2.95 & 0.9045 & 0.9082 & 1.2456 & 0.1635 (0.0266) & 0.0275 (0.0054) & $-$0.1361 (0.0216)\\
\addlinespace[2pt]
20 & 511, hip & 2.48 & 0.9021 & 0.8999 & 1.6469 & 0.0361 (0.0145) & 0.0077 (0.0042) & $-$0.0284 (0.0107)\\
20 & 511, knee & 2.87 & 0.9193 & 0.9192 & 1.1426 & 0.0260 (0.0110) & 0.0032 (0.0020) & $-$0.0227 (0.0091)\\
20 & 1304, hip & 2.64 & 0.8901 & 0.8915 & 1.5777 & 0.0711 (0.0129) & 0.0156 (0.0033) & $-$0.0555 (0.0102)\\
20 & 1304, knee & 3.01 & 0.8967 & 0.8968 & 1.0587 & 0.0193 (0.0080) & 0.0024 (0.0013) & $-$0.0169 (0.0068)\\
\midrule
\multicolumn{9}{@{}l}{\textit{C. Local sources, Hospitals 511 and 1304}}\\[2pt]
10 & 511, hip & 4.27 & 0.9192 & 0.9170 & 2.0049 & 0.9111 (0.0423) & 0.1814 (0.0234) & $-$0.7298 (0.0386)\\
10 & 511, knee & 7.19 & 0.9247 & 0.9296 & 1.4845 & 1.4942 (0.0365) & 0.0355 (0.0117) & $-$1.4588 (0.0343)\\
10 & 1304, hip & 2.59 & 0.9192 & 0.9155 & 1.9485 & 0.3789 (0.0337) & 0.1473 (0.0175) & $-$0.2316 (0.0240)\\
10 & 1304, knee & 3.33 & 0.9038 & 0.9082 & 1.2456 & 0.2046 (0.0319) & 0.0204 (0.0041) & $-$0.1842 (0.0281)\\
\addlinespace[2pt]
20 & 511, hip & 4.74 & 0.9049 & 0.8994 & 1.6469 & 0.4128 (0.0392) & 0.0052 (0.0023) & $-$0.4077 (0.0376)\\
20 & 511, knee & 7.82 & 0.9218 & 0.9183 & 1.1426 & 0.5987 (0.0467) & 0.0009 (0.0004) & $-$0.5978 (0.0464)\\
20 & 1304, hip & 2.59 & 0.8899 & 0.8917 & 1.5777 & 0.0769 (0.0137) & 0.0186 (0.0038) & $-$0.0583 (0.0107)\\
20 & 1304, knee & 3.40 & 0.8964 & 0.8966 & 1.0587 & 0.0238 (0.0092) & 0.0018 (0.0010) & $-$0.0220 (0.0083)\\
\bottomrule\end{tabular}}
\end{table}

\newpage

\FloatBarrier

\clearpage
\phantomsection
\addcontentsline{toc}{section}{References}
\bibliographystyle{plainnat}
\nocite{morris2019}
\bibliography{references}

@article{angelopoulos2023,
  author = {Angelopoulos, A. N. and Bates, S.},
  title = {{Conformal prediction: A gentle introduction}},
  year = {2023},
  journal = {Foundations and Trends in Machine Learning},
  volume = {16},
  pages = {494--591}
}

@inproceedings{ashour2026,
  author = {Ashouritaklimi, K. and Cortinovis, S. and Caron, F.},
  title = {{Robust Bayes-assisted conformal prediction}},
  year = {2026},
  booktitle = {Proceedings of the 43rd International Conference on Machine Learning},
  pages = {4158--4202}
 }

@article{bersson2024,
  author = {Bersson, Elizabeth and Hoff, Peter D.},
  title = {{Optimal conformal prediction for small areas}},
  year = {2024},
  journal = {Journal of Survey Statistics and Methodology},
  volume = {12},
  number = {5},
  pages = {1464--1488}
}

@article{barber2021,
  author = {Barber, R. F. and Cand\`es, E. J. and Ramdas, A. and Tibshirani, R. J.},
  title = {{The limits of distribution-free conditional predictive inference}},
  year = {2021},
  journal = {Information and Inference: A Journal of the IMA},
  volume = {10},
  pages = {455--482}
}

@inproceedings{bhagwat2025,
  author = {Bhagwat, P. and Kong, L. and Jiang, B.},
  title = {{CBMA}: Improving conformal prediction through {Bayesian} model averaging},
  year = {2025},
  booktitle = {{International Conference on Learning Representations}}
}

@inproceedings{bostrom2020,
  author = {Bostr\"om, H. and Johansson, U.},
  title = {{Mondrian conformal regressors}},
  year = {2020},
  booktitle = {Proceedings of the Ninth Symposium on Conformal and Probabilistic Prediction and Applications},
  pages = {114--133}
}

@article{dunn2023,
  author = {Dunn, R. and Wasserman, L. and Ramdas, A.},
  title = {{Distribution-free prediction sets with random effects}},
  year = {2023},
  journal = {Journal of the American Statistical Association},
  volume = {118},
  pages = {2491--2502}
}

@inproceedings{fong2021,
  author = {Fong, E. and Holmes, C. C.},
  title = {{Conformal Bayesian computation}},
  year = {2021},
  booktitle = {Advances in Neural Information Processing Systems},
 pages = {18268--18279}
}

@article{gibbs2025,
  author = {Gibbs, I. and Cherian, J. J. and Cand\`es, E. J.},
  title = {{Conformal prediction with conditional guarantees}},
  year = {2025},
  journal = {Journal of the Royal Statistical Society Series B: Statistical Methodology},
  volume = {87},
  pages = {1100--1126}
}

@article{hoff2023,
  author = {Hoff, P. D.},
  title = {{Bayes-optimal prediction with frequentist coverage control}},
  year = {2023},
  journal = {Bernoulli},
  volume = {29},
  pages = {901--928}
}

@article{hore2025,
  author = {Hore, R. and Barber, R. F.},
  title = {{Conformal prediction with local weights: randomization enables robust guarantees}},
  year = {2025},
  journal = {Journal of the Royal Statistical Society Series B: Statistical Methodology},
  volume = {87},
  pages = {549--578}
}

@inproceedings{kiyani2024,
  author = {Kiyani, S. and Pappas, G. J. and Hassani, H.},
  title = {{Conformal prediction with learned features}},
  year = {2024},
  booktitle = {Proceedings of the 41st International Conference on Machine Learning},
  pages = {24749--24769}
}

@article{lei2014,
  author = {Lei, J. and Wasserman, L.},
  title = {{Distribution-free prediction bands for non-parametric regression}},
  year = {2014},
  journal = {Journal of the Royal Statistical Society Series B: Statistical Methodology},
  volume = {76},
  pages = {71--96}
}

@misc{mallick2026,
  author = {Mallick, S. and {Tchetgen Tchetgen}, E. and Dobriban, E. and Lee, Y.},
  title = {{Generalized hierarchical conformal prediction}},
  year = {2026},
  howpublished = {arXiv preprint arXiv:2608.15500}
}

@inproceedings{martinez2024,
  author = {{Martinez Gil}, N. and Patel, D. and Reddy, C. and Ganapavarapu, G. and Vaculin, R. and Kalagnanam, J.},
  title = {{Identifying homogeneous and interpretable groups for conformal prediction}},
  year = {2024},
  booktitle = {Proceedings of the Fortieth Conference on Uncertainty in Artificial Intelligence},
  pages = {2471--2485}
}

@inproceedings{romano2020,
  author = {Romano, Y. and Sesia, M. and Cand\`es, E. J.},
  title = {{Classification with valid and adaptive coverage}},
  year = {2020},
  booktitle = {Advances in Neural Information Processing Systems},
  pages = {3581--3591}
}

@inproceedings{tibshirani2019,
  author = {Tibshirani, R. J. and Barber, R. F. and Cand\`es, E. J. and Ramdas, A.},
  title = {{Conformal prediction under covariate shift}},
  year = {2019},
  booktitle = {Advances in Neural Information Processing Systems},
  pages = {2526--2536}
}

@book{vovk2005,
  author = {Vovk, V. and Gammerman, A. and Shafer, G.},
  title = {{Algorithmic Learning in a Random World}},
  year = {2005},
  publisher = {Springer},
  address = {New York}
}

@article{morris1983,
  author = {Morris, C. N.},
  title = {Parametric empirical {Bayes} inference: Theory and applications},
  year = {1983},
  journal = {Journal of the American Statistical Association},
  volume = {78},
  number = {381},
  pages = {47--55}
}

@book{gelman2013,
  author = {Gelman, A. and Carlin, J. B. and Stern, H. S. and Dunson, D. B. and Vehtari, A. and Rubin, D. B.},
  title = {{Bayesian Data Analysis}},
  edition = {3rd},
  year = {2013},
  publisher = {Chapman \& Hall/CRC},
  address = {Boca Raton, FL}
}

@article{morris2019,
  author = {Morris, T. P. and White, I. R. and Crowther, M. J.},
  title = {Using simulation studies to evaluate statistical methods},
  year = {2019},
  journal = {Statistics in Medicine},
  volume = {38},
  number = {11},
  pages = {2074--2102}
}

@book{vandervaart1998,
  author = {{van der Vaart}, A. W.},
  title = {Asymptotic Statistics},
  year = {1998},
  publisher = {Cambridge University Press},
  address = {Cambridge},
  doi = {10.1017/CBO9780511802256}
}

@misc{sparcs2024,
  author = {{New York State Department of Health}},
  title = {Hospital Inpatient Discharges ({SPARCS} De-Identified): 2024},
  year = {2026},
  howpublished = {Health Data NY}
}

@article{dixit2025ebpitl,
 author={Dixit, Anand and Shen, Weining and Zhang, Min and Zhang, Dabao},
 title={Prediction interval transfer learning for linear regression using an empirical {Bayes} approach},
 journal={Stat}, year={2025}, volume={14}, number={1}, pages={e70036}
 }

@inproceedings{romano2019cqr,
 author={Romano, Yaniv and Patterson, Evan and Cand\`es, Emmanuel J.},
 title={Conformalized quantile regression},
 booktitle={Advances in Neural Information Processing Systems},  year={2019}
}

@article{lei2018predictive,
 author={Lei, Jing and G'Sell, Max and Rinaldo, Alessandro and Tibshirani, Ryan J. and Wasserman, Larry},
 title={Distribution-free predictive inference for regression},
 journal={Journal of the American Statistical Association},year={2018},volume={113},number={523},pages={1094--1111}
 }

@incollection{vandervaartwellner2007,
  author    = {van der Vaart, A. W. and Wellner, J. A.},
  title     = {Empirical processes indexed by estimated functions},
  booktitle = {Asymptotics: Particles, Processes and Inverse Problems},
  series    = {Institute of Mathematical Statistics
               Lecture Notes--Monograph Series},
  pages     = {234--252},
  year      = {2007},
  publisher = {Institute of Mathematical Statistics},
  doi       = {10.1214/074921707000000382}
}

@inproceedings{min2025pfcp,
 author={Min, Yinjie and Zhang, Chuchen and Peng, Liuhua and Zou, Changliang},
 title={Personalized federated conformal prediction with localization},
 booktitle={Advances in Neural Information Processing Systems 38},
 year={2025}, pages={112618--112655},
 doi={10.52202/085713-3400}
}

@article{min2026elcp,
 author={Min, Yinjie and Peng, Liuhua and Zou, Changliang},
 title={Enhanced localized conformal prediction with imperfect auxiliary information},
 journal={Journal of the American Statistical Association},
 year={2026}, doi={10.1080/01621459.2026.2687844}
}
\end{document}